\PassOptionsToPackage{table}{xcolor}
\documentclass{article} 
\usepackage{iclr2027_conference,times}

\usepackage{amsmath,amsfonts,bm}

\def\eqref#1{equation~(\ref{#1})}

\def\1{\bm{1}}

\def\brackets#1{\left ( #1 \right )}

\providecommand{\bh}{\boldsymbol h}

\providecommand{\bd}{\boldsymbol d}
\providecommand{\bp}{\boldsymbol p}
\providecommand{\bq}{\boldsymbol q}
\providecommand{\bu}{\boldsymbol u}
\providecommand{\bv}{\boldsymbol v}
\providecommand{\bw}{\boldsymbol w}
\providecommand{\bx}{\boldsymbol x}
\providecommand{\bb}{\boldsymbol b}
\providecommand{\bB}{\boldsymbol B}

\providecommand{\bL}{\boldsymbol L}
\providecommand{\be}{\boldsymbol e}
\providecommand{\bg}{\boldsymbol g}
\providecommand{\bell}{\boldsymbol\ell}

\providecommand{\bDelta}{\boldsymbol\Delta}
\providecommand{\bM}{\boldsymbol M}
\providecommand{\bone}{\boldsymbol 1}
\providecommand{\bmu}{\boldsymbol\mu}
\providecommand{\bDelta}{\boldsymbol\Delta}
\providecommand{\bI}{\boldsymbol I}

\def\vzero{{\bm{0}}}

\DeclareMathAlphabet{\mathsfit}{\encodingdefault}{\sfdefault}{m}{sl}
\SetMathAlphabet{\mathsfit}{bold}{\encodingdefault}{\sfdefault}{bx}{n}

\newcommand{\E}{\mathbb{E}}

\newcommand{\R}{\mathbb{R}}

\newcommand{\KL}{D_{\mathrm{KL}}}

\DeclareMathOperator*{\argmin}{arg\,min}

\newcommand{\A}{\mathcal A}
\newcommand{\Z}{\mathcal Z}

\newcommand{\C}{\mathcal C}
\newcommand{\HH}{\mathcal H}
\newcommand{\Reg}{\operatorname{Reg}}
\DeclareMathOperator{\supp}{supp}
\newcommand{\ind}{\mathds{1}}

\let\P\undefined
\NewDocumentCommand{\P}{o}{\mathbb P{\IfValueT{#1}{\brackets{#1}}}}

\usepackage{natbib}
\usepackage{booktabs, tabularx}
\usepackage{amssymb,amsthm}
\usepackage{dsfont}
\usepackage{hyperref}
\usepackage{url}
\usepackage{tikz}
\usepackage[table]{xcolor}
\usepackage{ragged2e}
\usepackage{soul}
\usepackage{graphicx}
\usetikzlibrary{arrows.meta}
\usepackage{comment}
\usepackage{caption}
\usepackage{subcaption}
\usepackage{cleveref}
\usepackage{tcolorbox}
\usepackage{algpseudocode, algorithm} 

\newtheorem{theorem}{Theorem}[section]
\newtheorem{proposition}[theorem]{Proposition}
\newtheorem{lemma}[theorem]{Lemma}
\newtheorem{corollary}[theorem]{Corollary}

\title{Best-of-both-worlds Causal Bandits with\\Mediator Feedback\thanks{This paper was written within the scope of Novo Nordisk Foundation grant Project Grants in the Natural and Technical Sciences 2024 (\#0096126), whose support is gratefully acknowledged. We would like to thank the Attendees of Causality For Decision Making workshop at UAI2026, and EWRL2026, as well as Reviewers from ICLR2027 for valuable feedback.}}

\author{
Hubert Drazkowski\\
{\small University of Copenhagen}
\And
Wei-Cheng Lee\\
{\small KAUST}
\And
Francesco Orabona\\
{\small KAUST}
\And
Yevgeny Seldin\\
{\small University of Copenhagen}
}

\iclrfinalcopy 
\begin{document}

\maketitle

\begin{abstract}

We study a bandit setting described by a causal graph $A\to Z\to\ell\gets U$, where $A$ is an action, $Z$ is an observable mediating state separating $A$ from the loss $\ell$, and $U$ is an unobserved variable. The setting has been proposed and studied independently in the causality literature under the name of \emph{causal bandits with post-action context}, and in the classical bandit literature under the name of \emph{bandits with mediator feedback}. Similar to both bodies of literature, we assume that the mapping $A\to Z$ is known. We propose a best-of-both-worlds algorithm, \emph{Causal Tsallis-INF}, which provides a worst-case regret guarantee for adversarial $U$ and instance-dependent regret guarantees for stochastic $U$, as well as other forms of $U$ for which the regret satisfies the self-bounding constraint of \citet{ZS21}. Our setting matches the one studied by \citet{eldowa2024information} in the classical bandit literature and generalizes the setting studied in the causal bandit literature, where $U$ is assumed to be stochastic \citep{lu2020regret}. We advance both strands of literature. First, our stochastic regret bound adapts to the smaller of the action and attainable mediator complexities. Moreover, we show that constant stochastic regret is achievable whenever the optimal action is unique and covers all reachable mediators. Second, our adversarial guarantee adapts to the smaller of the action and mediator cardinalities. Empirically, Causal Tsallis-INF is competitive with Causal Thompson Sampling and Causal UCB2 in stationary environments, and, unlike our algorithm, the latter are not robust to nonstationary $U$. At the same time, our algorithm consistently outperforms best-of-both-worlds EXP4 and SPM in all experiments. These empirical results hold under mechanism learnt from data.

\end{abstract}

\section{Introduction}
\paragraph{Motivation and setup.} A buyer chooses among delivery contracts, each specifying the probabilities with which a parcel will be assigned to different carriers. The buyer observes the carrier and the delivery delay, but cannot select the carrier directly. Since different contracts may use the same carriers, observing a delivery under one contract also provides information about other contracts. How, and how much, can the buyer benefit from observing the carrier?

We study a bandit setting described by the causal graph \(A\to Z\to\ell\gets U\), where \(A\) is an action, \(Z\) is an observable mediating state separating \(A\) from the loss \(\ell\), and \(U\) is an unobserved variable also influencing the loss. In the example above, the contract is \(A\), the carrier is \(Z\), the delivery delay is \(\ell\), and traffic conditions are part of \(U\). Similarly, a platform may choose among routing policies (\(A\)), each specifying a distribution over models (\(Z\)), whose response latency (\(\ell\)) also depends on the computational load (\(U\)).

The same causal structure can arise in education and medicine, where mechanism can be approximately known from historical data. For example, the choice of an education program (\(A\)) leads to the acquisition of skills (\(Z\)), which in turn affect employment opportunities and wages (\(\ell\)), also influenced by labor market conditions (\(U\)). Likewise, a vaccine (\(A\)) may induce an observable immune response (\(Z\)), which in turn affects the clinical outcome (\(\ell\)), also influenced by subsequent virus mutations (\(U\)).

We assume that the mechanism \(A\to Z\) is known, whereas the mapping from \(Z\) to the loss may change over time. Importantly for us, different actions \(a\) and \(a'\) may induce overlapping distributions over mediating states, enabling information sharing that can be exploited for faster learning.

\paragraph{What is known.} The setting has been studied independently in the causality literature under the name \emph{causal bandits} (\emph{with post-action context}) in pure exploration
\citep{lattimore2016causal,sen2017identifying,maiti2022causal, shahverdikondori2025optimal}
and cumulative-regret minimization settings
\citep{lu2020regret,nair2021budgeted, bilodeau2022adaptively, liu2024causal}, and in the classical bandit literature under the name of \emph{bandits with mediator feedback} \citep{papini2019optimistic,metelli2021policy,eldowa2024information,ito2024adaptive}. 

For cumulative-regret minimization, \citet{lu2020regret}
proposed Causal UCB and Causal Thompson Sampling algorithms.
They derived a $\widetilde O(\sqrt{|\Z|T})$ expected pseudo regret guarantee for their Causal UCB algorithm, where $|\Z|$ is the cardinality of the mediator space $\Z$ and $\widetilde O$ notation hides logarithmic factors. For comparison, the corresponding bound for the standard UCB algorithm, which learns directly from $A$ to $\ell$ and ignores $Z$, is $\widetilde O(\sqrt{|\A|T})$ \citep{ACBF02}. Thus, the result of \citet{lu2020regret} shows that mediator feedback can be particularly helpful when $|\Z|\ll|\A|$. \citet{nair2021budgeted} showed that expected cumulative regret can even remain bounded by a constant when the known action-to-mediator distributions share the
same nonzero support.

\citet{eldowa2024information} relate bandits with mediator feedback to bandits with expert advice \citep{ACB+95}. In this interpretation, the actions in $\A$ correspond to experts and the mediating states in $\Z$ correspond to arms. The advice of expert $a$ is the distribution over mediating states induced by action $a$. In each round, the learner selects an expert and follows its advice by sampling an arm from the proposed distribution. It 
corresponds to the classical adversarial bandits with expert advice, with a constraint that the learner follows the advice of the sampled expert, rather than a mixture of expert advice. Under this constraint,  \citet{eldowa2024information} provide a refined analysis of the celebrated  EXP4 algorithm of \citet{ACB+95}.

We assume that the mapping $A\to Z$ is known to the learner. In bandits with mediator feedback the assumption that the mapping is known is part of the problem formulation, as described above \citep{papini2019optimistic,metelli2021policy,eldowa2024information,ito2024adaptive}. In causal bandit literature the mechanism $A\to Z$ is assumed to be stable, and it is common to assume that it is known \citep{lattimore2016causal, sen2017identifying, lu2020regret, nair2021budgeted, maiti2022causal, bilodeau2022adaptively, liu2024causal, shahverdikondori2025optimal}, whereas in practice it can be learned from historical data.

The two strands of literature differ in their assumptions on the mapping $Z\to\ell$. \citet{eldowa2024information} are first to allow the mapping $Z\to\ell$ to be adversarial, which in our setting corresponds to allowing $U$ to be adversarial. They also derive best-of-both-worlds regret guarantees, which become instance-dependent when the losses are stochastic, without requiring the learner to know the loss regime in advance. In contrast, causal bandits assume that $U$ is stochastic, and we show that existing causal bandit algorithms fail if this assumption is violated.  

As observed in prior work, access to mediator feedback $Z$ may be used to reduce regret growth rate, but in some cases it is still more efficient to learn a direct mapping from $A$ to $\ell$. A comparison of classical regret guarantees suggests that
mediator feedback is particularly beneficial when $|\Z|\ll|\A|$.
For example, in the adversarial setting, the classical regret
bounds of EXP4 and EXP3 are
$O(\sqrt{|\Z|T\log|\A|})$ and
$O(\sqrt{|\A|T\log|\A|})$, respectively.
Thus, when $|\A|\ll|\Z|$, the classical guarantee of EXP3,
which ignores mediator feedback, is tighter.

However, the relative cardinalities of the two spaces alone do not determine the benefit of mediator feedback. The literature on bandits with expert advice shows that one can retain the better of these two guarantees while also exploiting the overlap between the experts' recommendations. 
In the adversarial setting, \citet{MS09} proposed a modification of EXP4 achieving $O(\sqrt{\C_0 T\log|\A|})$ regret, where $\C_0$ measures the complexity of the mapping $A\to Z$ and
satisfies $\C_0\leq\min\{|\A|,|\Z|\}$.
\citet{eldowa2024information} refined the analysis of the original EXP4 algorithm and obtained a leading regret term of order $\sqrt{\C T\log|\A|}$, where $\C$ is the chi-squared capacity of the channel $A\to Z$ and satisfies $\C\leq\C_0-1$. These results show that overlap between the mediator distributions induced by different actions can make mediator feedback beneficial even when $|\Z|>|\A|$.

In the stochastic setting, a similar question arises concerning the suboptimality gaps in the two spaces. With a best-of-both-worlds choice of the learning rate, \citet{eldowa2024information} derive a regret bound for EXP4 that depends on the smallest positive gap between actions and grows as $(\log T)^2$ for a fixed instance. The connection to bandits with expert advice also allows us to apply the stability-penalty matching (SPM) algorithm of \citet[Theorem~29]{ito2024adaptive}. Although SPM achieves logarithmic
dependence on the horizon, its leading coefficient does not capture the attainable mediator complexity, and takes into account the individual gaps between experts, which in our setting are the gaps between actions. For causal bandits, \citet{liu2024causal} also obtain an instance dependent guarantee that depends on the action gap.

\paragraph{Opportunity we explore.} However, two actions may have nearly identical expected losses simply because they induce nearly identical distributions over mediating states, even when the expected losses of these states are well separated. Analogously to the adaptivity in the adversarial setting, if suboptimality gaps in the action space $\A$ are larger than suboptimality gaps in the mediator space $\Z$, it may be more efficient to learn a direct mapping from $A$ to $\ell$. A challenge is to design algorithms that would automatically adapt to complexity of a learning instance.

Moreover, mediators reachable by playing the optimal action can be explored without incurring regret. Only mediators outside its support require playing suboptimal actions, and the cost of exploring them depends on the suboptimality gaps of the actions through which they are reachable.

This motivates our introduction of the attainable mediator complexity. We seek an algorithm that automatically adapts to the more favorable of the action complexity and the attainable mediator complexity, without prior knowledge of either.

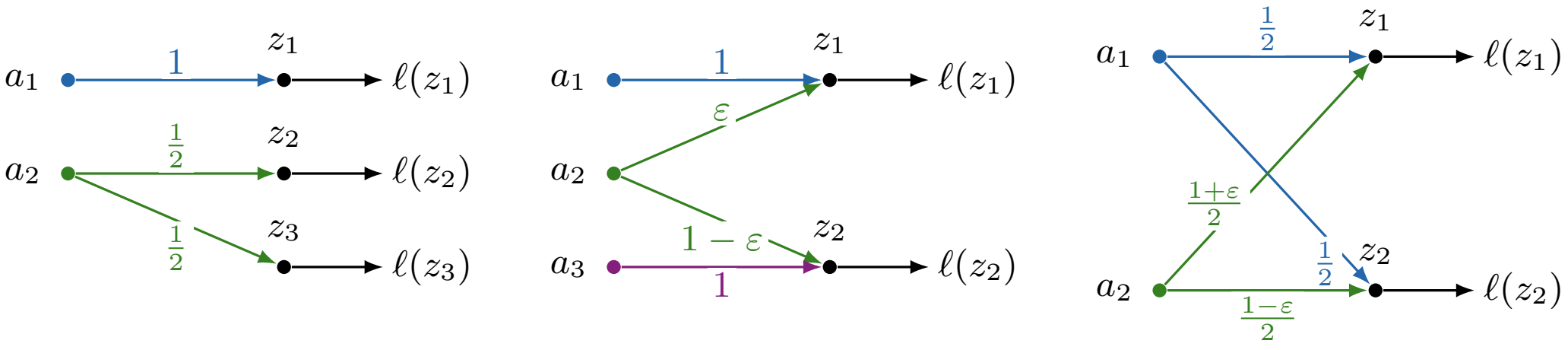
\begin{figure}[htp]
\centering
\captionsetup[subfigure]{justification=centering}
\definecolor{exampleblue}{RGB}{35,102,170}
\definecolor{examplegreen}{RGB}{53,129,33}
\definecolor{examplepurple}{RGB}{133,31,125}
\tikzset{
  ex dot/.style={circle,fill=#1,inner sep=0pt,minimum size=3.4pt},
  ex edge/.style={-{Latex[length=1.6mm]},semithick},
  ex prob/.style={fill=white,inner sep=1.2pt,font=\footnotesize},
  ex mean/.style={anchor=west,inner sep=2pt},
  ex picture/.style={font=\small,label distance=1pt}
}

\begin{subfigure}[t]{0.32\textwidth}
\centering
\resizebox{\linewidth}{!}{%
\begin{tikzpicture}[ex picture]
  \path[use as bounding box] (-0.55,-0.40) rectangle (3.85,2.85);
  \node[ex dot=exampleblue,label=left:{$a_1$}] (a1) at (0,2.0) {};
  \node[ex dot=examplegreen,label=left:{$a_2$}] (a2) at (0,1.2) {};
  \node[ex dot=black,label=above:{$z_1$}] (z1) at (1.85,2.0) {};
  \node[ex dot=black,label=above:{$z_2$}] (z2) at (1.85,1.2) {};
  \node[ex dot=black,label=above:{$z_3$}] (z3) at (1.85,0.4) {};
  \node[ex mean] (g1) at (2.7,2.0) {$\ell(z_1)$};
  \node[ex mean] (g2) at (2.7,1.2) {$\ell(z_2)$};
  \node[ex mean] (g3) at (2.7,0.4) {$\ell(z_3)$};
  \draw[ex edge,exampleblue] (a1) -- node[ex prob,above] {$1$} (z1);
  \draw[ex edge,examplegreen] (a2) -- node[ex prob,above] {$\tfrac12$} (z2);
  \draw[ex edge,examplegreen] (a2) -- node[ex prob,below] {$\tfrac12$} (z3);
  \foreach \i in {1,2,3} \draw[ex edge] (z\i) -- (g\i);
\end{tikzpicture}%
}
\caption{Complexity determined by $\Delta_{\mathcal A}$.}
\label{fig:LargeDaSmallDz}
\end{subfigure}\hfill
\begin{subfigure}[t]{0.32\textwidth}
\centering
\resizebox{\linewidth}{!}{%
\begin{tikzpicture}[ex picture]
  \path[use as bounding box] (-0.55,-0.40) rectangle (3.85,2.85);
  \node[ex dot=exampleblue,label=left:{$a_1$}] (a1) at (0,2.0) {};
  \node[ex dot=examplegreen,label=left:{$a_2$}] (a2) at (0,1.2) {};
  \node[ex dot=examplepurple,label=left:{$a_3$}] (a3) at (0,0.4) {};
  \node[ex dot=black,label=above:{$z_1$}] (z1) at (1.85,2.0) {};
  \node[ex dot=black,label=above:{$z_2$}] (z2) at (1.85,0.4) {};
  \node[ex mean] (g1) at (2.7,2.0) {$\ell(z_1)$};
  \node[ex mean] (g2) at (2.7,0.4) {$\ell(z_2)$};
  \draw[ex edge,exampleblue] (a1) -- node[ex prob,above] {$1$} (z1);
  \draw[ex edge,examplegreen] (a2) -- node[ex prob,above] {$\varepsilon$} (z1);
  \draw[ex edge,examplegreen] (a2) -- node[ex prob,below] {$1-\varepsilon$} (z2);
  \draw[ex edge,examplepurple] (a3) -- node[ex prob,below] {$1$} (z2);
  \foreach \i in {1,2} \draw[ex edge] (z\i) -- (g\i);
\end{tikzpicture}%
}
\caption{Complexity determined by $\Delta_{\mathcal Z}$.}
\label{fig:LargeDzSmallDa}
\end{subfigure}\hfill
\begin{subfigure}[t]{0.32\textwidth}
\centering
\resizebox{\linewidth}{!}{%
\begin{tikzpicture}[ex picture]
  \path[use as bounding box] (-0.55,-0.40) rectangle (3.85,2.85);
  \node[ex dot=exampleblue,label=left:{$a_1$}] (a1) at (0,2.2) {};
  \node[ex dot=examplegreen,label=left:{$a_2$}] (a2) at (0,0.2) {};
  \node[ex dot=black,label=above:{$z_1$}] (z1) at (1.85,2.2) {};
  \node[ex dot=black,label=above:{$z_2$}] (z2) at (1.85,0.2) {};
  \node[ex mean] (g1) at (2.7,2.2) {$\ell(z_1)$};
  \node[ex mean] (g2) at (2.7,0.2) {$\ell(z_2)$};
  \draw[ex edge,exampleblue] (a1) -- node[ex prob,above] {$\tfrac12$} (z1);
  \draw[ex edge,exampleblue] (a1) -- node[ex prob,pos=0.78,below] {$\tfrac12$} (z2);
  \draw[ex edge,examplegreen] (a2) -- node[ex prob,pos=0.24,above] {$\tfrac{1+\varepsilon}{2}$} (z1);
  \draw[ex edge,examplegreen] (a2) -- node[ex prob,below] {$\tfrac{1-\varepsilon}{2}$} (z2);
  \foreach \i in {1,2} \draw[ex edge] (z\i) -- (g\i);
\end{tikzpicture}%
}
\caption{Full observability.}
\label{fig:FullObservability}
\end{subfigure}

\caption{%
The figure provides examples of three major cases illustrating key factors influencing the
complexity of learning in the case of stochastic losses. Edge labels are transition probabilities, with $0<\varepsilon<1$, and $\ell(z)$  denotes the loss given mediating state $z$.
(a) In this example the expected loss of $a_2$ is $(\ell(z_2)+\ell(z_3))/2$. The gap between the expected losses of $z_2$ and $z_3$ can be arbitrarily small, but it is irrelevant for learning, because the learner cannot target $z_2$ and $z_3$ individually. In this case, the regret scales with the inverse of the suboptimality gap in the action space, $\Delta_{\mathcal A}$. Large $\Delta_{\mathcal A}$ leads to small regret even if $\Delta_{\mathcal Z}$ is small.
(b) Whenever the two mediators have distinct expected losses, $a_2$ is strictly suboptimal; however, depending on $\varepsilon$, the gap $\Delta_{\mathcal A}$ in the action space can be arbitrarily small. Even so, the regret growth scales with the inverse of the gap $\Delta_{\mathcal Z}$ in the mediator space $\Z$, regardless of the value of $\Delta_{\mathcal A}$.
(c) In this case, playing either of the two actions reveals information about each of the two states, therefore, there is no need for exploration (no need to play suboptimal actions). Thus, the game is reminiscent of a full information game, and the regret is bounded by an instance-dependent constant (not growing with time). We make a novel observation that the same holds if only the optimal action has full support.
}
\label{fig:Examples}
\end{figure}

In Figure~\ref{fig:Examples} we provide three graphical examples illustrating stochastic cases, where mediator feedback is helpful for reducing the regret, and cases where learning directly from $A$ to $\ell$ is more efficient. Note that individual graphical elements illustrated in Figure~\ref{fig:Examples} can co-occur in a larger graph, making the complexity of learning dependent on both the known structure of the mapping $A\to Z$ and the unknown outcome mapping $Z\to \ell$. Therefore, designing an algorithm that would adapt to the right form of instance-dependent complexity is a highly non-trivial task. We give further intuition of this nontriviality through an example in Appendix \ref{intuition}. There, three environment instances have the same mechanism, action gap, mediator gap, but different complexities of learning. Which action is optimal determines whether the learner can continue to gather information about all mediators without incurring regret.

Prior work using reduction to linear bandits relied on rank of mechanism matrix. All three transition matrices in Figure~\ref{fig:Examples} have rank two, illustrating that the rank of the transition matrix alone does not capture the instance-dependent complexity of learning. Prior work was mostly able to exploit small cardinality of $\Z$ and large gaps in the action space. Existing stochastic guarantees do not fully capture how the cost of exploration depends on which mediators can be observed while playing the optimal action. We address this question by introducing the attainable mediator complexity and designing an
algorithm that automatically adapts to the smaller of the action and attainable mediator complexities.

Our algorithm, which we name \emph{Causal Tsallis-INF}, is based on Follow-the-Regularized-Leader (FTRL) framework. We design hybrid regularization in the action space and the mediator space. Hybrid regularization has been used in best-of-both-worlds literature in the past~\citep[e.g.,][]{ZLW19,ZS20}, however, designing an appropriate hybrid regularizer is a highly delicate and non-trivial task, because various parts of the regularizer have to work well together. The EXP4 algorithm analyzed by \citet{eldowa2024information} is based on entropic regularization, which is known to be suboptimal for bandit problems \citep{ZS21}, which is the reason why their stochastic regret bounds are suboptimal by a multiplicative $\log T$ factor. We have used Tsallis entropy regularization with power $\frac12$, which is the one that was used by \citet{ZS21} to achieve the optimal best-of-both-worlds rates in standard multiarmed bandits. In order to regularize in both the action and the mediator spaces, we had to combine regularization of the distribution over actions with regularization of the induced distribution over mediating states. All prior literature known to us has built hybrid regularizers by summing up individual elements, however, this approach has not worked for our problem. Instead, we had to regularize by the maximum of the two (negative-entropy) regularizers.

We provide additional related literature review in Appendix \ref{app:AdRL}.

\begin{table}[h]
\caption{\textbf{High-level comparison of pseudo-regret guarantees in our work to prior literature.} 
$S_{\mathcal A}
=\sum_{a:\Delta_{\mathcal A}(a)>0}
  \frac{1}{\Delta_{\mathcal A}(a)}$, where $\Delta_\A(a)$ is a suboptimality gap of action $a$. $\Delta_{\min}$ is the minimum positive suboptimality gap in the action space, and $a^\star$ denotes the optimal action. All instance-dependent bounds in the table assume uniqueness of $a^\star$, although we note that there exist techniques for eliminating this assumption \citep{Ito21}.
$\bM$ is a known matrix encoding the stochastic mapping from $\A$ to $\Z$, with $M_{z,a} = \P[Z=z|\operatorname{do}(A=a)]$.
$S_{\mathcal Z}^{\mathrm{a}}$ is a complexity term depending on the structure of $\bM$ and suboptimality gaps in the mediator space, defined in
\eqref{eq:Sach}. 
$\mathcal C(\bM)$ denotes the chi-squared capacity of the channel defined by $\bM$ and satisfies $
0\le \mathcal C(\bM)\le \operatorname{rank}(\bM) -1 \le \min\{|\mathcal A|,|\mathcal Z|\}-1$. If the columns of \(\bM\) are independently sampled from a distribution absolutely continuous on the probability simplex, then $\mathbb P\!\left(\operatorname{rank}(\bM)=\min\{|\A|,|\Z|\} \right)=1.$ The algorithm of \citet{ZS21} in the first line of the table  does not use mediator feedback $Z$.
}
\label{tab:causal-fast-rates}
\centering
\small
\setlength{\tabcolsep}{3pt}
\renewcommand{\arraystretch}{1.3}
\begin{tabular*}{\textwidth}{
    @{\extracolsep{\fill}}lccc@{}
}
\toprule
\textbf{Paper}
&
\multicolumn{2}{c}{\textbf{Stochastic}}
&
\textbf{Adversarial}
\\
\cmidrule(lr){2-3}
\cmidrule(l){4-4}
&
Instance-dependent
&
Gap-independent
&
Worst-case
\\
\midrule

\cite{ZS21}
&
$O\!\left(S_{\mathcal A}\log T\right)$
&
$O\!\left(\sqrt{|\mathcal A|T}\right)$
&
$O\!\left(\sqrt{|\mathcal A|T}\right)$
\\

\midrule

\cite{lu2020regret}
&
---
&
$\widetilde O\!\left(\sqrt{|\mathcal Z|T}\right)$
&
---
\\
\arrayrulecolor{gray!40}\hline
\arrayrulecolor{black}
\cite{nair2021budgeted}
&
$O(1),\text{ if }\forall_{a,z}M_{z,a}>0$
    &
---
&
---
\\
\arrayrulecolor{gray!40}\hline
\arrayrulecolor{black}
\cite{metelli2021policy}
&
$\begin{gathered}
    O\!\left(|\mathcal A| + S_{\mathcal A}\log T\right)
    \\[3pt]
    O(1),\ \text{if } M_{z,a}>0\ \ \forall a,z
\end{gathered}$
&
$O\!\left(\sqrt{|\mathcal A|T\log T}+|\mathcal A|\right)$
&
---
\\
\arrayrulecolor{gray!40}\hline
\arrayrulecolor{black}
\cite{liu2024causal}
&
$O\!\left(
    \frac{
        \operatorname{rank}(\bM)
    }{\Delta_{\min}}\log(|\mathcal A|T)
\right)$
&
$\widetilde O\!\left(
    \sqrt{\operatorname{rank}(\bM)\,T}
\right)$
&
---
\\
\arrayrulecolor{gray!40}\hline
\arrayrulecolor{black}
\cite{eldowa2024information}
&
$O\!\left(
    \frac{
        \mathcal C(\bM)
    }{\Delta_{\min}}\log T\log(|\mathcal A|T)
\right)$
&
$\widetilde O\!\left(
    \sqrt{\mathcal C(\bM)\log|\mathcal A|\,T }
\right)$
&
$\widetilde O\!\left(
    \sqrt{\mathcal C(\bM)\log|\mathcal A|\,T}
\right)$
\\
\arrayrulecolor{gray!40}\hline
\arrayrulecolor{black}
\cite{ito2024adaptive}
&
$O\!\left(
    \frac{
        |\mathcal Z|\log|\mathcal A|
    }{\Delta_{\min}}
    \log T
\right)$
&
$O\!\left(
    \sqrt{|\mathcal Z|\log|\mathcal A|\,T}
\right)$
&
$O\!\left(
    \sqrt{|\mathcal Z|\log|\mathcal A|\,T}
\right)$
\\
\midrule

\textbf{This Paper}
&
$\begin{gathered}
    O\!\left(1+\kappa\min\!\left\{
            S_{\mathcal A},
            S_{\mathcal Z}^{\mathrm{a}}
        \right\}\log T
    \right)
    \\[3pt]
    O(1), \text{ if }
    ~M_{z,a^\star} > 0 \ \forall z
\end{gathered}$
&
$O\!\left(
    \sqrt{
        \min\{|\mathcal A|,|\mathcal Z|\}\,T
    }
\right)$
&
$O\!\left(
    \sqrt{
        \min\{|\mathcal A|,|\mathcal Z|\}\,T
    }
\right)$
\\

\bottomrule
\end{tabular*}

\end{table}

\paragraph{Contributions and insights.} \Cref{tab:causal-fast-rates} provides a comparison of our results to the closest prior work. Below we highlight the main contributions and insights of the paper.

\begin{itemize}
    \item \textbf{Connecting causal bandits and classical bandits.} We show that the causal bandit setting \citep{lattimore2016causal, lu2020regret} and the classical bandits with expert advice setting proposed by \citet{ACB+95} and reinterpreted by \citet{eldowa2024information} are closely related, and that algorithms designed for the latter setting can be applied in the former. Each action of the causal bandit plays the role of an expert whose advice is the distribution it induces over mediators.

    \item \textbf{Proposing Causal Tsallis-INF - a best-of-both-worlds algorithm.} We propose an algorithm based on Follow-the-Regularized-Leader (FTRL) that adapts both to the loss regime and to the cost of exploration in the action and mediator spaces.
    \begin{itemize}
     \item \textbf{Combining regularizers through a smooth maximum.}
    Instead of standard sum we take a maximum of two regularizers. A sum would charge for exploration in both spaces. A smooth maximum of the action exploration regularization and the mediator exploration regularization retains curvature in both spaces while letting the smaller term control the exploration. This leads to the adaptivity result below.
    
    \item \textbf{Adaptation to the more favorable instance dependent complexity.} We introduce the attainable mediator complexity $S_{\Z}^{\mathrm a}$, which captures the cost of exploring mediators outside the optimal
    action's support, given the distributions the learner can induce. With a unique optimal action, our stochastic regret bound adapts to $\min\{S_{\A},S_{\Z}^{\mathrm a}\}$ without prior knowledge of either complexity. Its logarithmic coefficient can remain bounded even as
    the corresponding coefficients in the linear bandit reduction of \citet{liu2024causal} and the best-of-both-worlds expert advice bound of \citet{ito2024adaptive} grow arbitrarily large. 
    
    To our knowledge, we are the first to obtain a stochastic regret bound that adapts to the more favorable of the two complexities. We provide a clear empirical confirmation for the adaptation of Causal Tsallis-INF to the more favorable of the action and mediator complexities and constant regret phenomena.

    This result provides further evidence that reducing causal bandits to linear bandits can discard useful information \citep{eldowa2024information, shahverdikondori2025optimal}. In particular, rank alone does not determine the complexity of learning (in contrast to the instance dependent guarantee of \cite{liu2024causal}). Two stochastic instances with the same transition matrix and the same positive suboptimality gaps in both the action and mediator spaces can have fundamentally different regret guarantees. Depending on which action is optimal, the regret of Causal Tsallis-INF can remain bounded by a constant in one instance and grow logarithmically in the other.

    \item \textbf{Adversarial and intermediate regimes.}
    For a fixed mechanism, Causal Tsallis-INF improves the leading adversarial regret bound of \citep[Theorem 29]{ito2024adaptive} from \(O(\sqrt{|\mathcal Z|\log|\mathcal A|T})\) to \(O(\sqrt{\min\{|\mathcal A|,|\mathcal Z|\}T})\). When the channel capacity is of order \(\min\{|\mathcal A|,|\mathcal Z|\}\), this also removes a factor of \(\sqrt{\log|\mathcal A|}\) from the leading EXP4 bound of \citep[Theorem 1]{eldowa2024information}. The algorithm also provides refined regret guarantees in intermediate regimes, where the regret satisfies a \emph{self-bounding constraint} of
    \citet{ZS21}, which includes adversarially constrained stochastic causal bandits and corrupted causal bandits.
\item \textbf{Lower bounds and tightness.}
For any given cardinalities of action and mediator spaces our adversarial regret guarantee is minimax optimal up to constant factors. Furthermore, we construct stochastic instances on which our logarithmic regret bound is tight up to constant factors for uniformly consistent algorithms. Such instances exist both when action space complexity is arbitrarily smaller than attainable mediator complexity and vice versa. For both families of mechanisms, we also establish matching lower bounds for the self-bounding regime for algorithms attaining our adversarial rate and over the range of corruption budgets specified in Theorem~\ref{thm:lower-bounds}.
\item \textbf{Evidence of improving on empirical performance of existing algorithms.}
\begin{itemize}
    \item \textbf{Improving on causal bandit algorithms} We improve on Causal UCB, Causal Thompson Sampling \citep{lu2020regret}, Causal UCB2 \citep{nair2021budgeted}, and Phase Elimination-Causal UCB \citep{liu2024causal} in their robustness to adversarial losses. We demonstrate experimentally that in certain non-stationary regimes the aforementioned algorithms exhibit substantially worse regret, whereas the regret of Causal Tsallis-INF stays almost unchanged. Moreover, on real world data from Project STAR Causal Tsallis-INF achieves the lowest mean cumulative pseudo-regret among all the algorithms considered.
    \item \textbf{Improving on existing bandit with mediator algorithms.} Causal Tsallis-INF achieves lower median regret than Tsallis-INF \citep{ZS21}, EXP4 \citep{eldowa2024information} and SPM \citep{ito2024adaptive} in all 24 settings we evaluate them in.
    \item \textbf{Online estimation of the mechanism.} We further demonstrate that the benefits of mediator feedback persist when the mechanism $\bM$ is initially misspecified and estimated online. Across all four main experiments, we find that the benefits of mediator feedback, robustness to nonstationarity and adaptation to the more favorable of the two complexities persist when M is estimated online. 
\end{itemize}
    \end{itemize}
\item \textbf{Coverage by the optimal action suffices for constant regret.}
We show that stochastic regret remains bounded by an instance-dependent constant whenever the unique optimal action assigns positive probability to every reachable mediating state. This relaxes the common-support condition used by \citet{nair2021budgeted} and \citet{metelli2021policy} to establish constant regret. In our setting, their condition requires every action to cover all reachable mediators. To our knowledge, we are the first to establish that coverage by the optimal action alone suffices for constant stochastic regret in causal bandits/with mediator feedback.
\end{itemize}
\section{Problem setup}

We describe the problem setup in the classical bandit formalism, and then relate it to the causal setup. 

We let $\A$ be a finite set of actions and $\Z$ a finite set of mediating states. We let $\bM\in[0,1]^{|\Z|\times|\A|}$ be a known matrix describing the mechanism $A\to Z$, where the columns of $\bM$ are probability distributions on the mediating states, $\bM_{\cdot,a}\in\Delta^{|\Z|-1}$, with $M_{z,a}$ being the probability of observing mediating state $z$ when the learner plays action $a$.

In each round $t=1,2,\dots$, the game proceeds according to the following protocol, where $\HH_{t-1}=\{A_s,Z_s,\ell_s(Z_s)\}_{s=1}^{t-1}$ denotes the history up to the end of round $t-1$ (with $\HH_0=\varnothing$): (i) The learner picks an action $A_t$ (potentially randomized) based on $\HH_{t-1}$, while the environment produces a loss vector $\bell_t\in[0,1]^{|\Z|}$, where $\ell_t(z)$ is the loss of mediating state $z$ in round $t$, conditionally independent of $(A_t,Z_t)$ given $\HH_{t-1}$; (ii) The environment samples $Z_t\sim \bM_{\cdot,A_t}$ and reveals $(Z_t,\ell_t(Z_t))$ to the learner, and the learner suffers $\ell_t(Z_t)$.

We start with two basic forms of the game. In an \emph{adversarial game} the environment fixes the sequence $\bell_1,\bell_2,\dots$ arbitrarily before the game starts, and in a \emph{stochastic game} the environment samples each $\bell_t$ independently of the past and of the learner's actions, with a fixed mean $\bmu$, so that $\E[\bell_t\mid\HH_{t-1}] = \bmu$ for all $t$. In the intermediate self-bounding regimes of Section~\ref{sec:main-results}, $\bell_t$ may depend on the past history $\HH_{t-1}$ while remaining conditionally independent of $(A_t,Z_t)$ given $\HH_{t-1}$.

We let $\bar \ell_t(a) = \langle \bM_{\cdot,a}, \bell_t \rangle$ denote the expected loss of round $t$ over the mediator, given the loss vector $\bell_t$ and assuming the learner would have picked action $a$ in round $t$.

The performance of the learner is measured by pseudo-regret, defined as
\[
\Reg_T
:= \mathbb E\!\left[\sum_{t=1}^T \bar \ell_t(A_t)\right] - \min_a \ \mathbb E\!\left[\sum_{t=1}^T \bar \ell_t(a)\right],
\]
where the expectation is with respect to randomization by the learner and the environment.

\paragraph{Relation to the causal setting.} In the causal setting, the formulation above can be described by a causal graph $A\to Z\to\ell\gets U$, where the matrix $\bM$ represents the mechanism $A\to Z$ with $M_{z,a} := \P[Z=z\mid \mathrm{do}(a)]$, and we can see the loss at time $t$ as a function of $Z_t$ and an arbitrary unobserved parameter $U_t$, so that $\ell_t(Z_t)=\ell(Z_t,U_t)$. Then, stochastic generation of $U_t$ would correspond to the usual stochastic causal bandits, whereas adversarial generation of $U_t$ before the beginning of the game would generalize it to the adversarial setting.

\paragraph{Suboptimality gaps (in the stochastic setting).} When each $\bell_t$ is generated from stationary distributions with mean $\bmu$, we let $\mu_{\min} = \min_{z\in\Z} \ \mu(z)$, $z^\star\in\argmin_{z\in\Z} \ \mu(z)$, $\bar\ell(a)=\langle\bM_{\cdot,a},\bmu\rangle$, and $a^\star\in\argmin_{a\in\A} \ \bar \ell(a)$. We define \emph{suboptimality gaps in the mediator space} (or simply \emph{mediator gaps})
\begin{equation}
    \Delta_{\mathcal Z}(z)
    :=\mu(z)-\mu_{\min},
    \qquad z\in\mathcal Z
    \label{eq:def-context-gap}
\end{equation}
and \emph{suboptimality gaps in the action space} (or simply \emph{action gaps})
\begin{equation}
    \Delta_{\mathcal A}(a)
    :=\bar \ell(a)-\bar \ell(a^\star)
    =\big\langle
        \bM_{\cdot,a}-\bM_{\cdot,a^\star},
        \bDelta_{\mathcal Z}
      \big\rangle,
    \qquad a\in\mathcal A\,.
    \label{eq:def-action-gap}
\end{equation}
In the stochastic setting the pseudo-regret can then be rewritten in terms of suboptimality gaps. Let $\bp_t$ be the distribution used by the algorithm to sample $A_t$ and let $\bq_t = \bM\bp_t$, then
\begin{align}
    \Reg_T =
    \mathbb E\!\left[
        \sum_{t=1}^T
        \sum_{a\in\mathcal A}
        p_t(a)\Delta_{\mathcal A}(a)
    \right] =
    \mathbb E\!\left[
        \sum_{t=1}^T
        \sum_{z\in\mathcal Z}
        \bigl(q_t(z)-M_{z,a^\star}\bigr)
        \Delta_{\mathcal Z}(z)
    \right].
    \label{eq:RegA-gap-form}
\end{align}

Without loss of generality, we assume away pathological cases: $\A$ and $\Z$ are nonempty finite sets (with $|\A|,|\Z|\ge 2$ in the nontrivial case, as regret vanishes identically otherwise), the horizon satisfies $T\ge 1$, and every mediating state is reachable, i.e., $\bM$ has no zero rows. Moreover, since $\bM$ is known, actions corresponding to identical columns of $\bM$ can be identified and replaced by a single representative, as they induce the same distribution over mediating states and, consequently, have the same expected loss in every round.

\section{Causal Tsallis-INF}
We start by recalling the Tsallis-INF algorithm of \citet{ZS21}, which is a best-of-both-worlds algorithm for standard multiarmed bandits, and a departure point for our work.

\paragraph{Tsallis-INF.}
The Tsallis-INF algorithm \citep{ZS21} follows the
follow-the-regularized-leader (FTRL) framework. At round $t$ it samples $A_t$ according to a distribution $\bp_t^{\mathrm{TS}}$ that minimizes a parametrized trade-off between weighted cumulative loss estimates $\widehat{\bar\bL}_{t-1}^{\mathrm{TS}}$ and the negative Tsallis entropy with power $\frac12$ of $\bp_t^{\mathrm{TS}}$: 
$$
    \bp_t^{\mathrm{TS}}
    =
    \argmin_{\bp\in\Delta^{|\mathcal A|-1}}\ 
    \left\{
        \left\langle\widehat{\bar\bL}_{t-1}^{\mathrm{TS}},\bp\right\rangle
        -
        \frac{4}{\eta_t}
        \sum_{a\in\mathcal A}\sqrt{p_a}
    \right\},
$$
where $\eta_t$ is the learning rate. \citet{ZS21} consider both standard Importance-Weighted (IW) loss estimates and Reduced-Variance (RV) loss estimates. In the version with RV loss estimates (the one that we follow) the learning rate is $\eta_t = \frac{4}{\sqrt t}$ and the estimates are defined as 
\begin{equation}
    \widehat{\bar\ell}_t^{\mathrm{TS}}(a)
    :=
    B_t^{\mathcal A}(a)
    +
    \mathds{1}(A_t=a)
    \frac{\ell_t(Z_t)-B_t^{\mathcal A}(a)}
         {p_t^{\mathrm{TS}}(a)},
    \qquad
    B_t^{\mathcal A}(a):=
    \frac12\mathds{1}
    (p_t^{\mathrm{TS}}(a)\ge\eta_t^2)\,.
    \label{eq:rv-action}
\end{equation}
The cumulative estimates are updated by
$\widehat{\bar\bL}_t^{\mathrm{TS}}
=\widehat{\bar\bL}_{t-1}^{\mathrm{TS}}
+\widehat{\bar\bell}_t^{\mathrm{TS}}$,
starting from $\widehat{\bar\bL}_0^{\mathrm{TS}}=\vzero$.
The baseline $B_t^{\mathcal A}(a)$ centers the sampled loss at one half when the
sampling probability is sufficiently large, reducing the worst-case squared residual from $1$ to $1/4$; otherwise, the estimator reduces to ordinary importance weighting. The RV loss estimates are unbiased, but can take negative
values.

\paragraph{Causal Tsallis-INF}

We propose the \emph{Causal Tsallis-INF} algorithm. The algorithm combines three major elements, namely (i) using mediator feedback to share information across actions, (ii) Tsallis entropy regularization of the distribution over actions, and (iii) Tsallis entropy regularization of the induced distribution over mediating states. We first explain these elements and then show how to combine the two regularizers through a smooth approximation to their maximum.

\paragraph{Sharing information through mediator feedback}
We use reduced-variance estimators at the
\emph{mediator level}.
Given an action distribution $\bp_t$, let $\bq_t=\bM \bp_t$ be the
induced mediator distribution.
After observing $(Z_t,\ell_t(Z_t))$, for an $\HH_{t-1}$-measurable baseline $B_t(z)\in[0,1/2]$ we define
\begin{equation}
    \widehat \ell_t(z)
    :=
    B_t(z)
    +
    \mathds{1}(Z_t=z)
    \frac{\ell_t(z)-B_t(z)}{q_t(z)},
    \qquad
    B_t^{\mathrm{RV}}(z)
    :=
    \frac12\mathds{1}\!\left(q_t(z)\ge\frac{16}{t}\right),
    \label{eq:estimator-g}
\end{equation}
where we consider two baseline choices: the threshold reduced-variance baseline $B_t(z)=B_t^{\mathrm{RV}}(z)$ above and the continuous, piecewise smooth fractional baseline $B_t(z)=B_t^{\mathrm{FRV}}(z)$ defined in \eqref{eq:baselines} below. Lemma~\ref{lem:app-ftrl} shows that action-space regularization ensures $p_t(a)>0$ for all actions and hence $q_t(z)>0$ for all $z$, so $\widehat\ell_t(z)$ is unbiased.

We lift the loss estimates from the mediator space to the action space by taking $\widehat{\bar\bell}_t:=\bM^\top\widehat\bell_t$. The cumulative loss estimates are defined by $\widehat{\bar\bL}_t:=\widehat{\bar\bL}_{t-1}+\widehat{\bar\bell}_t$ with $\widehat{\bar\bL}_0=\vzero$, where $\vzero$ is the zero vector.

\paragraph{Action-space regularization} 
To adapt to problem complexity in the action space, we use negative Tsallis entropy regularization in the action space. The negative Tsallis entropy
\[
  \psi_{\mathcal A}(\bp)
 :=1-\sum_{a\in\mathcal A}\sqrt{p_a}
\]
is convex, nonpositive, and vanishes at every
pure action: $ \psi_{\mathcal A}(\be_a)=0$, where $\be_a$ is a unit vector in direction $a$. We use $\psi_{\mathcal A}(\bp_t)$ as one part of our hybrid regularizer.

\paragraph{Mediator-space regularization.}
To adapt to problem complexity in the mediator space, we also consider the negative Tsallis entropy in the mediator space,
\[
  \psi_{\mathcal Z}(\bq)
 :=1-\sum_{z\in\mathcal Z}\sqrt{q_z}\,.
\]
In contrast to $\psi_{\mathcal A}(\bp)$, the induced function $\bp\mapsto\psi_{\mathcal Z}(\bM\bp)$ does not necessarily vanish at pure actions: we may have $\psi_{\mathcal Z}(\bM\be_a) < 0$ due to randomness in $\bM_{\cdot,a}$. 

Therefore, we apply calibration before combining it
with regularization in the action space.

\paragraph{Calibrated mediator-space regularization.}

We define the calibrated mediator regularizer, the negative Jensen gap of the convex function $\psi_{\mathcal Z}$,
\[
 \psi_{\mathcal J}(\bp) := \psi_{\mathcal Z}(\bM \bp)
       -\sum_{a\in\mathcal A}
              p_a \psi_{\mathcal Z}(\bM_{\cdot,a}) =-\sum_{z\in\mathcal Z}\sqrt{(\bM \bp)_z}
       +\sum_{a\in\mathcal A}p_a
              \sum_{z\in\mathcal Z}\sqrt{M_{z,a}},
\]
which adjusts for the stochasticity of the columns of $\bM$. 

Convexity of $ \psi_{\mathcal Z}$ gives $\psi_{\mathcal J}(\bp)\le0$. Moreover, $\psi_{\mathcal J}(\be_a)=0$ for every $a\in\mathcal A$. Thus, $\psi_{\mathcal A}$ and $\psi_{\mathcal J}$ are both nonpositive and vanish at pure actions.

\paragraph{Combining the regularizers.}
Our goal is to adapt to the more favorable of the complexities in
the action and mediator spaces. Adding the two regularizers would
charge for exploration in both spaces. Since both regularizers are
nonpositive, taking their maximum selects the one with the smaller
absolute value. A natural first choice is therefore
\[
    \psi_\wedge(\bp)
    :=\max\{\psi_{\mathcal A}(\bp),\psi_{\mathcal J}(\bp)\}.
\]
We can now see why calibration is important. If
$\psi_{\mathcal Z}(\bM_{\cdot,a})<0$, then for all $\bp$ sufficiently
close to $\be_a$ we have
$\psi_{\mathcal Z}(\bM\bp)<\psi_{\mathcal A}(\bp)$.
Without calibration, the maximum would therefore always select the
action-space regularizer in this neighborhood.

\paragraph{Curvature and stability.}
Our proof of the main theorem controls how strongly noisy loss estimates can change the action probabilities. The action-space regularizer
$\psi_{\mathcal A}$ provides curvature for this purpose, but whenever $\psi_{\mathcal J}(\bp)>\psi_{\mathcal A}(\bp)$, the maximum coincides
locally with $\psi_{\mathcal J}$. An action can have very small probability while all mediators it produces still have substantial probability. In this case the Jensen term need not provide the same curvature as the action regularizer. Moreover, the maximum may fail
to be differentiable where the two regularizers coincide.

To address both issues, we use a smooth approximation to the maximum.
Since $\max\{x,y\}=-\min\{-x,-y\}$, we can construct it using a
smooth minimum of two nonnegative arguments. For $\tau\in(0,1)$ and
$a,b>0$, let
\[
    F_\tau(a,b):=
    \left(
    \frac{2\sqrt{ab}}
    {\sqrt a+\sqrt b+\sqrt{(\sqrt a-\sqrt b)^2+4\tau\sqrt{ab}}}
    \right)^2,
\]
and set $F_\tau(a,b)=0$ whenever $ab=0$. We define our time-dependent
hybrid regularizer by
\begin{equation}
    \psi_t(\bp):=-F_\tau\!\left(
        -\psi_{\mathcal A}(\bp),
        -\psi_{\mathcal J}(\bp)+\frac1t
    \right).
    \label{eq:smooth}
\end{equation}
Since (by Lemma~\ref{lem:app-smooth-min}(a))
\[
    \frac{\min\{a,b\}}{(1+\sqrt\tau)^2}
    \le F_\tau(a,b)\le\min\{a,b\},
\]
for each fixed $t$, as $\tau$ decreases to zero, $\psi_t(\bp)$
approaches the shifted maximum
\[
    \max\left\{\psi_{\mathcal A}(\bp),
               \psi_{\mathcal J}(\bp)-\frac1t\right\}.
\]

For every $\tau\in(0,1)$, both partial derivatives of $F_\tau$ are strictly positive in the interior (Lemma~\ref{lem:app-smooth-min}(a)). Hence both regularizers contribute curvature even when their values differ substantially.

The shift $1/t$ keeps the second argument of $F_\tau$ positive even when $\psi_{\mathcal J}(\bp)=0$. For fixed $t$, as $\bp$ approaches a pure action, $\psi_t(\bp)/\psi_{\mathcal A}(\bp)$ tends to one. The resulting action-space curvature suffices for our stability analysis without an auxiliary regularizer, which would have been needed without the smoothing.

\paragraph{Causal Tsallis-INF.}
Given regularization parameter $c>0$ and smoothing parameter $\tau\in(0,1)$, at round $t$, \emph{Causal Tsallis-INF} samples $A_t$ according to
\begin{equation}
    \bp_t
    =
    \argmin_{\bp\in\Delta^{|\mathcal A|-1}}
    \left\{
        \langle\widehat{\bar\bL}_{t-1},\bp\rangle
        +c\sqrt t\,\psi_t(\bp)
    \right\}.
    \label{eq:ftrl}
\end{equation}

\paragraph{Fractional reduced-variance estimates.}
Consider a mediator that can only be observed by playing suboptimal actions. As the learner identifies the optimal action, the probability of observing this mediator decreases. Whenever \(tq_t(z)<16\), the RV estimator assigns zero loss to the mediator on every round on which it is unobserved, compensated by potentially large importance-weighted estimates on rounds on which it is observed. Consequently, actions reaching this mediator may appear increasingly attractive between successive observations, even when they are suboptimal.

A positive baseline allows us to distribute part of the estimated loss over rounds on which the mediator is unobserved, reducing the magnitude of positive corrections upon observation. However, if the observed loss is below the baseline, the resulting negative correction may destabilize the update. We therefore introduce a fractional reduced-variance (FRV) baseline that increases gradually towards \(1/2\), with its magnitude controlled by the curvature of the regularizer.

Let $\sigma_0=c/(1+\sqrt\tau)^2$ and
$s_{t,z}=\sigma_0\sqrt{tq_t(z)}$. We define
\begin{equation}
    B_t^{\mathrm{FRV}}(z)
    :=\min\left\{\frac{s_{t,z}}4,\,
    \frac{s_{t,z}}{1+s_{t,z}+\sqrt{1+s_{t,z}^2}}\right\}.
    \label{eq:baselines}
\end{equation}
The cap $s_{t,z}/4$ limits the magnitude of negative corrections.
Theorem~\ref{thm:main} applies to both baselines, with the additional
condition $\sigma_0>1/4$ for the threshold RV baseline.
Appendix~\ref{app:pseudocode} gives the complete pseudocode and the
derivation of the fractional baseline.
\section{Main results}\label{sec:main-results}

This section presents worst-case and instance-dependent regret bounds for Causal Tsallis-INF. Our instance-dependent analysis is based on the self-bounding technique developed by \citet{ZS21}, so we start by revisiting their self-bounding condition on the regret.

\paragraph{Self-bounding} \citet{ZS21} have introduced an \emph{adversarial regime with a self-bounding constraint} for standard multiarmed bandits, which gracefully interpolates between adversarial and stochastic bandits, and includes stochastic bandits as a special case. They showed that whenever an adversarial problem satisfies this constraint, their Tsallis-INF algorithm achieves refined regret guarantees. We apply their constraint to the action gaps in our causal bandit setting.

We say that a causal adversarial regime satisfies a $(\bDelta_\A, C, T)$ \emph{self-bounding constraint} with $\bDelta_\A \in [0,1]^{|\A|}$ and $C \geq 0$, if the pseudo-regret of any algorithm satisfies
\begin{equation}
\label{eq:csb}
\Reg_T \geq
    \mathbb E\!\left[
        \sum_{t=1}^T
        \sum_{a\in\mathcal A}
        p_t(a)\Delta_{\mathcal A}(a)
    \right] - C\,.
\end{equation}

We only require \eqref{eq:csb} to hold at the horizon $T$. Comparing \eqref{eq:csb} with \eqref{eq:RegA-gap-form}, we see that stochastic causal bandits satisfy the constraint with $C=0$ and $\bDelta_\A$ equal to the vector of action gaps.

Two further examples are \emph{causal stochastically constrained adversarial bandits} and \emph{causal stochastic bandits with adversarial corruptions}. In the former, the conditional mean mediator
losses $\mathbb E[\ell_t(z)\mid\HH_{t-1}]$ may vary with time while their pairwise differences remain fixed almost surely. The conditional action gaps then remain fixed as well, so $C=0$. In the latter, let
$\bell_t^0$ denote the uncorrupted mediator losses with fixed conditional mean $\bmu$ given $\HH_{t-1}$. If
$\sum_{t=1}^T\mathbb E\|\bell_t-\bell_t^0\|_\infty\le C/2$, then \eqref{eq:csb} holds with the uncorrupted action gaps and slack $C$. Indeed, a corruption changes the loss difference between any two actions
by at most $2\|\bell_t-\bell_t^0\|_\infty$.

We compare our self bounding condition to \cite{ZS21} and \cite{eldowa2024information} in more details in Appendix \ref{app:ecomparison}.

\paragraph{Complexity measures} We define the following notions of complexity for games satisfying the self-bounding constraint, including stochastic games as a special case. We use 
\begin{equation}
 S_{\A}:=\sum_{a:\Delta_{\A}(a)>0}\frac{1}{\Delta_{\A}(a)}
\label{eq:SA}
\end{equation}
to denote the complexity term arising from suboptimality gaps in the action space. To discuss the complexity in the mediator space, we let $a^\star$ be the unique action with $\Delta_\A(a^\star) = 0$, and let $\bq^\star:=\bM_{\cdot,a^\star}$ and 
$\mathcal U:=\Z\setminus\supp(\bq^\star)$, where $\supp(\bq^\star):=\{z\in\Z:M_{z,a^\star}>0\}$, and
$\Gamma(\bp):=\langle \bp,\bDelta_\A\rangle$ is
the gap-weighted cost of playing $\bp$, which in the stochastic case equals $\langle \bM \bp-\bq^\star,\bDelta_\Z\rangle$.
The complexity in the mediator space is driven by the \emph{attainable mediator complexity}
\begin{equation}
 S_{\Z}^{\mathrm{a}}
 :=\sup_{\substack{\bp\in\Delta^{|\A|-1}: \Gamma(\bp)>0}}
 \frac{\left(\sum_{z\in \mathcal U}\sqrt{(\bM \bp)_z}\right)^2}{\Gamma(\bp)},
\label{eq:Sach}
\end{equation}
with $S_{\Z}^{\mathrm{a}}:=0$ when $\mathcal U=\varnothing$. The intuition behind the definition of $S_{\Z}^{\mathrm{a}}$ is that exploration in the mediator space can take place while exploiting the optimal action. Indeed, by playing $a^\star$, the learner continues to gather information about
all mediators in $\supp(\bq^\star)$ without incurring any regret. Only mediators outside this support require playing suboptimal actions. In particular, if $\mathcal U=\varnothing$, the learner can gather information about every mediator by playing the optimal action alone, which allows us to obtain a constant regret guarantee in the stochastic setting. The ratio in \eqref{eq:Sach} compares the exploration term $(\sum_{z\in\mathcal U}\sqrt{(\bM\bp)_z})^2$ with
the cost $\Gamma(\bp)$ of doing so. We call this complexity \emph{attainable} because the learner can only induce mediator distributions of the form $\bM\bp$.

In fact, the two complexities have precisely the same structure. To see this, we can equivalently write the action complexity as
\[
S_{\mathcal A}
=
\sup_{\substack{\bp\in\Delta^{|\mathcal A|-1}\\\Gamma(\bp)>0}}
\frac{\left(\sum_{a\ne a^\star}\sqrt{p(a)}\right)^2}
{\Gamma(\bp)}.
\]

Furthermore, even in the stochastic setting with a unique best mediator $z^\star$, $S_{\Z}^{\mathrm a}$ can be larger or smaller than the sum of inverse mediator gaps $S_\Z=\sum_{z\ne z^\star}1/\Delta_\Z(z)$ (Appendix~\ref{app:CompSz}). As the following theorem shows, Causal Tsallis-INF adapts to the smaller of $S_\A$ and $S_{\Z}^{\mathrm a}$ without knowing either complexity.

\begin{theorem}[Main result]
\label{thm:main}
Fix $c>0$ and $\tau\in(0,1)$. Consider Causal Tsallis-INF
with the exact update \eqref{eq:ftrl} and the estimator
\eqref{eq:estimator-g}, using either the threshold RV baseline
with cutoff $16/t$ or the fractional RV baseline
\eqref{eq:baselines}. For the threshold RV baseline, assume
in addition that $\sigma_0=c/(1+\sqrt{\tau})^2>1/4$.

Causal Tsallis-INF satisfies the following regret guarantee
for \emph{adversarial losses}
\begin{equation}
 \operatorname{Reg}_T
 =
 O\!\left(
   \sqrt{\min\{|\mathcal A|,|\mathcal Z|\}\,T}
 \right).
 \label{eq:adv-rate}
\end{equation}
Additionally, if a causal bandit regime satisfies the
$(\bDelta_\A,C,T)$ self-bounding constraint defined in
\eqref{eq:csb} and $\bDelta_\A$ has a unique zero $a^\star$,
then there exist finite constants $K\geq 0$ and $\kappa>0$
such that, for
\[
 B_T=K
 +\kappa\min\{S_{\mathcal A},
              S_{\mathcal Z}^{\mathrm{a}}\}(1+\log T),
\]
the regret of Causal Tsallis-INF satisfies
\begin{equation}
 \operatorname{Reg}_T\le B_T+\sqrt{CB_T}.
 \label{eq:csb-rate}
\end{equation}
The constant $\kappa$ and the constant hidden in the
$O$ notation in \eqref{eq:adv-rate} depend only on $c$,
$\tau$ and the choice of baseline. The constant $K$ may
additionally depend on $\bM$ and $\bDelta_\A$.

Stochastic causal bandits satisfy the
$(\bDelta_\A,0,T)$ self-bounding constraint and hence
the guarantee in \eqref{eq:csb-rate} with $C=0$ whenever the optimal action is unique.

Moreover, for \emph{stochastic losses} and a unique optimal
action $a^\star$, if $M_{z,a^\star}>0$ for every
$z\in\mathcal Z$, then
\[
 \operatorname{Reg}_T\le K
 \qquad\text{for all }T\geq 1.
\]
\end{theorem}

The proof of \Cref{thm:main} is given in Appendix~\ref{app:main-proof}.

The uniqueness assumption is needed only for our instance-dependent analysis. While techniques for handling multiple optimal actions are available for standard bandits \citep{Ito21}, here the choice of $a^\star$ determines which mediators belong to $\mathcal U$. We leave the treatment of multiple optimal actions to future work.

The complexity term $S_\A$ in the action space accounts for the cost of direct exploration of suboptimal actions. The complexity term $S_{\mathcal Z}^{\mathrm{a}}$ accounts for the cost of exploring mediators outside of the support of the optimal action $a^\star$. More precisely, \eqref{eq:Sach} compares Tsallis exploration mass to its contribution to the regret. Our Causal Tsallis-INF algorithm pays the minimum of the two costs, demonstrating its agility in taking the easier way to identifying $a^\star$.

Finally, we note that the self-bounding constraint is \emph{not} a modeling assumption, it is used only in the analysis, and not used by the algorithm. If it happens to be satisfied, Causal Tsallis-INF enjoys refined regret guarantee, whereas the adversarial regret guarantee in \eqref{eq:adv-rate} holds always.

\paragraph{Matching lower bounds.}
The next theorem gives matching lower bounds for the adversarial, stochastic, and self-bounding rates of Theorem~\ref{thm:main}. In particular, we show that the dependence on $\min\{S_{\A},S_{\Z}^{\mathrm a}\}$ is unavoidable up to
constant factors on instances where the action complexity is
arbitrarily smaller than the mediator complexity, as well as on instances where the reverse holds. Here an algorithm is \emph{uniformly consistent} on a mechanism $\bM$ if $\Reg_T=o(T^\alpha)$ for every $\alpha>0$ on every stochastic instance with mechanism $\bM$.

\begin{theorem}[Matching lower bounds over the choice of mechanism]
\label{thm:lower-bounds}
\leavevmode
\begin{enumerate}
    \item[(a)] \emph{Adversarial.} For any $|\A|,|\Z|\ge 2$, there exists a mechanism $\bM$ on which every algorithm incurs worst-case adversarial regret $\Reg_T=\Omega(\min\{T,\sqrt{\min\{|\A|,|\Z|\}\,T}\})$, matching \eqref{eq:adv-rate}.
    \item[(b)] \emph{Stochastic.} For every $\rho\ge 1$, there exist stochastic instances satisfying ${0<\rho S_{\A}\le S_{\Z}^{\mathrm a}<\infty}$ and ${0<\rho S_{\Z}^{\mathrm a}\le S_{\A}<\infty}$, respectively, on each of which every uniformly consistent algorithm satisfies
    \[
        \liminf_{T\to\infty}\frac{\Reg_T}{\log T}
        \ge
        \frac{1}{4}\min\left\{S_{\A},S_{\Z}^{\mathrm a}\right\},
    \]
    matching the logarithmic rate in \eqref{eq:csb-rate}.
    \item[(c)] \emph{Self-bounding.} In both regimes of part~(b), for any algorithm satisfying \eqref{eq:adv-rate}, all sufficiently large $T$, and any $C$ with $\min\{S_{\A},S_{\Z}^{\mathrm a}\}\log T\le C\le \sqrt{T}/\min\{S_{\A},S_{\Z}^{\mathrm a}\}$, there exists a regime satisfying \eqref{eq:csb} on which
    \[
        \Reg_T=\Omega\!\left(\sqrt{C\min\left\{S_{\A},S_{\Z}^{\mathrm a}\right\}\log T}\right),
    \]
    matching the $\sqrt{CB_T}$ term in \eqref{eq:csb-rate}.
\end{enumerate}
\end{theorem}

The proof of Theorem~\ref{thm:lower-bounds} is given in Appendix~\ref{app:lower-bounds}.

\section{Experiments}\label{sec:experiments}
We compare Causal Tsallis-INF (CTsallis-INF) to state of the art algorithms for causal bandits, bandits with mediator feedback and classical bandits Tsallis-INF. We first summarize the results of these comparisons, and give the detailed account later on. Unless otherwise specified, CTsallis-INF refers to the variant with fractional reduced-variance estimates (FRV) and $\tau=0.0001$.

\paragraph{Algorithms and experimental protocol.}
We use the smooth regularizer $\psi_t$ in \eqref{eq:smooth} with two values of the hyperparameter $\tau\in\{0.0001,0.1\}$. For each value of $\tau$ we use both the reduced-variance (RV) estimator with cutoff $16/t$ and the FRV baseline in \eqref{eq:baselines}. Throughout, we use $c=0.7$ for all Tsallis-INF variants. The faint dashed line on the graphs marks the median regret of CTsallis-INF with FRV and $\tau=0.0001$.

We compare the main algorithm's results to ablations: CTsallis-Action and CTsallis-Mediator. For them we replace $\psi_t$ in \eqref{eq:ftrl} by $\psi_{\mathcal A}$ and $\psi_{\mathcal J}$, respectively. Both use the same mediator feedback and RV estimator. These ablations allow us to compare the contributions of regularization in the two spaces. Standard Tsallis-INF \citep{ZS21} learns directly from actions to losses, ignoring the mediator, and uses the RV cutoff $16/(c^2t)$ on the action probabilities.

We compare to EXP4 with mediator feedback (EXP) using the best-of-both-worlds learning rate of \citet[Theorem~3]{eldowa2024information}, and the stability-penalty matching algorithm (SPM) of \citet[Theorem~29, Rule~2]{ito2024adaptive}, treating actions as experts and mediators as arms. 

We also include Phased Elimination (PE) of \citet{liu2024causal}, Causal UCB (CUCB) and Causal Thompson Sampling (CTS) of \citet{lu2020regret}, and Causal UCB2 (CUCB2) of \citet{nair2021budgeted} whenever the actions have common support.

Unless stated otherwise, we report cumulative pseudo-regret $\sum_{t=1}^T\Delta_\A(A_t)$ at $T=30{,}000$ over 30 paired runs. Each point represents one run. Boxes show the median and interquartile range.\footnote{See the \href{https://anonymous.4open.science/r/Mediator-FC43/README.md}{anonymous replication repository} for the experimental setup.}

\paragraph{Insights}
From main text:
\begin{itemize}
    \item \textbf{CTsallis-INF is robust to nonstationarity, in contrast to CTS nor CUCB2.} We start with a simple environment in which every action reaches every mediator with positive probability. We vary the common loss level while keeping the optimal actions and all the gaps fixed. CTsallis-INF is competitive under stationarity and remains stable under both deterministic and random switching of levels, whereas CTS and CUCB2 deteriorate sharply. We corroborate this finding on 70 random graphs of varying size, density and topology structure. Moving from stationary to switching losses on these graphs increases median normalized regret from $0.117$ to $0.126$ for CTsallis-INF and from $0.085$ to $0.385$ for CTS.

    \item \textbf{Robustness to nonstationarity might outweigh use of the mediator feedback.} Classical Tsallis-INF learns directly from actions to losses, ignoring the mediator. In our first experiment it achieves lower median regret than CUCB, PE, EXP4 and SPM even under stationarity. Under deterministic switching it also outperforms CTS and CUCB2. CTsallis-INF combines both advantages and achieves lower median regret than classical Tsallis-INF in all 30 distinct settings in which we compare the two.
    
    \item \textbf{CTsallis-INF adapts to the more favorable of the two complexities.} We exchange the roles of actions and mediators on the same graph. CTsallis-Action performs better when actions correspond to vertices and CTsallis-Mediator when they correspond to edges. In all six instances the median regret of CTsallis-INF is closer to that of the better of the two. 

    \item \textbf{CTsallis-INF achieves the lowest mean regret on real world data.} We evaluate the algorithms on data from Tennessee's randomized class-size study, where the empirically optimal class type reaches every mediator. Over five runs, mean cumulative pseudo-regret is $0.36$ for CTsallis-INF, compared with $0.64$ for CTS, the closest competitor, and $40.09$ for classical Tsallis-INF.

    \item \textbf{CTsallis-INF retains the benefit of mediator feedback when we estimate $\bM$ online.} We experimentally relax the assumption that the mechanism $\bM$ is known. We induce the misspecificication in a natural way, by warm-starting it with a small historical sample. Across all four main experiments, we find that the benefits of mediator feedback, robustness to nonstationarity and adaptation to the more favorable of the two complexities persist when $\bM$ is estimated online. In particular, Causal Tsallis-INF achieves lower median regret than Tsallis-INF, EXP4 and SPM in all 15 settings at both initial sample sizes considered. In some cases CTS and in all cases CUCB2 (algorithms performing well in stationary environments) are more sensitive to misspecification and lose on quality of choices compared to Causal Tsallis-INF.
    \end{itemize}
    From Appendix \ref{app: experiments}:
    \begin{itemize}
    \item \textbf{Fractional RV can help when observing a mediator requires playing a suboptimal action.} We keep the mechanism and the gap sizes fixed and change which of two actions is optimal. When the optimal action reaches only one of the two mediators, replacing RV by FRV reduces mean regret by $7.6\%$ and $11.7\%$ at $\tau=0.0001$ and $\tau=0.1$, respectively. When the optimal action reaches both mediators, we observe no clear improvement.

    \item \textbf{CTsallis-INF outperforms EXP4 and SPM even at small channel capacity.} When $\C(\bM)=0.0004$, using the exact capacity reduces the mean regret of EXP4 with the adversarial learning rate from $89.55$ to $1.43$. On the same stochastic instance, mean regret is $90.04$ for SPM and $0.078$ for CTsallis-INF.

    \item \textbf{The regret of CTsallis-INF levels off quickly.} We illustrate the constant-regret guarantee of Theorem~\ref{thm:main} in a simple two-action experiment. When the optimal action reaches both mediators, increasing the horizon tenfold leaves the mean cumulative regret of CTsallis-INF virtually unchanged. The regret of classical Tsallis-INF, which ignores mediator feedback, continues to grow.
\end{itemize}

\subsection{Robustness to nonstationarity}\label{sec:exp-switch}
We use Bernoulli losses whose means depend on the observed mediator. The known transition matrix is
\[
 M_{z,a}=0.7\,\mathds{1}(z=a\bmod|\Z|)+0.3/|\Z|,
\]
where actions and mediators are indexed from zero. We start with $(|\A|,|\Z|)=(80,30)$. Thus, each action has a dominant mediator, with additional feedback shared across all mediators. Repeating columns of $\bM$ lets us vary the number of actions without perturbing the gaps. We give every algorithm all the action labels. CTsallis-INF retains each label in the regularizer, while PE may select a representative of identical columns in its design. This instance has three optimal actions, beyond the uniqueness assumption of our instance-dependent bound.

We experiment with two environments. In the \emph{stationary} environment the mediator means are $(0.45,0.55,\ldots,0.55)$. In the \emph{deterministic switching} environment they alternate between $(0,0.1,\ldots,0.1)$ and $(0.9,1,\ldots,1)$, starting with the former. Segment $k=0,1,\ldots$ lasts for $\lceil 50(1.6)^k\rceil$ rounds. The mechanism, the optimal actions and all the gaps remain fixed. Every suboptimal action has a gap of $0.07$ and every suboptimal mediator a gap of $0.1$. The switching environment therefore provides an example of a causal stochastically constrained adversarial bandit.

\begin{figure}[!htbp]
    \centering
    \includegraphics[width=\linewidth]{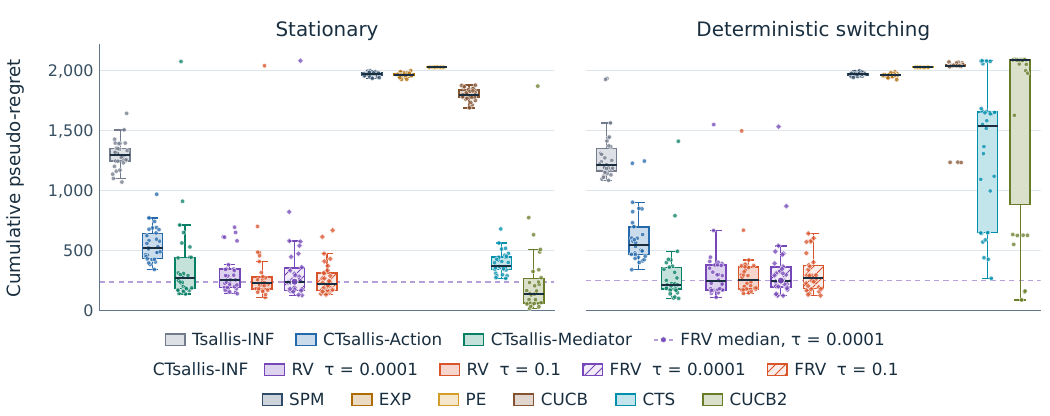}
    \caption{Cumulative pseudo-regret with 80 actions and 30 mediators at $T=30{,}000$ over 30 paired runs. The dashed line marks the median of CTsallis-INF with FRV and $\tau=0.0001$.}
    \label{fig:e1}
\end{figure}

Figure~\ref{fig:e1} shows that CUCB2 achieves the lowest median regret under stationarity. Under switching, its median regret increases from $142.8$ to $2{,}087.5$ and that of CTS from $371.0$ to $1{,}536.9$. In comparison, the median regret of CTsallis-INF changes from $242.1$ to $251.7$. CTsallis-Mediator achieves the lowest median regret under switching ($218.6$). Interestingly, standard Tsallis-INF, which ignores the mediator, outperforms all the algorithms outside the CTsallis family under switching.

\begin{figure}[!h]
    \centering
    \includegraphics[width=\linewidth]{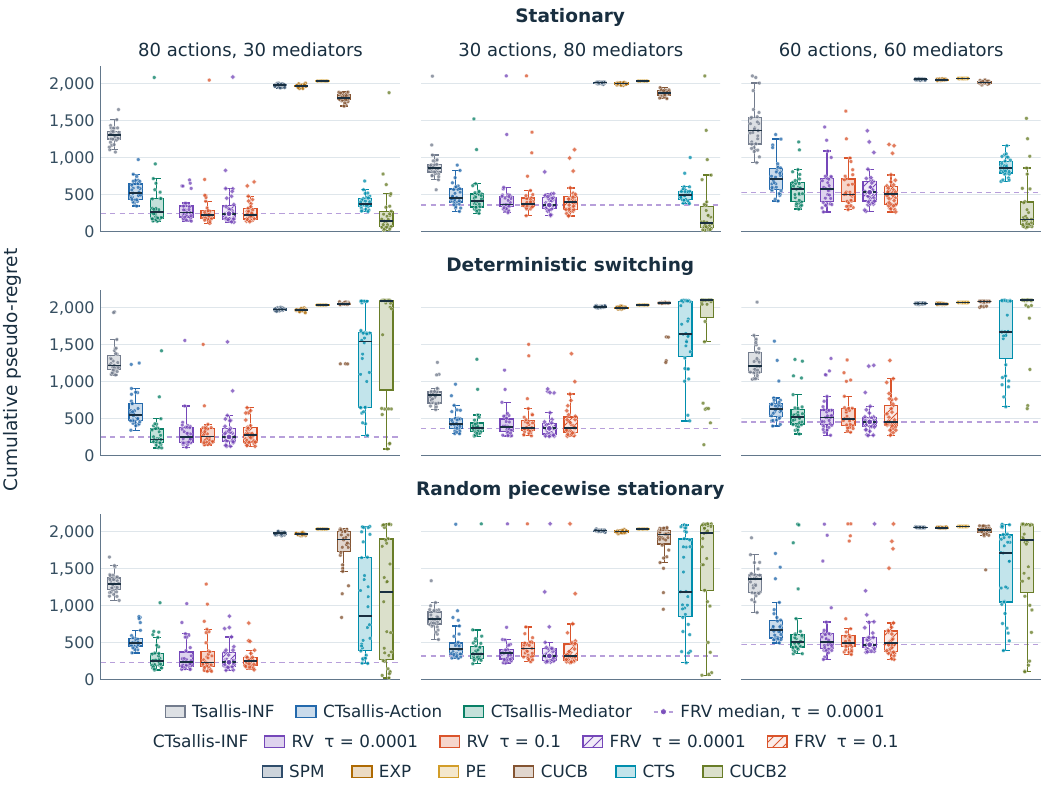}
    \caption{Robustness to nonstationarity for three choices of $(|\A|,|\Z|)$. The two settings in Figure~\ref{fig:e1} are repeated for comparison.}
    \label{fig:e2}
\end{figure}

We extend the experiment to $(|\A|,|\Z|)=(30,80)$ and $(60,60)$. We also consider a \emph{random piecewise stationary} environment. Using the same segment lengths, we add a common shift drawn independently from $\mathrm{Uniform}[-0.45,0.45]$ in each segment to the stationary mediator means. Figure~\ref{fig:e2} shows that the performance of CUCB2 deteriorates under both types of switching. CTsallis-INF has lower median regret than CTsallis-Action and standard Tsallis-INF in all nine settings, including those with more mediators than actions.

\subsection{Robustness to nonstationarity with random graphs}
To see whether the conclusions of our first experiment depend on the particular choice of $\bM$, we repeat the comparison on a wider family of action--mediator graphs, allowing actions to reach only a subset of the mediators.

We sample 70 bipartite graphs with $|\A|,|\Z|\in\{10,30,80\}$. Actions and mediators are randomly partitioned into two balanced communities on each side. Edges are sampled independently with probabilities $d(1+r)$ within communities and $d(1-r)$ across communities, where $d\in\{0.05,0.2,0.4\}$ controls density and $r\in\{0,0.5,1\}$ controls community structure. Each isolated vertex receives a uniformly sampled allowable edge. The positive entries of each column of $\bM$ follow a symmetric Dirichlet distribution with parameter in $\{0.3,1,10\}$.

Independently of the graph, we generate Bernoulli losses with means $\mu(z)=\tfrac12+\lambda x_z$, where $x_z$ are independent uniform draws from $[-1,1]$ and $\lambda\in\{0.03,0.1,0.3\}$. On a subset of 30 graphs selected independently of performance, we also alternate between $\bmu-\min_z\mu(z)\bone$ and $\bmu+(1-\max_z\mu(z))\bone$ using the segment lengths of Section~\ref{sec:exp-switch}. These common shifts preserve all the action gaps.

\begin{figure}[!htbp]
    \centering
    \includegraphics[width=\linewidth]{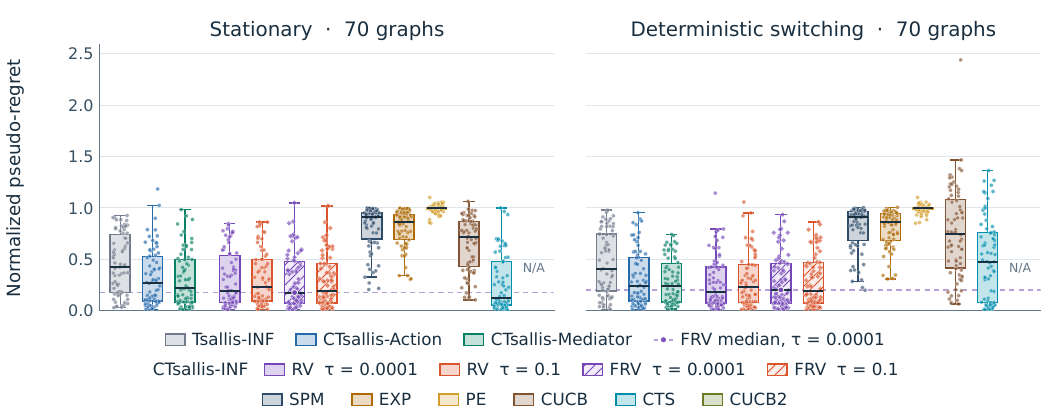}
    \caption{Cumulative pseudo-regret at $T=30{,}000$ divided by the expected regret of uniform action selection on each graph. Each point represents one run on one graph. CUCB2 requires common support.}
    \label{fig:e6}
\end{figure}

Figure~\ref{fig:e6} shows that CTS achieves the lowest median normalized regret under stationarity ($0.126$), followed by CTsallis-INF ($0.178$). Under switching the median is $0.385$ for CTS, $0.280$ for standard Tsallis-INF and $0.126$ for CTsallis-INF. The behavior of CTS under switching is thus similar to what we observed in Figure~\ref{fig:e1}.

\subsection{Adaptation between action and mediator spaces}
We test whether CTsallis-INF adapts to the more favorable of the two complexities. For $v\in\{8,12,16\}$, let $V$ and $E$ denote the vertices and edges of the complete graph $K_v$. We consider vertex actions with edge mediators and edge actions with vertex mediators, respectively. The two mechanisms are
\[
 M^{\mathrm V}_{e,i}=\frac{\mathds{1}(i\in e)}{v-1},
 \qquad
 M^{\mathrm E}_{i,e}=\frac{\mathds{1}(i\in e)}{2}.
\]
An action therefore reveals a uniformly sampled incident edge or endpoint. The cardinalities are $(v,\binom v2)$ and $(\binom v2,v)$. In each setting we choose an optimal vertex $i^\star$ or edge $e^\star$ uniformly and keep it fixed across runs. With $b=0.35$ and $D=0.02$, the stationary Bernoulli means are
\[
 \mu^{\mathrm V}(e)=b+D\frac{v-1}{v-2}\mathds{1}(i^\star\notin e),
 \qquad
 \mu^{\mathrm E}(i)=b+2D\mathds{1}(i\notin e^\star).
\]
Both orientations have a unique optimal action and minimum action gap $D$. Their complexity ratios are
\[
 \frac{S_{\mathcal A}}{S_{\mathcal Z}^{\mathrm a}}
 =
 \begin{cases}
  2(v-1)/(v-2)^2, & \text{vertex actions},\\[2pt]
  (v+5)/2, & \text{edge actions}.
 \end{cases}
\]
Thus, increasing $v$ strengthens the contrast between the two regimes.

\begin{figure}[!ht]
    \centering
    \includegraphics[width=\linewidth]{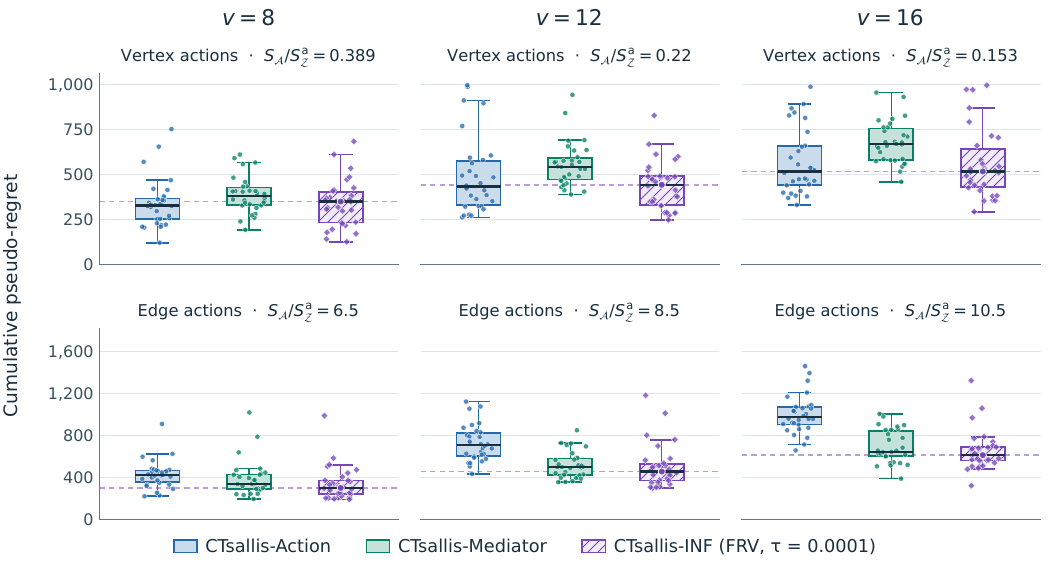}
    \caption{Adaptation of CTsallis-INF to the more favorable complexity. Cumulative pseudo-regret at $T=50{,}000$ over 30 paired runs.}
    \label{fig:adaptive}
\end{figure}

Figure~\ref{fig:adaptive} shows that CTsallis-Action performs better with vertex actions and CTsallis-Mediator with edge actions. For example, at $v=16$ their median regrets are $516.2$ and $667.1$ with vertex actions and $973.7$ and $645.0$ with edge actions. CTsallis-INF achieves $516.7$ and $615.3$, respectively. Its median regret is closer to that of the better ablation in all six settings.

\subsection{Empirical evaluation on Project STAR}
We use the public STAR data from Tennessee's randomized class-size study (1985--1989) \citep{mosteller1995tennessee}. We retain $4{,}298$ students with recorded kindergarten class type and observed first-grade reading and mathematics scores. The three actions are the kindergarten class types, namely regular, regular with an aide, and small. The mediator is the quartile of the average kindergarten reading and mathematics score, with a fifth category for the 299 students with missing scores.

The outcome is the average of first-grade reading and mathematics scores. We convert it into a loss in $[0,1]$ by subtracting its midrank empirical cumulative probability from one. We use the $3{,}999$ complete records as the reference sample, counting ties with weight $1/2$. Higher achievement corresponds to lower loss.

Class size and staffing may affect first-grade achievement through pathways other than recorded kindergarten achievement. We thus evaluate performance in a stationary empirical environment with potentially imperfect mediation.

At each round we sample an entire record uniformly with replacement from the selected class type, revealing the mediator and loss together. Learners receive the exact empirical transition matrix $\bM$. We compute regret using the empirical mean loss of each class type.

\begin{figure}[H]
    \centering
\includegraphics[width=\linewidth]{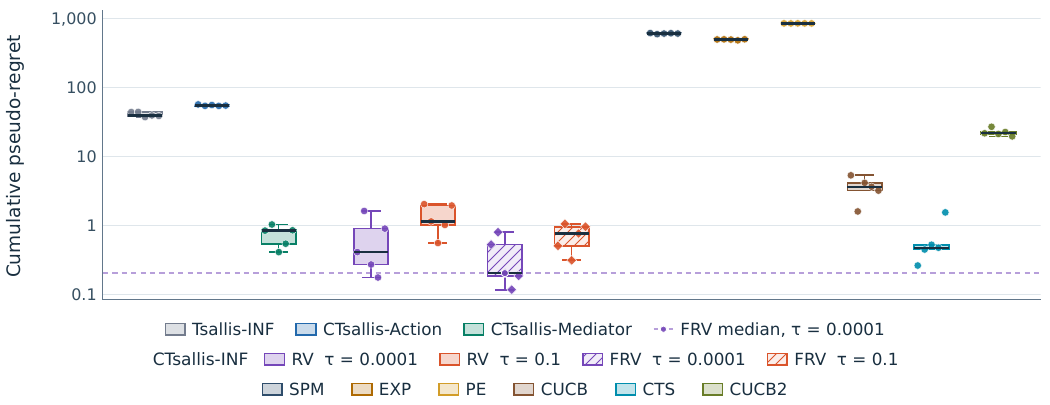}
    \caption{Cumulative pseudo-regret on Project STAR at $T=20{,}000$ over five paired runs. The vertical axis is logarithmic.}
    \label{fig:star}
\end{figure}

Figure~\ref{fig:star} shows that the methods using mediator regularization perform well in this experiment. Mean cumulative pseudo-regret is $0.36$ for CTsallis-INF, $0.73$ for CTsallis-Mediator and $0.64$ for CTS, compared with $40.09$ for Tsallis-INF and $54.26$ for CTsallis-Action. The empirically best action reaches every mediator. With only five runs we regard these comparisons as descriptive.

\subsection{Robustness to estimation error in the mechanism}
So far we have assumed that the learner knows the mechanism $\bM$. We investigate whether our empirical conclusions persist when the learner has to estimate it.

We repeat 15 settings across the four preceding experiments, initializing the estimate of $\bM$ with either 500 or $2{,}000$ action--mediator pairs collected by uniform play, without observing losses. By using historical data way we simulate a realistic misspecification scenario. Each learner subsequently updates its estimate using its own observations.

Let $N_{z,a}$ and $N_a$ denote the number of observations of the pair $(z,a)$ and of action $a$ before round $t$, including the initial sample. We use
\[
 \widehat M_t(z,a)=\frac{N_{z,a}+1/|\Z|}{N_a+1}.
\]
The learner uses the same estimate to select the action and compute the loss estimate before updating the counts. The true mechanism generates the observations and determines the regret.

\begin{table}[!htbp]
\centering
\caption{Percentage reduction in median cumulative pseudo-regret
of CTsallis-INF relative to Tsallis-INF. The last two columns
use online estimates initialized with 500 or $2{,}000$
action--mediator pairs. Dimensions are $|\A|\times|\Z|$ and $v$
is the number of vertices. For the 70 random graphs, we normalize
regret on each graph before taking the median.}
\label{tab:online-summary}
\small
\begin{tabular*}{\linewidth}{@{\extracolsep{\fill}}llrrr@{}}
\toprule
Experiment & Setting & Known $\bM$ & 500 pairs & $2{,}000$ pairs \\
\midrule
Stationary & $80\times30$ & 81.4 & 82.8 & 82.2 \\
           & $30\times80$ & 57.9 & 46.4 & 54.7 \\
           & $60\times60$ & 61.1 & 61.0 & 62.5 \\
\addlinespace
Deterministic switching
           & $80\times30$ & 79.3 & 80.3 & 77.0 \\
           & $30\times80$ & 54.7 & 60.4 & 56.5 \\
           & $60\times60$ & 62.3 & 61.3 & 57.3 \\
\addlinespace
70 random graphs
           & Stationary & 58.4 & 43.2 & 53.6 \\
           & Switching  & 50.3 & 41.3 & 56.4 \\
\addlinespace
$S^a_\mathcal{Z}>S_\mathcal{A}$
           & $v=8$  & 27.6 & 39.2 & 34.8 \\
           & $v=12$ & 21.1 & 28.2 & 28.7 \\
           & $v=16$ & 24.3 & 28.2 & 33.1 \\
\addlinespace
$S^a_\mathcal{Z}<S_\mathcal{A}$
           & $v=8$  & 71.8 & 68.4 & 70.4 \\
           & $v=12$ & 66.1 & 61.1 & 64.4 \\
           & $v=16$ & 60.5 & 39.3 & 59.7 \\
\addlinespace
Project STAR & 5 paired runs & 99.5 & 99.0 & 99.5 \\
\bottomrule
\end{tabular*}
\end{table}

Table~\ref{tab:online-summary} shows that the benefits of mediator feedback persist across all 15 settings at both initial sample sizes. The reduction in median regret relative to classical Tsallis-INF is at least $28\%$ in every case. Even with 30 actions and 80 mediators, starting with only 500 observations yields reductions of $46.4\%$ under stationarity and $60.4\%$ under deterministic switching.

Our other empirical findings persist at both initial sample sizes. On the 70 random graphs, CTS achieves lower median regret under stationarity, whereas CTsallis-INF achieves lower median regret under switching. In all six complete-graph settings, the median regret of CTsallis-INF remains closer to that of the better of the two ablations. Finally, CTsallis-INF retains the lowest mean regret on Project STAR. We provide full experimental results in Appendix~\ref{app:online}. 

Interestingly, estimating the mechanism does not uniformly deteriorate empirical performance. The median regret of CTsallis-INF is lower with
the estimated mechanism than with the known mechanism in 6 of the 15 settings with 500 initial observations and in 7 settings with $2{,}000$ initial observations. We leave understanding this phenomenon to future work.

\begin{figure}[!ht]
    \centering
    \includegraphics[width=\linewidth]{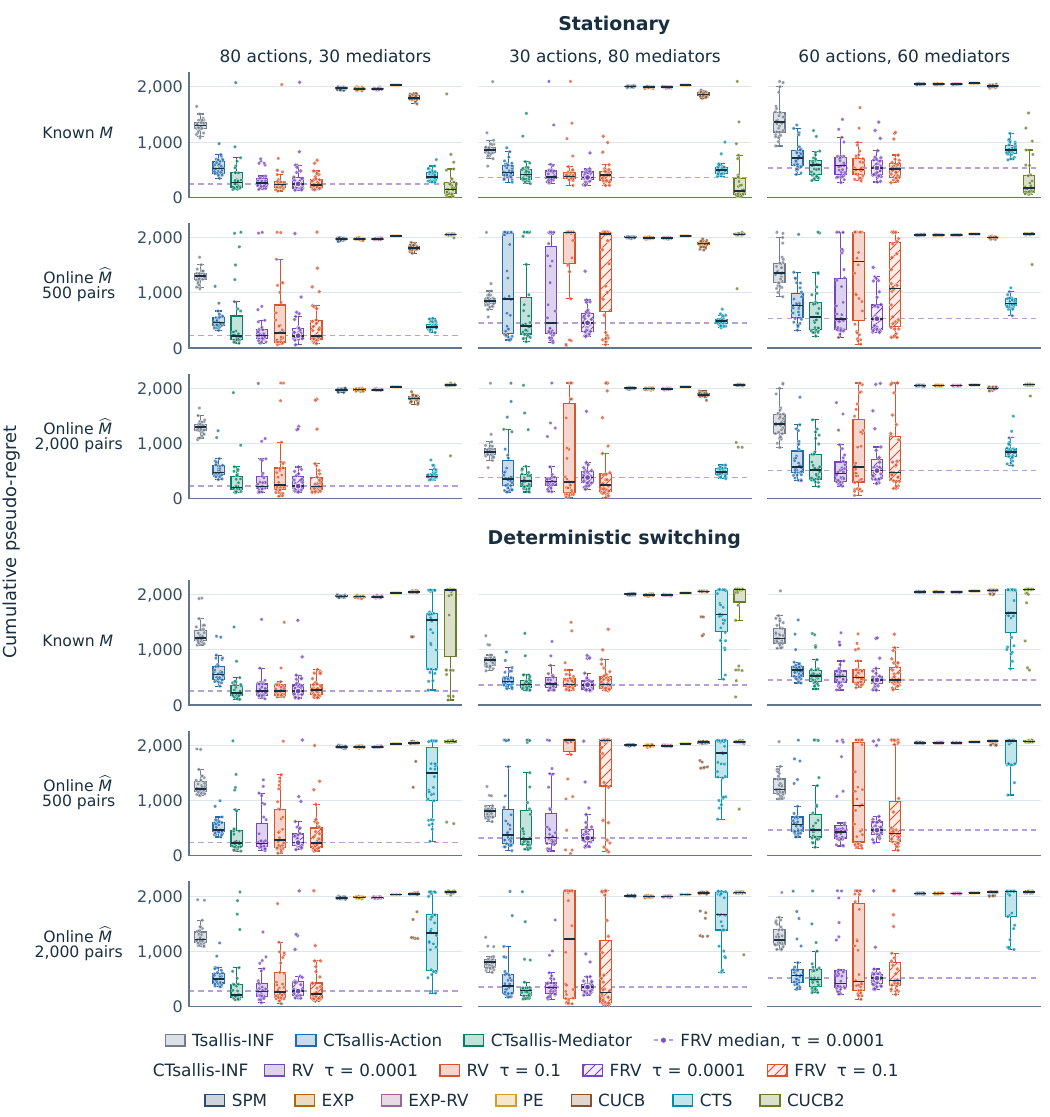}
    \caption{Cumulative pseudo-regret for the known mechanism and for online estimates initialized with 500 or $2{,}000$ observations. The known-mechanism panels repeat the corresponding runs from Figure~\ref{fig:e2} and include EXP-RV.}
    \label{fig:eM6}
\end{figure}

Figure~\ref{fig:eM6} shows that the effect of estimation error can be substantial when mediators outnumber actions. For $(|\A|,|\Z|)=(30,80)$ under switching, increasing the initial sample from 500 to $2{,}000$ reduces the median regret of CTsallis-INF with FRV and $\tau=0.1$ from $2{,}093.3$ to $256.7$. With $\tau=0.0001$, the corresponding medians are $321.4$ and $353.5$. The sensitivity to estimation error thus depends on the smoothing parameter. 

CTsallis family generally retains the benefits of mediator feedback when the transition mechanism is estimated online. We observe that Causal-Tsallis-INF has the lowest cumulative pseudo-regret among almost all the algorithms and settings under misspecification, losing only approximately half of the time to CTS, which is not robust to some nonstationarities. Nevertheless, performance depends on the environment and the amount of initial calibration data. CTsallis-Mediator seems to be more sensitive to misspecification. CUCB2 is highly sensitive to misspecification. 

\section{Conclusions}
Our paper connects the literature on bandits with mediator feedback with the causal bandits literature, and shows that the former can be used to relax the stochasticity assumption behind the latter. We have proposed Causal Tsallis-INF, a causal bandit algorithm that benefits from mediator feedback, automatically adapts to the problem complexity in the action and mediator spaces, and exhibits robustness to adversarial losses and refined regret guarantees in intermediate regimes between stochastic and adversarial. In particular, we show that coverage of all reachable mediators by the unique optimal action alone suffices for constant stochastic regret. In stochastic regimes it performs comparably to the state-of-the-art CTS algorithm, but in contrast to stochastic causal bandit algorithms it retains good regret guarantees when stationarity is violated. It also has tighter regret guarantees in the stochastic case and consistently outperforms EXP4 and SPM empirically in both regimes. We confirm the results from known mechanism setting in a realistically misspecified mechanism setting. A limitation of this algorithm is longer running time.

\paragraph{Future work} Natural extensions include learning with unknown and drifting mechanisms $\bM$, extending instance-dependent guarantees to multiple optimal actions, and studying more general causal graphs.

\newpage
\section*{AI disclosure}
In this work, we used generative AI tools to conceptualize parts of the proofs of the theorems provided [help develop theoretical models or conceptual frameworks, formulate mathematical claims, provide critical ingredients for proving mathematical claims, assist in the writing of proofs] including suggestion on parts of the proofs write-up, as well as implement parts of code for conducting experiments [implement methods].  AI was also used for finding related work pointers. However, AI was not used  for making literature review. We have not used generative AI tools for other tasks with required disclosure [propose or refine hypotheses, design or provide feedback on research  methodology or experiments, assist with translation, clean and reformat dataset, support qualitative and thematic data analysis, interpret results]. In particular, the main ideas and observations of this article are confidently the work of human authors. Finally, AI was not used either to formulate questions for surveys or interviews, nor to create or modify scientific figures or images, nor suggest experimental parameters, nor transcribe recordings of research material, nor summarize or analyse existing literature, nor discover research topics or identify gaps, nor format references, nor suggest a structure for a research paper, nor propose a title or keywords for a research paper. 

We have reviewed all AI-assisted work carefully. AI was definitely not idea generator nor autonomous co-author. The final outcome of this article is driven by the work of human authors. We checked any artifacts of LLM-generated ideas for potential plagiarism through a manual literature survey, LLM-generated parts of the code were verified and tested for correctness by 2 authors, LLM-generated parts of the proof were checked by at least 1 author, and more in some places. We take responsibility for the final content of this work, including text, claims or artifacts produced with the aid of generative AI.

\bibliography{_ICLR/ICLR_references}
\bibliographystyle{iclr2027_conference}

\newpage

\appendix
\section{Appendix}

\subsection{Additional related literature} \label{app:AdRL}
Our work builds heavily on best-of-both-worlds analysis techniques based on self-bounding, pioneered by \citet{ZS21}, as well as the idea of using hybrid regularizers \citep{ZLW19,ZS20,MZS24}. 

Mediator feedback has some similarities to graph feedback \citep{alon2015online}, because playing an action reveals some information about other actions in accordance with a predetermined problem structure, but the two settings are not exactly the same. In graph feedback playing an action reveals the loss of neighboring actions, whereas in mediator feedback it provides some information, but not necessarily complete information about the loss of other actions.  We leave closer study of potential connections between the two settings to future work. By associating every edge in an undirected feedback graph with a mediator variable and assuming that the mediator variable is observed it is possible to obtain an approximate bidirectional mapping between the two settings, but it somewhat distorts the observation probabilities.

Both \citet{eldowa2024information} and \citet{liu2024causal} notice that bandits with mediator feedback resemble linear bandits due to linear relation between the loss and the distribution on mediating states given an action. \citet{liu2024causal} use linear-bandit reduction to establish their regret guarantees. However, the mediator feedback differs
from standard linear-bandit: the learner observes both the sampled mediator and its loss. Indeed, \cite{eldowa2024information} provide a lower bound demonstrating existence of problem instances, where access to mediator feedback yields qualitatively lower regret guarantees compared to what can be achieved with plain scalar feedback of linear bandits. A more favorable lower bound in mediator feedback presence than linear bandits is also established in the best arm identification task \citep{shahverdikondori2025optimal} (their algorithm exploits attainable mediator distributions and illustrates the benefit of retaining mediator observations).

A related but different adaptation question is whether the post-action context is the mediator (satisfies the separator condition versus there is a direct influence of action on the loss $A\rightarrow \ell$ that goes around $Z$) \citep{bilodeau2022adaptively,liu2024causal}.
These works seek guarantees that adapt to the presence or absence of this structure. We assume separation throughout and study adaptation to the loss regime and to the more favorable exploration complexity in the action or attainable mediator space.

Nonstationary causal bandits have also been studied with two different angles. \citep{alami2022non} demonstrate adaptation to piecewise-stationary environments experimentally, but leave theoretical
regret bounds to future work. \citet{kwon2026non} address which variables to intervene
on when interventions affect both current and future
rewards. Their guarantees concern the intervention search space, while learning performance is evaluated empirically without regret bounds.

\subsection{Pseudocode of the variants and the final proposed Causal Tsallis-INF and ablations} \label{app:pseudocode}
In the main text appear \emph{CTsallis-INF} and its ablations \emph{CTsallis-Action} and \emph{CTsallis-Mediator}. We give a common pseudocode for all three variants in Algorithm \ref{alg:ctsallis}.

For CTsallis-Action, the FTRL update reduces to a one-dimensional scalar root-finding problem for the simplex Lagrange multiplier (as in standard Tsallis-INF). Once mediator-space regularization is added, this scalar reduction no longer applies; we describe how to solve the resulting optimization problem in Appendix~\ref{asec:practical}. 
\begin{algorithm}[htp]
\caption{Causal Tsallis-INF and its ablations}
\label{alg:ctsallis}
\begin{algorithmic}[1]

\Require Known mechanism $\bM$, coefficient $c>0$ and variant
    $v\in\{\mathrm{Action},\mathrm{Mediator},\mathrm{INF}\}$
\Require For $v=\mathrm{INF}$, choose $\tau\in(0,1)$ and
    either RV (with $\sigma_0=c/(1+\sqrt\tau)^2>1/4$ in Theorem~\ref{thm:main}) or FRV. Both ablations use RV.

\State $\widehat{\bar\bL}_0\gets\vzero$

\For{$t=1,2,\ldots$}

    \State $\displaystyle
    \psi_t^{(v)}(\bp)\gets
    \begin{cases}
        \psi_{\mathcal A}(\bp)
            & v=\mathrm{Action},\\
        \psi_{\mathcal J}(\bp)
            & v=\mathrm{Mediator},\\
        -F_\tau\!\left(-\psi_{\mathcal A}(\bp),
                       -\psi_{\mathcal J}(\bp)+\frac1t\right)
            & v=\mathrm{INF}.
    \end{cases}$

    \State $\displaystyle
        \bp_t\in\argmin_{\bp\in\Delta^{|\mathcal A|-1}}
        \left\{
        \left\langle\widehat{\bar\bL}_{t-1},\bp\right\rangle
        +c\sqrt t\,\psi_t^{(v)}(\bp)
        \right\}$

    \State $\bq_t\gets\bM\bp_t$

    \ForAll{$z\in\mathcal Z$}
        \If{FRV is selected}
            \State $\displaystyle
                s_{t,z}\gets
                \frac{c\sqrt{tq_t(z)}}{(1+\sqrt\tau)^2}$
            \State $\displaystyle
                B_t(z)\gets
                \min\left\{
                \frac{s_{t,z}}4,\,
                \frac{s_{t,z}}
                {1+s_{t,z}+\sqrt{1+s_{t,z}^2}}
                \right\}$
        \Else
            \State $B_t(z)\gets
                \tfrac12\mathds{1}\!\left(q_t(z)\ge16/t\right)$
        \EndIf
    \EndFor

    \State Sample $A_t\sim\bp_t$, play $A_t$,
        and observe $(Z_t,\ell_t(Z_t))$

    \State Set $\bB_t\gets(B_t(z))_{z\in\Z}$ and $\widehat\bell_t\gets\bB_t$

    \State $\displaystyle
        \widehat\ell_t(Z_t)\gets B_t(Z_t)
        +\frac{\ell_t(Z_t)-B_t(Z_t)}{q_t(Z_t)}$

    \State $\widehat{\bar\bL}_t\gets
        \widehat{\bar\bL}_{t-1}+\bM^\top\widehat\bell_t$

\EndFor
\end{algorithmic}
\end{algorithm}

\noindent\textbf{Derivation of the fractional reduced-variance baseline.}
In the FTRL regret analysis (Appendix~\ref{app:main-proof}), any predictable baseline $b=B_t(z)\in[0,1]$ keeps the estimator $\widehat\ell_t(z)=b+\mathds{1}(Z_t=z)(\ell_t(z)-b)/q_t(z)$ conditionally unbiased, so $b$ does not alter the expected loss at a fixed iterate; in the FTRL bound, it enters directly through the one-round \emph{stability term}, which measures how much the noisy residual $(\ell_t(z)-b)/q_t(z)$ can shift the iterate against the curvature of $c\sqrt t\,\psi_t$. We therefore choose $b$ to minimize a tight single-coordinate stability surrogate after separating the predictable baseline from the signed residual (Lemma~\ref{lem:app-conjugates}(b)).

At mediator $z\in\Z$ with probability $q=q_t(z)$ and local curvature scale $s=s_{t,z}=\sigma_0\sqrt{tq}$, relaxing the mediator-branch simplex optimization to $y\ge 0$ uses the single-coordinate Tsallis curvature $\sigma_0\sqrt t\,(\sqrt y-\sqrt q)^2/(2\sqrt q)$ (and the action branch obeys the same scalar denominator condition $1+2(\ell_t(z)-b)/s>0$ because $M_{z,a}\sqrt{p_t(a)}\le\sqrt{q_t(z)}$; see Lemma~\ref{lem:app-conjugates}(c)). By Lemma~\ref{lem:app-conjugates}, \eqref{eq:app-sqrt-exact}, the expected single-coordinate residual stability surrogate (weighted by the observation probability $q$) factors into two parts:
\[
    q\cdot\sup_{y\ge 0}
    \left\{
        \frac{\ell_t(z)-b}{q}\left(q-y\right)
        -\sigma_0\sqrt t\,\frac{\left(\sqrt y-\sqrt q\right)^2}{2\sqrt q}
    \right\}
    =
    \underbrace{\frac{\sqrt q}{\sigma_0\sqrt t}}_{\text{independent of }b}
    \;\cdot\;
    \underbrace{\frac{2\left(\ell_t(z)-b\right)^2}{1+2\left(\ell_t(z)-b\right)/s}}_{\text{controlled by }b}\,,
\]
provided $1+2(\ell_t(z)-b)/s>0$. Because the first factor is fixed by the current iterate, minimizing the stability bound over $b$ reduces to minimizing the worst-case value of the second factor over the unknown loss $\ell_t(z)\in[0,1]$. Since the worst case is attained at one of the two endpoints $\ell_t(z)\in\{0,1\}$, the baseline design problem is
\[
    \min_{\substack{0\le b\le 1\\2b<s}}\;
    \max\left\{
        \underbrace{\frac{2b^2}{1-2b/s}}_{\ell_t(z)=0},\;
        \underbrace{\frac{2\left(1-b\right)^2}{1+2\left(1-b\right)/s}}_{\ell_t(z)=1}
    \right\}.
\]

Here increasing $b$ lowers the positive-residual cost at $\ell_t(z)=1$ but raises the negative-residual cost at $\ell_t(z)=0$, which diverges as $b\uparrow s/2$. Balancing the two endpoints gives the unique minimax baseline $b^\star(s)\in(0,\min\{1/2,s/2\})$:
\[
    \frac{2b^2}{1-2b/s}=\frac{2\left(1-b\right)^2}{1+2\left(1-b\right)/s}
    \;\Longleftrightarrow\;
    2b^2-2\left(1+s\right)b+s=0\,.
\]
Solving the quadratic for the unique feasible root in $(0,1/2)$ and rationalizing the numerator gives
\[
    b^\star(s)
    =
    \frac{1+s-\sqrt{1+s^2}}{2}
    =
    \frac{s}{1+s+\sqrt{1+s^2}}\,.
\]
However, as $s\to 0^+$ we have $b^\star(s)\approx s/2$, so the denominator $1-2b^\star(s)/s$ approaches $0$. To keep a uniform positive margin away from zero, we cap $b^\star(s)$ at $s/4$ (ensuring $1-2b/s\ge 1/2$), yielding $B_t^{\mathrm{FRV}}(z)=\min\{s/4,\,b^\star(s)\}$ in \eqref{eq:baselines}.

\subsection{Comparing the two mediator complexities.} \label{app:CompSz}
We have two mediator complexities $S_{\mathcal Z}$ and $S_{\mathcal Z}^{\mathrm{a}}$.  The two complexities use different reference points. $S_{\mathcal Z}$ measures mediator gaps relative to the best \emph{mediator}, whereas $S_{\mathcal Z}^{\mathrm{a}}$ uses the excess loss relative to the best \emph{action}. Moreover, $S_{\mathcal Z}$ counts every suboptimal mediator, whereas $S_{\mathcal Z}^{\mathrm{a}}$ counts only mediators outside $\operatorname{supp}(\bM_{\cdot,a^\star})$.
Mediators in this support continue to be observed when the learner exploits the optimal action, without incurring action regret.

As in the main text, we assume in this comparison that both the optimal action $a^\star$ and the best mediator $z^\star$ are unique. We say that $z^\star$ is perfectly controllable if some action produces it with probability one; since such an action attains the minimum mediator loss, uniqueness of $a^\star$ implies $\bq^\star=\bM_{\cdot,a^\star}=\be_{z^\star}$.
In this case, Cauchy--Schwarz gives
\[
S_{\mathcal Z}^{\mathrm{a}}
\le \sum_{z\ne z^\star}\frac{1}{\Delta_{\mathcal Z}(z)}\,.
\]
Equality holds if every mediator can be produced with probability
one by some action: mixing these actions can then generate any
distribution over mediators, including a distribution attaining
equality in the Cauchy--Schwarz bound.

Nevertheless, there is no general ordering between the two complexities. The complexity $S_{\mathcal Z}^{\mathrm{a}}$ can be smaller: some mediators need no additional exploration, and the
mechanism restricts which distributions over the remaining mediators
can be generated. In particular, full mediator support of the optimal action gives $S_{\mathcal Z}^{\mathrm{a}}=0$.
If the best mediator is perfectly controllable, so that $\bM_{\cdot,a^\star}=\be_{z^\star}$, the two reference losses coincide: $\langle \bM\bp-\bM_{\cdot,a^\star},\bmu\rangle =\sum_{z\ne z^\star}(\bM\bp)_z\Delta_{\mathcal Z}(z)$.
Cauchy--Schwarz then gives $S_{\mathcal Z}^{\mathrm{a}}\le S_{\mathcal Z}$.
Equality holds when every mediator can be produced with probability one by some action, for example, when $\bM=\bI$. Conversely, $S_{\mathcal Z}^{\mathrm{a}}$ can be larger because two actions can have nearly equal average losses while producing very different mediator distributions. A suboptimal action may produce a high-loss mediator that the optimal action never produces, but compensate by also producing the lowest-loss mediator more often. The probability of the unsupported mediator then remains substantial, while the difference between the two actions' average losses is small. In the definition of $S_{\mathcal Z}^{\mathrm{a}}$, this gives a substantial numerator divided by a small action gap.

\paragraph{Numerical example.}
Consider two actions and three mediators with
\[
\bmu=
\begin{pmatrix}
0\\[1mm]1/2\\[1mm]1
\end{pmatrix},
\qquad
\bM=
\begin{pmatrix}
1/2 & 3/4-\varepsilon\\
1/2 & 0\\
0   & 1/4+\varepsilon
\end{pmatrix},
\qquad 0<\varepsilon<3/4\,.
\]
The first action has mean loss $1/4$, whereas the second has mean
loss $1/4+\varepsilon$. Thus $a^\star=1$ is uniquely optimal,
$\Delta_{\mathcal A}(2)=\varepsilon$, and $\mathcal U=\{3\}$.
For every $\bp$ with $p(2)>0$,
\[
\Gamma(\bp)=\langle \bM\bp-\bM_{\cdot,a^\star},\bmu\rangle=\varepsilon p(2),
\qquad
\left(\sum_{z\in\mathcal U}\sqrt{(\bM\bp)_z}\right)^2
=(1/4+\varepsilon)p(2)\,.
\]
Consequently,
\[
S_{\mathcal Z}=3,
\qquad
S_{\mathcal Z}^{\mathrm{a}}
=\frac{1/4+\varepsilon}{\varepsilon}
=1+\frac{1}{4\varepsilon}\,.
\]
Three choices illustrate all possible orderings:
\[
\begin{array}{c|c|c|c}
\varepsilon
& S_{\mathcal Z}
& S_{\mathcal Z}^{\mathrm{a}}
& \text{Comparison}\\ \hline
1/4  & 3 & 2 & S_{\mathcal Z}>S_{\mathcal Z}^{\mathrm{a}}\\
1/8  & 3 & 3 & S_{\mathcal Z}=S_{\mathcal Z}^{\mathrm{a}}\\
1/20 & 3 & 6 & S_{\mathcal Z}<S_{\mathcal Z}^{\mathrm{a}}
\end{array}
\]

The mediator losses, and hence $S_{\mathcal Z}$, are unchanged across
these examples. As $\varepsilon\downarrow0$, the actions become nearly
tied while the second action still assigns approximately $1/4$ of its
probability to the unsupported mediator. Thus
$S_{\mathcal Z}^{\mathrm{a}}\to\infty$ while $S_{\mathcal Z}=3$.

For $\varepsilon=1/4$, the second action produces mediators $1$
and $3$ with probabilities $1/2$ each.
Relative to the optimal action, it replaces mediator $2$ by the
higher-loss mediator $3$. Its action gap is $1/4$, and its probability
of producing the only unsupported mediator is $1/2$, giving
$S_{\mathcal Z}^{\mathrm{a}}=2$.
Unlike $S_{\mathcal Z}$, this complexity does not separately count
mediator $2$, which is already observed under the optimal action.

For $\varepsilon=1/20$, the second action instead produces mediators
$1$ and $3$ with probabilities $7/10$ and $3/10$.
Its increased probability of producing the best mediator partly
compensates for its probability of producing the worst mediator.
Its mean loss is therefore only $3/10$, compared with $1/4$ for the
optimal action. The small action gap $1/20$, together with unsupported
probability $3/10$, gives $S_{\mathcal Z}^{\mathrm{a}}=6$.

\subsection{Intuition on how the structure governs complexity of learning beyond gaps} \label{intuition}
Consider two actions, three mediators and the mechanism
\[
\bM=
\begin{pmatrix}
1 & 1/3\\
0 & 1/3\\
0 & 1/3
\end{pmatrix}.
\]
Action~$1$ always produces mediator~$1$, whereas
action~$2$ produces each of the three mediators with
equal probability. We consider independent Bernoulli
mediator losses with mean vectors
\[
\bmu^{\mathrm{I}}=(0.5,0.6,0.7)^\top,\qquad
\bmu^{\mathrm{II}}=(0.5,0.4,0.3)^\top,\qquad
\bmu^{\mathrm{III}}=(0.3,0.4,0.5)^\top.
\]
The three instances are summarized in
Table~\ref{tab:mediator-separation}.

\begin{table}[!htbp]
\centering
\small
\caption{Three stochastic instances with the same
mechanism, action complexity and positive suboptimality
gap values in both spaces. The attainable mediator
complexity vanishes only in Instance~II, where the
optimal action covers every mediator.}
\label{tab:mediator-separation}
\renewcommand{\arraystretch}{1.2}
\begin{tabular*}{\linewidth}{
    @{\extracolsep{\fill}}lccc@{}}
\toprule
& Instance I & Instance II & Instance III \\
\midrule
Mediator means
& $(0.5,0.6,0.7)$
& $(0.5,0.4,0.3)$
& $(0.3,0.4,0.5)$ \\
Expected action losses
& $(0.5,0.6)$
& $(0.5,0.4)$
& $(0.3,0.4)$ \\
Optimal action
& $1$ & $2$ & $1$ \\
Positive action gap
& $0.1$ & $0.1$ & $0.1$ \\
Positive mediator gaps
& $0.1,\,0.2$ & $0.1,\,0.2$ & $0.1,\,0.2$ \\
$S_{\A}$
& $10$ & $10$ & $10$ \\
$S_{\Z}^{\mathrm a}$
& $40/3$ & $0$ & $40/3$ \\
\bottomrule
\end{tabular*}
\end{table}

\paragraph{Complexity measures.}
All three instances have a unique optimal action,
an action gap of $0.1$ and positive mediator gaps
of $0.1$ and $0.2$. Consequently, $S_{\A}=10$
in all three instances.

In Instances~I and~III, action~$1$ is optimal and
$\mathcal U=\{2,3\}$. For any action distribution
$\bp=(1-p,p)^\top$ with $p>0$, we have
$\Gamma(\bp)=0.1p$ and
$(\bM\bp)_2=(\bM\bp)_3=p/3$. Hence,
\[
S_{\Z}^{\mathrm a}
=
\sup_{p\in(0,1]}
\frac{\left(2\sqrt{p/3}\right)^2}{0.1p}
=
\frac{40}{3}.
\]
In Instance~II, action~$2$ is optimal and covers
all three mediators. Consequently,
$\mathcal U=\varnothing$ and
$S_{\Z}^{\mathrm a}=0$.

\begin{proposition}[Separation between feedback models]
\label{prop:mediator-separation}
Consider the three stochastic instances in
Table~\ref{tab:mediator-separation}, and run Causal Tsallis-INF with the parameters of Theorem~\ref{thm:main}.
\begin{enumerate}
    \item[(a)] On Instance~I, every uniformly consistent
    algorithm with mediator feedback incurs
    $\Omega(\log T)$ regret. Causal Tsallis-INF
    achieves $\Theta(\log T)$ regret on this instance.

    \item[(b)] On Instance~II, Causal Tsallis-INF
    achieves $O(1)$ regret.

    \item[(c)] On the same Instance~II, every uniformly
    consistent algorithm observing only the incurred
    loss, even with knowledge of $\bM$, incurs
    $\Omega(\log T)$ regret.
\end{enumerate}
\end{proposition}

\paragraph{Discussion.}
The comparison between Instances~I and~II shows
that the mechanism, its rank and the positive
suboptimality gap values in both spaces are
insufficient to characterize the difficulty of
learning. Which action is optimal determines
whether the learner can continue to gather
information about all mediators without incurring
regret.

The comparison between Instances~II and~III
further illustrates the value of retaining
mediator observations. On Instance~II, playing
the optimal action provides information about
the expected loss of the suboptimal action through
observations of mediator~$1$. This information
is lost when the learner observes only the
marginal loss of the selected action.

Consequently, access to mediator feedback can
change the achievable regret from logarithmic
to constant even when $|\Z|>|\A|$. The example
also illustrates why reducing causal bandits
to linear bandits with scalar loss feedback
can discard information that is essential for
achieving instance-dependent regret guarantees.

\begin{proof}
For part~(a), consider Instances~I and~II with mediator
feedback. The observation distributions of action~$1$
are identical, whereas the KL divergence between the
observation distributions of action~$2$ is
\[
d_1=\frac{1}{3}\left(
\operatorname{kl}(0.6,0.4)
+\operatorname{kl}(0.7,0.3)
\right).
\]
For part~(c), consider Instances~II and~III under
scalar loss feedback. Action~$2$ produces a Bernoulli
loss with mean $0.4$ in both instances, whereas the
KL divergence between the scalar loss distributions
of action~$1$ is
\[
d_2=\operatorname{kl}(0.5,0.3).
\]

In either comparison, let $\P$ and $\mathbb Q$ denote
the respective interaction laws, let $a$ be the
action that is suboptimal under $\P$ and optimal
under $\mathbb Q$, and let $N_a(T)$ be its number
of plays. By the chain rule of relative entropy,
\[
\KL(\P\,\|\,\mathbb Q)=d\,\E_{\P}[N_a(T)],
\]
where $d=d_1$ or $d=d_2$, respectively.

Uniform consistency implies that for every
$\alpha\in(0,1)$,
\[
\E_{\P}[N_a(T)]=o(T^\alpha),
\qquad
T-\E_{\mathbb Q}[N_a(T)]=o(T^\alpha).
\]
Applying the data-processing inequality to
$N_a(T)/T$ and using \eqref{eq:lb-kl-bounds},
as in the proof of Proposition~\ref{prop:lb-stoch},
yields
\[
\liminf_{T\to\infty}
\frac{\Reg_T(\P)}{\log T}
\geq \frac{0.1}{d}>0.
\]

Finally, Theorem~\ref{thm:main} guarantees
$O(\log T)$ regret on Instance~I and $O(1)$
regret on Instance~II. Causal Tsallis-INF is
uniformly consistent on this two-action mechanism,
since every stochastic instance either has a
unique optimal action or incurs zero pseudo-regret.
This establishes all three claims.
\end{proof}

\subsection{Remaining experiments} \label{app: experiments}

\paragraph{Hyperparameter calibration.}
We conducted preliminary runs on the stationary setting of Section~\ref{sec:exp-switch} to examine how the regularization coefficient $c$ in \eqref{eq:ftrl} affects empirical performance. Outside those preliminary runs, all hyperparameters were held fixed across all reported experiments. Specifically, for CTsallis-INF we use the smooth regularizer of \eqref{eq:smooth} in \eqref{eq:ftrl},
\[
    c\sqrt{t}\,\psi_t\left(\bp\right)
    =
    -c\sqrt{t}\,F_\tau\!\left(
        -\psi_{\mathcal A}\left(\bp\right),\,
        -\psi_{\mathcal J}\left(\bp\right)+\frac{1}{t}
    \right),
    \qquad
    c=0.7,
    \qquad
    \tau\in\left\{0.0001,\,0.1\right\},
\]
together with both the threshold RV baseline with cutoff $16/t$ in \eqref{eq:estimator-g} and the FRV baseline in \eqref{eq:baselines} (taking FRV with $\tau=0.0001$ as the default CTsallis-INF configuration in the main-text summaries). The ablations CTsallis-Action and CTsallis-Mediator replace $\psi_t$ by $\psi_{\mathcal A}$ and $\psi_{\mathcal J}$, respectively, using the same regularization coefficient $c=0.7$ and threshold RV cutoff $16/t$, while standard Tsallis-INF uses the same $c=0.7$ with action-space RV cutoff $16/(c^2 t)$. These comparisons therefore evaluate fixed hyperparameter configurations across diverse information structures rather than instance-tuned settings.

In Theorem~\ref{thm:main}, the adversarial and self-bounding guarantees hold for every $c>0$ and $\tau\in(0,1)$ under the FRV baseline, and under the threshold RV baseline whenever $\sigma_0=c/(1+\sqrt{\tau})^2>1/4$. Indeed, our fixed choice $c=0.7$ satisfies this threshold condition for both tested smoothing parameters: $\sigma_0=0.7/(1.01)^2\approx 0.686$ at $\tau=0.0001$ and $\sigma_0=0.7/(1+\sqrt{0.1})^2\approx 0.404$ at $\tau=0.1$. In our proof (Theorem~\ref{thm:app-csb}), the leading logarithmic coefficient is $\kappa=(c/2+2\nu(1+\sqrt{\tau})^2(1+\chi\sqrt{\tau}\,\ind\{S_\Z^{\mathrm a}>S_\A\})/c)^2$, where $\nu\ge 1$ is the baseline stability factor from Appendix~\ref{app:stability-adv} ($\nu=1$ for all $c>0$ under FRV and whenever $\sigma_0\ge 1/3$ under threshold RV, which holds for both tested configurations) and $\chi=2\sqrt{v_0}(1-v_0)/(1+v_0)\approx 0.6006$ ($v_0=\sqrt{5}-2$). Hence, for fixed $\tau\in(0,1)$ and either baseline, $\kappa$ is uniquely minimized at $c=2(1+\sqrt{\tau})\sqrt{1+\chi\sqrt{\tau}\,\ind\{S_\Z^{\mathrm a}>S_\A\}}$ (giving $c\approx 2.02\text{--}2.03$ and $\kappa\approx 4.08\text{--}4.10$ at $\tau=0.0001$, versus $c\approx 2.63\text{--}2.87$ and $\kappa\approx 6.93\text{--}8.25$ at $\tau=0.1$; at our fixed $c=0.7$, $\kappa\approx 10.66\text{--}10.77$ at $\tau=0.0001$ and $\kappa\approx 28.09\text{--}38.94$ at $\tau=0.1$). There is a trade-off in $\tau$: smaller $\tau$ (such as $0.0001$) strictly reduces the leading logarithmic factor $\kappa$ while Corollary~\ref{cor:app-stationary-const} guarantees a $\tau$-independent constant bound in stationary stochastic full-positive environments, whereas moderate $\tau$ (such as $0.1$) keeps the general self-bounding additive constant $K$ in Theorem~\ref{thm:app-csb} moderate by preserving local action curvature proportional to $\gamma_\tau=\min\{\tau,1/(2(1+\sqrt{\tau})^2)\}$. Empirically, we consistently observe much stronger performance with $c<1$ across all environments we have tested, motivating sharper finite-time constants without invalidating the guarantees of Theorem~\ref{thm:main}.

\subsection{Online estimation of the mechanism}
\label{app:online}

\paragraph{Estimation procedure.}
For each run, we sample $2{,}000$ actions uniformly and
draw the corresponding mediators according to $\bM$.
All algorithms share the same initial sample. For the
smaller sample size, we use the first 500 observations.
The initial sample contains no losses and precedes the
$T$ rounds over which we measure regret.

Let $N_{z,a}$ and $N_a$ denote the number of observations
of the pair $(z,a)$ and of action $a$ before round $t$,
including the initial sample. We use
\[
    \widehat M_t(z,a)
    = \frac{N_{z,a}+1/|\Z|}{N_a+1}.
\]
Each learner uses the same estimate for action selection
and loss estimation before updating its counts with
the newly observed pair $(Z_t,A_t)$. PE updates its
design at phase boundaries. The true mechanism generates
the observations and determines the regret.

We additionally include EXP-RV, which replaces the
importance-weighted estimator in EXP with the RV
estimator.

\paragraph{Experimental protocol.}
We repeat the six stationary and deterministic switching
settings of Section~\ref{sec:exp-switch}, the two loss
schedules on the same 70 random graphs, the six
complete-graph settings and Project STAR. The known-mechanism results are repeated for comparison.

For the random graphs we use normalized
pseudo-regret. Classical Tsallis-INF ignores the mediator, so its results are identical across the three conditions.

\subsubsection{Sensitivity to the initial sample size}

Increasing the initial sample size from 500 to $2{,}000$ observations reduces the median regret of CTsallis-INF in 10 of the 15 settings. The effect of the initial sample size can depend substantially on the smoothing parameter $\tau$.

For example, for $(|\A|,|\Z|)=(30,80)$ under deterministic switching, increasing the initial sample size reduces the median regret of CTsallis-INF with FRV and $\tau=0.1$ from $2{,}093.3$ to $256.7$. With $\tau=0.0001$, the corresponding medians are $321.4$ and $353.5$.

\begin{figure}[!htbp]
    \centering
    \includegraphics[width=\linewidth]{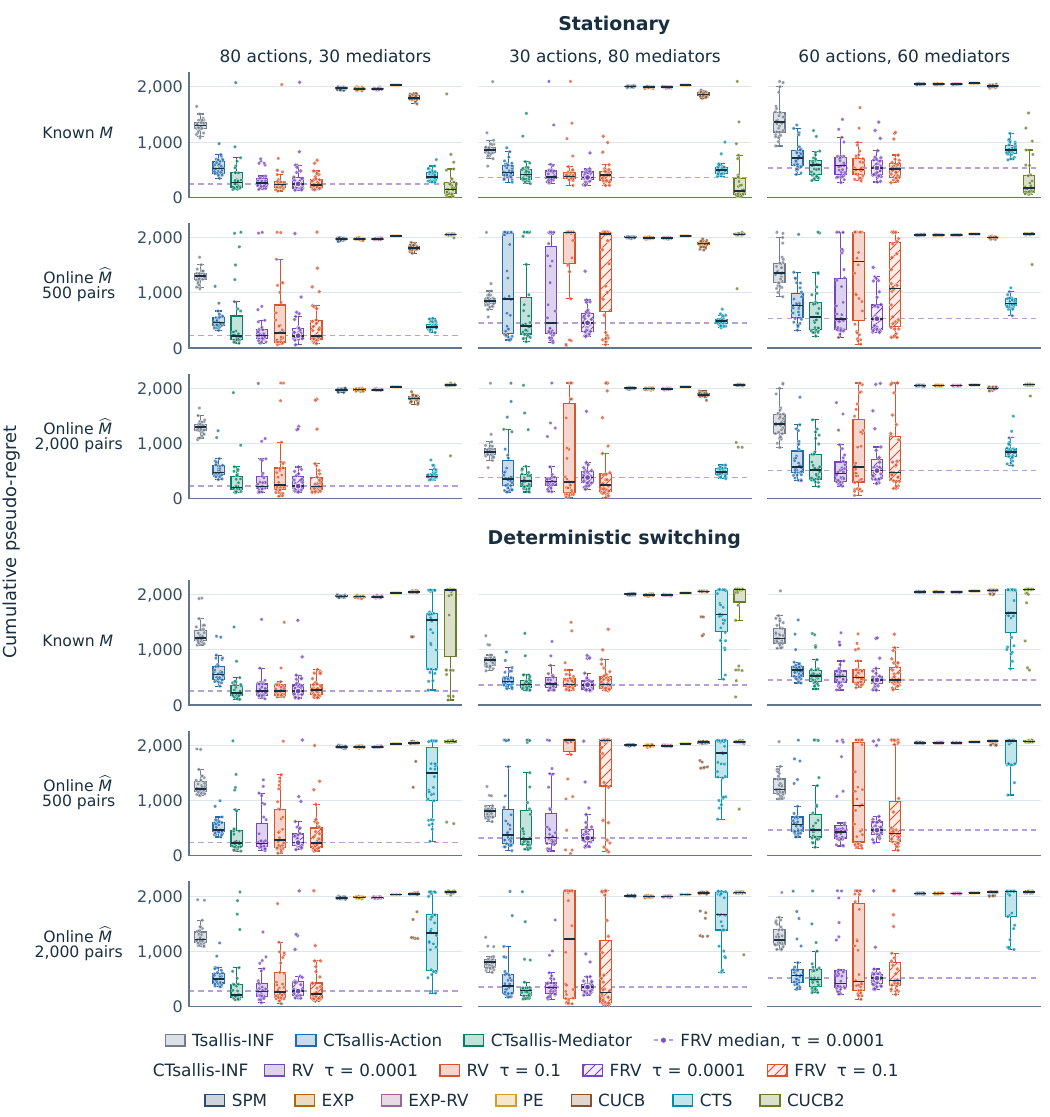}
    \caption{Cumulative pseudo-regret under stationary
    and deterministic switching losses at $T=30{,}000$
    over 30 paired runs per setting. The known-mechanism
    panels repeat the corresponding runs from
    Figure~\ref{fig:e2} and additionally include EXP-RV.}
    \label{fig:online-switch}
\end{figure}

\subsubsection{Robustness to nonstationarity on random graphs}

\begin{figure}[!htbp]
    \centering
    \includegraphics[width=\linewidth]{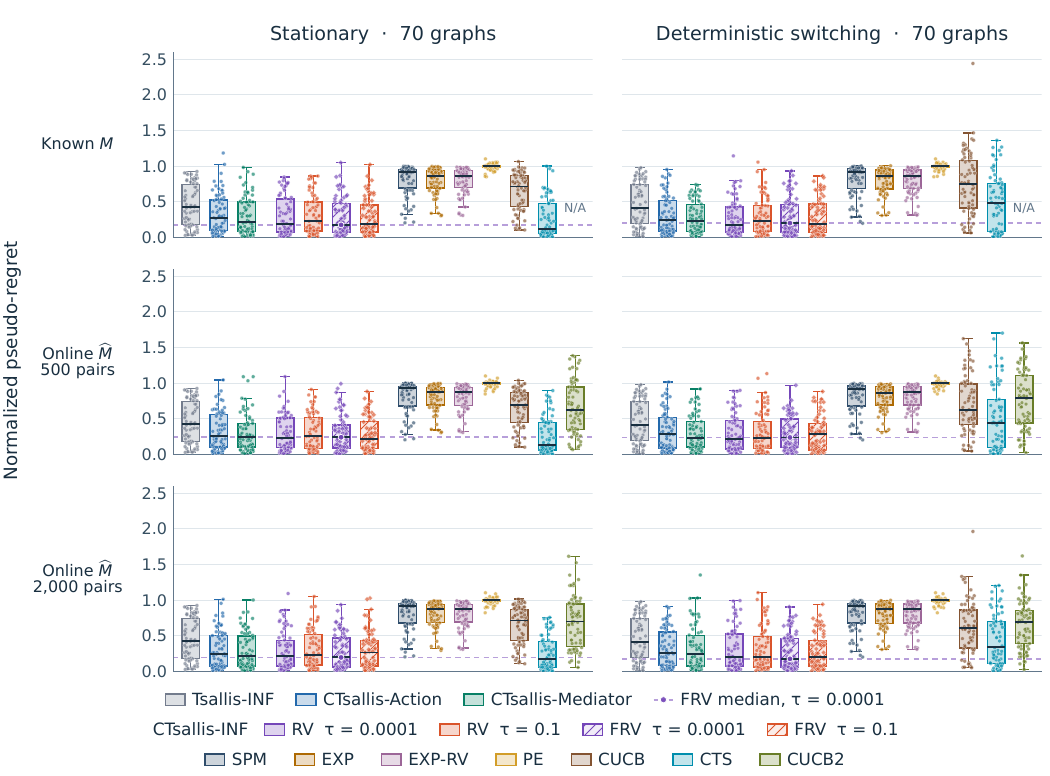}
    \caption{Normalized cumulative pseudo-regret on the
    same 70 random graphs under stationary and deterministic
    switching losses at $T=30{,}000$. Each point represents
    one run on one graph. The initial calibration samples
    are shared across the two loss schedules.}
    \label{fig:online-random}
\end{figure}

Figure~\ref{fig:online-random} shows that the relative
performance of CTsallis-INF and CTS under stationary
and switching losses persists when the mechanism is
estimated online.

With 500 initial observations, switching increases
the median normalized regret of CTS from $0.139$ to
$0.448$, whereas that of CTsallis-INF changes from
$0.243$ to $0.240$. With $2{,}000$ initial observations,
the corresponding changes are from $0.170$ to $0.347$
for CTS and from $0.198$ to $0.178$ for CTsallis-INF.

\paragraph{CUCB2 on sparse mechanisms.}
We omit CUCB2 when the known mechanism does not satisfy
the common support assumption. Since the smoothed
estimate $\widehat M_t$ has strictly positive entries,
we can additionally evaluate a plug-in version of CUCB2
when the mechanism is estimated online. Its theoretical
common support assumption may still be violated by the
true mechanism.

\subsubsection{Adaptation between action and mediator spaces}

\begin{figure}[!htbp]
    \centering
    \includegraphics[width=\linewidth]{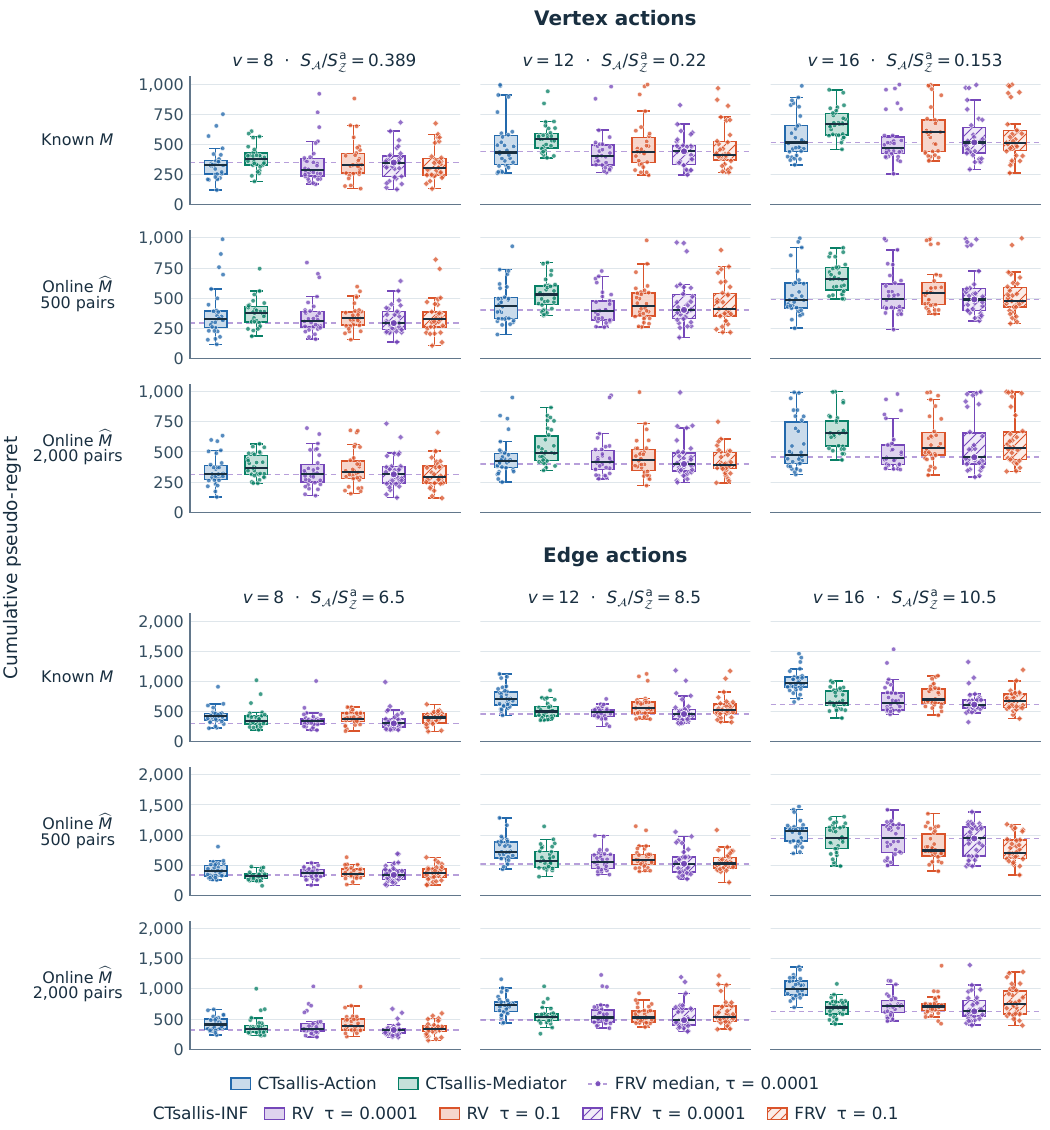}
    \caption{Adaptation between action and mediator spaces
    with known and estimated mechanisms at $T=50{,}000$
    over 30 paired runs per setting. The complexity ratios
    refer to the true mechanism. The known-mechanism panels
    include the comparisons from Figure~\ref{fig:adaptive}
    together with the remaining baselines.}
    \label{fig:online-adaptive}
\end{figure}

Figure~\ref{fig:online-adaptive} shows that the adaptation
of CTsallis-INF to the more favorable of the two
complexities persists under online estimation of $\bM$.

At both initial sample sizes and all three graph sizes,
CTsallis-Action achieves lower median regret than
CTsallis-Mediator with vertex actions, and the ordering
reverses with edge actions. In all 12 comparisons, the
median regret of CTsallis-INF is closer to that of the
better ablation.

The magnitude of the regret can nevertheless depend on
the initial sample size. For example, with edge actions
and $v=16$, increasing the initial sample size from 500
to $2{,}000$ reduces the median regret of CTsallis-INF
from $945.6$ to $628.8$, compared with $615.3$ when
$\bM$ is known.

\subsubsection{Project STAR}

We replace the empirical transition matrix supplied to
the learners in Figure~\ref{fig:star} with its online
estimate. During play, we continue to sample an entire
student record uniformly with replacement from the
selected class type, preserving the observed pairing of
the mediator and the loss.

\begin{figure}[!htbp]
    \centering
    \includegraphics[width=\linewidth]{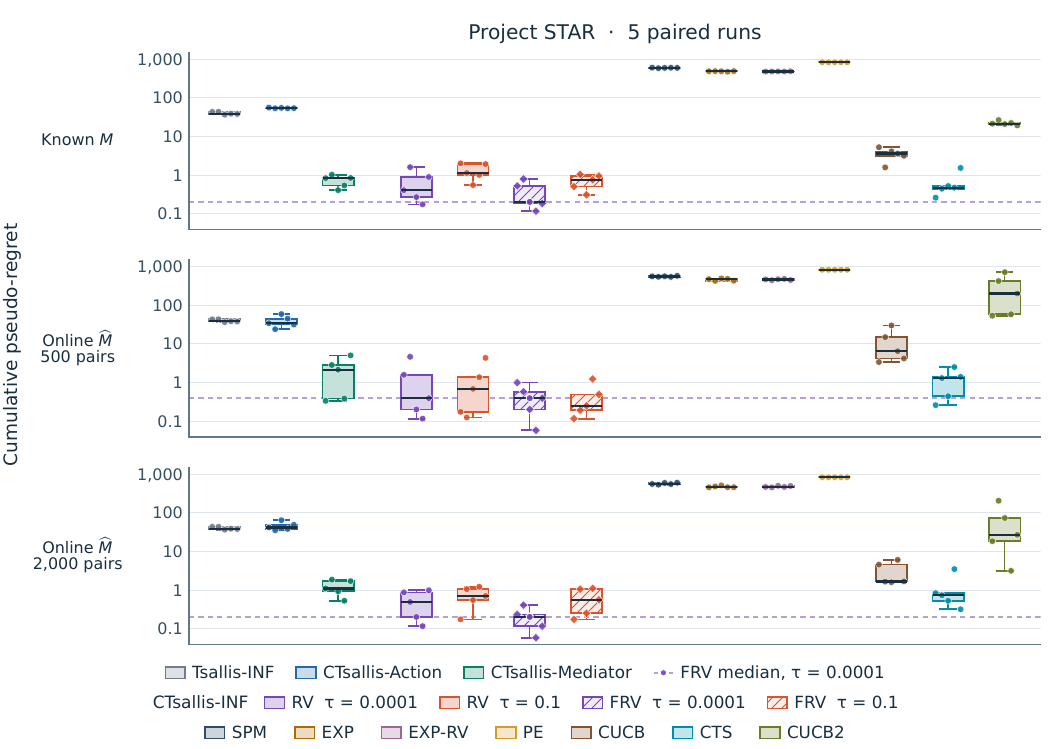}
    \caption{Cumulative pseudo-regret on Project STAR with
    known and estimated mechanisms at $T=20{,}000$ over
    five paired runs. The vertical axis is logarithmic.}
    \label{fig:online-star}
\end{figure}

Figure~\ref{fig:online-star} shows that CTsallis-INF
achieves the lowest mean cumulative pseudo-regret among
all the algorithms considered in each of the three
conditions. Its mean regret is $0.36$ with known $\bM$,
$0.45$ with 500 initial observations and $0.20$ with
$2{,}000$ initial observations. For CTS the corresponding
means are $0.64$, $1.19$ and $1.18$.

With only five paired runs, we regard these comparisons
as descriptive.

\subsubsection{When does fractional RV help?}\label{sec:exp-frv}
We expect FRV to be particularly helpful when the learner has to play a suboptimal action to observe a mediator. We consider two actions and two mediators with
\[
 \bM=\begin{pmatrix}1&1/2\\0&1/2\end{pmatrix}.
\]
Action~1 always produces mediator~1, whereas action~2 produces either mediator with equal probability. We use Bernoulli losses with means $(0.5,0.6)$ or $(0.5,0.4)$. In both cases the action gap is $0.05$ and the mediator gap is $0.1$.

In the first case, action~1 is optimal. As the learner identifies the optimal action, it observes mediator~2 less frequently. Whenever $tq_t(2)<16$, RV assigns zero loss to mediator~2 between observations. FRV assigns it a positive baseline and reduces the size of the correction when a loss of one is observed. In the second case, action~2 is optimal. The learner continues to observe both mediators while exploiting the optimal action, so we expect less difference between the two estimators as learning progresses.

\begin{table}[!htbp]
\centering\small
\caption{Mean cumulative pseudo-regret at $T=100{,}000$ over $1{,}000$ paired runs. Positive differences favor FRV. Intervals are pointwise $95\%$ confidence intervals from $30{,}000$ paired bootstrap resamples.}
\label{tab:exp-frv}
\begin{tabular*}{.98\linewidth}{@{\extracolsep{\fill}}lrrrrl@{}}
\toprule
Mediators reached by $a^\star$ & $\tau$ & RV & FRV & RV $-$ FRV & $95\%$ interval\\
\midrule
Only mediator 1 & $0.0001$ & 43.62 & 40.32 & $3.30$ & $[2.35,4.25]$\\
                & $0.1$    & 56.27 & 49.69 & $6.58$ & $[5.41,7.72]$\\
Both mediators  & $0.0001$ & 3.68 & 3.94 & $-0.26$ & $[-1.32,0.73]$\\
                & $0.1$    & 3.31 & 3.21 & $0.10$ & $[-1.33,1.30]$\\
\bottomrule
\end{tabular*}
\end{table}

In the first case, RV operates below its cutoff for mediator~2 in $25.1\%$ and $30.6\%$ of rounds from $10{,}001$ to $100{,}000$ at $\tau=0.0001$ and $\tau=0.1$, respectively. In the second case the corresponding fractions are zero. Table~\ref{tab:exp-frv} shows a reduction in mean regret for both values of $\tau$ in the first case. In the second case both intervals contain zero. The change in the mean of mediator~2 also changes the identity of the optimal action, so this comparison cannot isolate the effect of coverage alone.

We also repeat the two settings of Figure~\ref{fig:e1} over 500 additional paired runs. At $\tau=0.0001$, replacing RV by FRV reduces mean regret from $322.2$ to $299.7$ under stationarity and from $317.7$ to $280.6$ under switching. The corresponding reductions at $\tau=0.1$ are $11.1\%$ and $8.2\%$. The ordering of the medians in the original 30 runs need not agree with these comparisons of means.

\subsubsection{Does the capacity of the channel help EXP4 in practice?}\label{sec:exp-capacity}
The adversarial regret guarantee of EXP4 depends on the $\chi^2$-capacity $\C(\bM)$ of the channel, which can be much smaller than $\min\{|\A|,|\Z|\}$. We investigate how much EXP4 gains in practice from using the capacity in its learning rate and how it then compares with CTsallis-INF.

Following \citet[Section~3.3.2]{eldowa2024information}, we take $|\A|=|\Z|=2$ and
\[
 M_{z,a}=(1-s)/2+s\,\mathds{1}(z=a),\qquad \C(\bM)=s^2.
\]
We use Bernoulli losses with means $(0.45,0.55)$. The action gap is $0.1s$. For $0<s<1$, the optimal action reaches both mediators, so $S_\Z^{\mathrm a}=0$ even though $S_\A=10/s$. At $s=1$ the mechanism is the identity.

We compare the best-of-both-worlds learning rate (EXP) with the adversarial learning rate (EXP-A) of \citet[Theorems~3 and~1, respectively]{eldowa2024information}. For each rate we use either the upper bound $1$ or the exact capacity $s^2$, keeping the loss estimator and the random seeds fixed.

\begin{table}[H]
\centering\small
\caption{Mean cumulative pseudo-regret at $T=100{,}000$ over 30 paired runs. The headings $1$ and $s^2$ give the value supplied to the EXP4 learning rate. The four rightmost columns give $\tau$ for CTsallis-INF.}
\label{tab:capacity}
\setlength{\tabcolsep}{2pt}
\begin{tabular*}{\linewidth}{@{\extracolsep{\fill}}rrrrrrrrrrr@{}}
\toprule
&&\multicolumn{2}{c}{EXP}&\multicolumn{2}{c}{EXP-A}&&\multicolumn{2}{c}{RV}&\multicolumn{2}{c}{FRV}\\
\cmidrule(lr){3-4}\cmidrule(lr){5-6}\cmidrule(lr){8-9}\cmidrule(l){10-11}
$s$ & $\C(\bM)$ & $1$ & $s^2$ & $1$ & $s^2$ & SPM & $10^{-4}$ & $0.1$ & $10^{-4}$ & $0.1$\\
\midrule
1    & 1      &1373.94&1373.94&154.89&154.89&258.46&53.753&77.053&\textbf{53.133}&70.530 \\
0.8  & 0.64   &1423.07&1109.53& 86.34& 58.56&251.31& 9.277& 8.264& \textbf{5.152}& 8.157 \\
0.5  & 0.25   &1336.63& 698.89&134.05& 34.39&288.29& \textbf{1.373}& 1.640& 1.398& 1.628 \\
0.2  & 0.04   & 792.49& 281.28&258.35& 14.11&326.03& 0.937& \textbf{0.717}& 0.928& 0.936 \\
0.02 & 0.0004 & 97.93 &  28.30& 89.55&  1.43& 90.04& \textbf{0.067}& 0.075& 0.078& 0.079 \\
\bottomrule
\end{tabular*}
\end{table}

Table~\ref{tab:capacity} shows that the gain from using the capacity can be substantial. At $s=0.02$, the mean regret of EXP decreases from $97.93$ to $28.30$ and that of EXP-A from $89.55$ to $1.43$. CTsallis-INF achieves $0.078$. Its mean paired improvement over capacity-tuned EXP-A is $1.35$ with a $95\%$ paired $t$-interval of $[1.16,1.54]$. All four configurations have lower mean regret than both capacity-tuned schedules at every value of $s$. Since decreasing $s$ also decreases the action gap, we compare algorithms within each row. This experiment concerns stochastic losses and leaves open the comparison under adversarial losses.

\subsubsection{Constant regret under coverage by the optimal action}\label{sec:exp-coverage}
In our first experiment, every action reaches every mediator. Theorem~\ref{thm:main} guarantees constant stochastic regret even if only the unique optimal action does so. We test this weaker condition with two actions and two mediators, taking
\[
 \bM=\begin{pmatrix}1-r&0\\r&1\end{pmatrix},
 \qquad r\in\{0.4,0.2,0.1,0.05,0.02,0\}.
\]
Action~1 is optimal and produces mediator~2 with probability $r$. Action~2 always produces mediator~2. Thus, for $r>0$ the learner can explore both mediators while exploiting the optimal action. At $r=0$, observing mediator~2 requires playing the suboptimal action.

We first take deterministic mediator losses $(0,1)$, giving an action gap of $1-r$. To keep the action gap fixed at $0.1$ as we vary $r$, we repeat the experiment with Bernoulli losses of means $(0.4,0.4+0.1/(1-r))$. In the latter case $S_\A=10$ throughout, whereas $S_\Z^{\mathrm a}=0$ for $r>0$ and $S_\Z^{\mathrm a}=10$ for $r=0$.

We solve the one-dimensional problem in each round to a derivative tolerance of $10^{-10}$ after dividing the objective by $\sqrt t$. To measure small changes in regret, we average over the action distribution at each round and report $\sum_{t=1}^T\Gamma(\bp_t)=\Delta_\A(2)\sum_{t=1}^T p_t(2)$. This has the same expectation as the cumulative pseudo-regret computed from the sampled actions.

\begin{table}[H]
\centering\small
\caption{Mean cumulative pseudo-regret $\pm$ standard error over 20 paired runs. We evaluate each run at both horizons. The probability of observing mediator~2 under the optimal action is $r$.}
\label{tab:exp-coverage}
\begin{tabular*}{.96\linewidth}{@{\extracolsep{\fill}}rcccc@{}}
\toprule
& \multicolumn{2}{c}{CTsallis-INF} & \multicolumn{2}{c}{Tsallis-INF}\\
\cmidrule(lr){2-3}\cmidrule(l){4-5}
$r$ & $T=10^4$ & $T=10^5$ & $T=10^4$ & $T=10^5$\\
\midrule
\multicolumn{5}{l}{\emph{Deterministic losses, action gap $1-r$}}\\
$0.4$ & $0.76\pm0.03$ & $0.76\pm0.03$ & $15.27\pm1.53$ & $19.69\pm1.34$\\
$0.2$ & $0.95\pm0.04$ & $0.95\pm0.04$ & $8.36\pm1.21$ & $10.37\pm1.32$\\
$0.1$ & $1.06\pm0.07$ & $1.06\pm0.07$ & $7.58\pm1.00$ & $9.10\pm0.99$\\
$0.05$ & $1.23\pm0.09$ & $1.23\pm0.09$ & $6.19\pm0.87$ & $7.67\pm0.92$\\
$0.02$ & $1.40\pm0.11$ & $1.40\pm0.11$ & $5.69\pm0.79$ & $7.36\pm0.86$\\
$0$ & $3.95\pm0.43$ & $4.91\pm0.46$ & $5.79\pm0.77$ & $7.15\pm0.84$\\
\midrule
\multicolumn{5}{l}{\emph{Bernoulli losses, action gap $0.1$}}\\
$0.4$ & $1.55\pm0.48$ & $1.55\pm0.48$ & $34.84\pm5.90$ & $48.86\pm7.35$\\
$0.2$ & $7.75\pm2.92$ & $7.75\pm2.92$ & $34.46\pm5.78$ & $51.74\pm6.48$\\
$0.1$ & $9.60\pm2.97$ & $9.60\pm2.97$ & $36.57\pm7.10$ & $54.94\pm7.50$\\
$0.05$ & $10.22\pm1.28$ & $10.22\pm1.28$ & $38.32\pm7.23$ & $56.66\pm7.79$\\
$0.02$ & $17.32\pm3.42$ & $17.32\pm3.42$ & $38.48\pm7.67$ & $57.98\pm8.37$\\
$0$ & $30.78\pm4.67$ & $41.29\pm6.08$ & $39.33\pm7.68$ & $56.48\pm8.08$\\
\bottomrule
\end{tabular*}
\end{table}

For every $r>0$ and both loss models, the mean regret of CTsallis-INF increases by less than $1.2\times10^{-4}$ over the last $90{,}000$ rounds (Table~\ref{tab:exp-coverage}). The increase stays below $0.001$ for each of the other three CTsallis-INF variants. In contrast, at $r=0$ the mean regret of CTsallis-INF increases by $0.96$ for deterministic losses and $10.50$ for Bernoulli losses. The mean regret of classical Tsallis-INF increases in every row.

The level at which regret stabilizes is instance dependent. As $r$ decreases from $0.4$ to $0.02$, the expected waiting time to observe mediator~2 by playing the optimal action increases from $2.5$ to $50$ rounds. Even with the action gap fixed, mean regret at $T=10^5$ rises from $1.55$ to $17.32$.

\subsection{Numerical optimization and computational cost}
\label{sec:exp-time}\label{asec:practical}

The main computational cost of CTsallis-Mediator and CTsallis-INF is solving the FTRL problem at each round. In both cases we optimize over the action distribution $\bp$, which ensures that the mediator distribution $\bq=\bM\bp$ is attainable. CTsallis-Mediator can assign zero probability to some actions, whereas the smooth regularizer of CTsallis-INF keeps the solution in the interior of the action simplex.

Dividing the objective in \eqref{eq:ftrl} by $\sqrt t$ leaves its minimizers unchanged. For $\bp\in\Delta^{|\mathcal A|-1}$, the normalized objective is
\[
 f_t(\bp)=
 \left\langle\frac{\widehat{\bar\bL}_{t-1}}{\sqrt t},\bp\right\rangle
 +c\begin{cases}
     \psi_{\mathcal J}(\bp) & \text{for CTsallis-Mediator},\\
     \psi_t(\bp) & \text{for CTsallis-INF}.
   \end{cases}
\]
We omit unreachable mediators and take all vector powers coordinatewise.

\paragraph{CTsallis-Mediator.}
Let $h_a=\sum_{z\in\mathcal Z}\sqrt{M_{z,a}}$. The calibration term $\langle\bh,\bp\rangle$ in $\psi_{\mathcal J}$ is linear in $\bp$, so it changes the gradient and leaves the Hessian unchanged. For $\bq>0$,
\[
 \nabla\psi_{\mathcal J}(\bp)
 =\bh-\tfrac12\bM^\top\bq^{-1/2},
 \qquad
 \nabla^2\psi_{\mathcal J}(\bp)
 =\tfrac14\bM^\top\operatorname{diag}(\bq^{-3/2})\bM.
\]
These expressions remain well defined even when some action probabilities are zero.

For general mechanisms we use a working-set Newton method. We initialize the working set $\mathcal W$ with the support of the previous solution and allow an action minimizing $[\nabla f_t(\bp)]_a$ to enter it. On $\mathcal W$ we compute a Newton direction whose coordinates sum to zero. A small diagonal damping term stabilizes the linear solve when the restricted Hessian is singular. If the direction fails to give feasible descent, we transfer probability from an action with a large gradient coordinate to one with the smallest coordinate. Backtracking keeps $\bp\ge0$ and $\bM\bp>0$ while decreasing the objective. We use a conic solver for initialization and when the Newton method fails to certify a solution.

\paragraph{CTsallis-INF.}
The smooth approximation to the maximum in \eqref{eq:smooth} allows us to apply damped Newton steps directly to $f_t$, starting from the previous round's action distribution. The partial derivatives of $F_\tau$ determine the weight of each regularizer at the current iterate. Write
\[
 x=-\psi_{\mathcal A}(\bp),\qquad
 y=-\psi_{\mathcal J}(\bp)+1/t,
\]
and evaluate all derivatives of $F_\tau$ at $(x,y)$. By the chain rule,
\begin{align*}
 \nabla f_t(\bp)
 &=\frac{\widehat{\bar\bL}_{t-1}}{\sqrt t}
   -\frac{c\,\partial_1F_\tau}{2}\bp^{-1/2}
   +c\,\partial_2F_\tau\,\nabla\psi_{\mathcal J}(\bp),\\
 \nabla^2 f_t(\bp)
 &=D_{\mathcal A}+\bM^\top D_{\mathcal Z}\bM+\bw\bw^\top,
\end{align*}
where
\[
 D_{\mathcal A}=\frac{c\,\partial_1F_\tau}{4}
                 \operatorname{diag}(\bp^{-3/2}),\qquad
 D_{\mathcal Z}=\frac{c\,\partial_2F_\tau}{4}
                 \operatorname{diag}(\bq^{-3/2}).
\]
The last term in the Hessian is the contribution of smoothing. Since $F_\tau$ is concave and homogeneous of degree one, $-\nabla^2F_\tau$ is positive semidefinite and has $(x,y)^\top$ in its null space. Its rank is thus at most one. Applying the chain rule gives
\[
 \bw=\sqrt{-c\,\partial_{11}F_\tau}
 \left(\nabla\psi_{\mathcal A}(\bp)
       -\frac{x}{y}\nabla\psi_{\mathcal J}(\bp)\right).
\]

\paragraph{Computing the Newton direction.}
The Newton direction $\bd$ satisfies
\[
 \nabla^2 f_t(\bp)\bd+\nu\bone=-\nabla f_t(\bp),
 \qquad \bone^\top\bd=0.
\]
For CTsallis-INF, a direct solve factors a matrix of order $|\mathcal A|$. We can reduce this cost for any mechanism with $|\mathcal Z|+1<|\mathcal A|$. Let $P$ denote the orthogonal projection onto the subspace perpendicular to $D_{\mathcal A}^{-1/2}\bone$. We apply $P$ by subtracting a multiple of $D_{\mathcal A}^{-1/2}\bone$ from each vector. Scaling by $D_{\mathcal A}^{-1/2}$ and projecting to enforce the simplex constraint gives
\[
 V=\begin{pmatrix}D_{\mathcal Z}^{1/2}\bM\\ \bw^\top\end{pmatrix}
       D_{\mathcal A}^{-1/2}P,\qquad
 \bd=-D_{\mathcal A}^{-1/2}(I+V^\top V)^{-1}
           P D_{\mathcal A}^{-1/2}\nabla f_t(\bp).
\]
The matrix $V$ has one column per action, one row per mediator and one additional row for smoothing. By the Woodbury identity,
\[
 (I+V^\top V)^{-1}=I-V^\top(I+VV^\top)^{-1}V.
\]
We choose the smaller system and use a Cholesky factorization of order $\min\{|\mathcal A|,|\mathcal Z|+1\}$. Backtracking along $\bd$ keeps all action probabilities positive and decreases the objective.

\paragraph{Stopping criterion.}
For either objective, convexity gives the bound
\[
 0\le f_t(\bp)-\min_{\bu\in\Delta^{|\mathcal A|-1}} f_t(\bu)
 \le \langle\bg,\bp\rangle-\min_{a\in\mathcal A}g_a,
 \qquad \bg=\nabla f_t(\bp).
\]
For CTsallis-Mediator, the minimum is taken over all actions, including those outside the working set. For CTsallis-INF, the dense solver also uses the curvature of $\psi_{\mathcal A}$ to bound the error. Since the coordinates of $\bp-\bu$ sum to zero, we can center the gradient by setting $\widetilde g_a=g_a-\langle\bg,\bp\rangle$. The second bound is
\[
 \sum_{a\in\mathcal A}\max_{0\le s\le1}
 \left\{\widetilde g_a(p_a-s^2)
       -\frac{c\,\partial_1F_\tau}{32\sqrt{p_a}}
        (s-\sqrt{p_a})^2\right\}.
\]
Indeed, the tangent upper bound on the concave function $F_\tau$ gives a lower bound on $f_t(\bu)$ that retains the curvature of both regularizers. The contribution from $\psi_{\mathcal A}$ beyond its tangent is
$\sum_a(\sqrt{u_a}-\sqrt{p_a})^2/(2\sqrt{p_a})$.
The implementation retains one sixteenth of this quantity with weight $c\,\partial_1F_\tau$ and drops the nonnegative contribution from $\psi_{\mathcal J}$. Relaxing the simplex constraint on $\bu$ then gives the separate quadratic maximizations over $s=\sqrt{u_a}\in[0,1]$ above.

In the timing experiment below, the CTsallis-INF solver stops as soon as either bound is at most $10^{-6}$. The CTsallis-Mediator solver uses the same tolerance on $f_t/c$ and can also certify a conic solution by a dual bound. In general, an error of at most $\varepsilon_t$ in $f_t$ gives an error of at most $\sqrt t\,\varepsilon_t$ in the original objective. The regret guarantees in Theorem~\ref{thm:main} concern exact minimizers.

\paragraph{Cost per round.}
For dense $\bM$, evaluating the full gradient costs $O(|\mathcal A|\,|\mathcal Z|)$ operations. For CTsallis-Mediator with working set $\mathcal W\subseteq\mathcal A$, forming and factoring the restricted Hessian costs $O(|\mathcal Z|\,|\mathcal W|^2+|\mathcal W|^3)$ per Newton step.

For CTsallis-INF, forming and factoring the system in the action space costs $O(|\mathcal Z|\,|\mathcal A|^2+|\mathcal A|^3)$ per Newton step. When $|\mathcal Z|+1<|\mathcal A|$, the smaller system reduces this cost to $O(|\mathcal A|\,|\mathcal Z|^2)$. We compute $\bM\bd$ once per direction and reuse it for all trial step lengths. Let $N_t$ count Newton steps and $E_t$ count rejected line search trials at round $t$. Including the loss update, CTsallis-INF requires
\[
 O\!\left(
 |\mathcal A|\,|\mathcal Z|\bigl(1+N_t\min\{|\mathcal A|,|\mathcal Z|\}\bigr)
 +E_t\bigl(|\mathcal A|+|\mathcal Z|\bigr)
 \right)
\]
time per round and $O(|\mathcal A|\,|\mathcal Z|)$ space. The iteration counts depend on the conditioning of the problem and the numerical tolerance. For comparison, given the channel capacity or an upper bound, EXP uses only the observed mediator's row of $\bM$ and takes $O(|\mathcal A|)$ time per round.

\paragraph{Running times.}
We compare the direct and reduced Newton systems for CTsallis-INF on the stationary instance in Figure~\ref{fig:e1} with $80$ actions and $30$ mediators. We repeat the comparison with the same mediator loss distributions, drawing the columns of $\bM$ independently and uniformly from the probability simplex in each run. Both solvers retain all $80$ actions. The direct solver factors an $80\times80$ matrix and the reduced solver a $31\times31$ matrix.

We use C++ on Apple silicon with one BLAS thread. After a warm-up of $1{,}000$ rounds, we rotate the order of the algorithms over ten paired runs of $30{,}000$ rounds. Timings include sampling from precomputed uniforms and updating the loss estimates.

\begin{table}[!htbp]
\centering\small
\caption{Median time per round in microseconds over ten runs. All CTsallis-INF variants use $\tau=0.0001$.}
\label{tab:speed}
\begin{tabular*}{.98\linewidth}{@{\extracolsep{\fill}}lrrrrr@{}}
\toprule
&&&\multicolumn{3}{c}{CTsallis-INF}\\
\cmidrule(l){4-6}
Mechanism & EXP & SPM & Direct FRV & Reduced FRV & Reduced RV\\
\midrule
Figure~\ref{fig:e1} & $0.393$ & $1.472$ & $23.199$ & $16.453$ & $15.566$\\
Random columns & $0.397$ & $1.493$ & $41.574$ & $27.712$ & $26.715$\\
\bottomrule
\end{tabular*}
\end{table}

Solving the smaller system reduces the median time per round for CTsallis-INF with FRV by $29\%$ on the first instance and $33\%$ on the random mechanisms (Table~\ref{tab:speed}). The two FRV solvers average $1.22$ Newton steps per round on the first instance and $2.17$ on the random mechanisms. In a separate check, we give both FRV solvers the same cumulative loss estimates at each round. The total variation distance between their action distributions never exceeds $4.5\times10^{-6}$ over the $600{,}000$ rounds tested.

\subsection{Comparison of self-bounding conditions}
\label{app:ecomparison}

\begin{table}[H]
\centering
\small
\setlength{\tabcolsep}{4pt}
\renewcommand{\arraystretch}{1.15}
\caption{Notation correspondence between this paper and \cite{eldowa2024information} for the fixed-mechanism setting:
$\theta_a=\bM_{\cdot,a}$ and $x=z$.}
\label{tab:eldowa-notation}
\begin{tabularx}{\textwidth}{
    @{}>{\raggedright\arraybackslash}p{0.27\textwidth}
    >{\raggedright\arraybackslash}X
    >{\raggedright\arraybackslash}X@{}
}
\toprule
\textbf{Object} & \textbf{Our notation} & \textbf{\cite{eldowa2024information}} \\
\midrule
Choices and their number
& $a\in\mathcal A$, $|\mathcal A|$
& $\theta\in\Theta$, $N$ \\
Mediators and their number
& $z\in\mathcal Z$, $|\mathcal Z|$
& $x\in\mathcal X$, $K$ \\
Transition probability
& $M_{z,a}$ & $\theta_a(x)$ \\
Sampling probabilities
& $p_t(a)$ & $p_t(\theta_a)$ \\
Selected choice
& $A_t$ & $\vartheta_t=\theta_{A_t}$ \\
Latent loss vector
& $\bell_t\in[0,1]^{|\mathcal Z|}$
& $\ell_t\in[0,1]^K$ \\
Observed feedback
& $(Z_t,\ell_t(Z_t))$ & $(X_t,\ell_t(X_t))$ \\
Mediator distribution & $\bM\bp_t$ & $\psi_t=\sum_{\theta\in\Theta}p_t(\theta)\theta$ \\
Distributions obtainable by mixing choices
& $\{\bM\bp:\bp\in\Delta^{|\mathcal A|-1}\}$
& $\operatorname{co}(\Theta)$ \\
Action loss
& $\bar\ell_t(a)=\langle \bM_{\cdot,a},\bell_t\rangle$
& $\ell_t(\theta_a)$ \\
Conditional mean mediator loss
& $\mathbb E[\ell_t(z)\mid\HH_{t-1}]$
& $\mathbb E_t[\ell_t(x)]$ \\
Conditional mean action loss
& $\mathbb E[\bar\ell_t(a)\mid\HH_{t-1}]$
& $\mathbb E_t[\ell_t(\theta_a)]$ \\
Expected pseudo-regret
& $\Reg_T$ & $R_T$ \\
Conditional expectation
& $\mathbb E[\,\cdot\mid\HH_{t-1}]$ & $\mathbb E_t[\,\cdot\,]$ \\
Simplex over choices
& $\Delta^{|\mathcal A|-1}$ & $\Delta_N$ \\
\bottomrule
\end{tabularx}

\smallskip
\begin{minipage}{\textwidth}
\footnotesize
Our $\bell_t$ and their $\ell_t$ both denote the latent loss vector; the learner
observes only its coordinate at the sampled mediator.
The action loss $\bar\ell_t(a)$ averages over the mediator distribution
while holding $\bell_t$ fixed. It is therefore still random when
$\bell_t$ is random.
\end{minipage}
\end{table}

We compare our causal self-bounding constraint with the conditions of
\citet{ZS21} and \citet{eldowa2024information}. Our definition uses the
same aggregate regret inequality as \citet{ZS21}. A condition on action gaps conditional on the observed history is sufficient for this inequality. The unconditional gap condition displayed by \citet{eldowa2024information} is different and, under temporal dependence, does not by itself imply the aggregate inequality.

\paragraph{\cite{ZS21} and our definition.}
In our notation, the self-bounding constraint of
\citet[Section~2, equation~(1)]{ZS21} takes the form
\begin{equation}
    \Reg_T
    \ge
    \sum_{t=1}^T\sum_{a\in\mathcal A}
        \Delta_{\mathcal A}(a)\,\mathbb P(A_t=a)-C
    =
    \mathbb E\!\left[
        \sum_{t=1}^T\sum_{a\in\mathcal A}
        p_t(a)\Delta_{\mathcal A}(a)\right]-C.
    \label{eq:comparison-aggregate-sb}
\end{equation}
This is precisely the inequality in our definition
\eqref{eq:csb}. Both definitions require it for every algorithm at
the specified horizon $T$, with the same fixed
$\bDelta_{\mathcal A}\in[0,1]^{|\mathcal A|}$ and $C\ge0$; neither
requires the corresponding inequality at every earlier horizon.
When proving a bound for a particular algorithm, it suffices that
the inequality holds for that algorithm.

The extension concerns the feedback model: our learner observes
$(Z_t,\ell_t(Z_t))$, with $Z_t$ sampled from $\bM_{\cdot,A_t}$.
When $\bM=\bI_{|\mathcal A|}$, this reduces to ordinary bandit feedback
and the aggregate constraint is exactly that of \citet{ZS21}.
For general $\bM$, the aggregate constraint has the same form, while
mediator observations can provide information about other actions.
Our analysis exploits this information through
$S_{\mathcal Z}^{\mathrm a}$, in addition to the action complexity
$S_{\mathcal A}$.

The entries of $\bDelta_{\mathcal A}$ are coefficients in the
self-bounding inequality; outside the stochastic setting they need
not equal actual expected loss gaps in any particular round.
Our theorem, like the gap-dependent guarantee of
\citet[Theorem~1]{ZS21}, assumes a unique zero entry $a^\star$.
This additional assumption belongs to the regret guarantee, rather
than to the definition of the self-bounding regime.
In a corrupted instance, $a^\star$ need not be the best fixed action
for the corrupted losses.

\paragraph{A sufficient conditional gap condition.}
Suppose $\Delta_{\mathcal A}(a^\star)=0$ and there exist $\HH_{t-1}$-measurable
random variables $\xi_t\ge 0$ such that, for every $a\ne a^\star$ and $t\le T$,
\begin{equation}
    \mathbb E\!\left[
        \bar\ell_t(a)-\bar\ell_t(a^\star)
        \,\middle|\,\HH_{t-1}\right]
    \ge \Delta_{\mathcal A}(a)-\xi_t
    \quad\text{almost surely,}
    \qquad
    \mathbb E\!\left[\sum_{t=1}^T\xi_t\right]\le C\,.
    \label{eq:comparison-conditional-sb}
\end{equation} Here $\bar\ell_t(a)=\langle \bM_{\cdot,a},\bell_t\rangle$
keeps its definition from the problem setup; hence the conditional
expectation on the left equals
$\langle \bM_{\cdot,a}-\bM_{\cdot,a^\star},
\mathbb E[\bell_t\mid\HH_{t-1}]\rangle$.
The learner's sampling probabilities are determined before the
current loss is observed, so
\begin{align*}
    \Reg_T
    &\ge
    \sum_{t=1}^T\mathbb E\!\left[
        \sum_{a\ne a^\star}p_t(a)
        \mathbb E\!\left[
            \bar\ell_t(a)-\bar\ell_t(a^\star)
            \,\middle|\,\HH_{t-1}\right]\right]
    \\
    &\ge
    \mathbb E\!\left[
        \sum_{t=1}^T\sum_{a\ne a^\star}
            p_t(a)\Delta_{\mathcal A}(a)
        -\sum_{t=1}^T\xi_t(1-p_t(a^\star))\right]
    \ge
    \mathbb E\!\left[
        \sum_{t=1}^T\sum_{a\in\mathcal A}
            p_t(a)\Delta_{\mathcal A}(a)\right]-C.
\end{align*}
The first inequality compares regret with the particular fixed
action $a^\star$; it remains valid if some other fixed action has
smaller expected cumulative loss.
Thus \eqref{eq:comparison-conditional-sb} implies the aggregate
constraint for the learner under consideration. If it holds for
every admissible learner with the same $\bDelta_{\mathcal A}$ and
$C$, it establishes the regime-level definition \eqref{eq:csb}.
It is a sufficient way to verify that definition, not an additional
assumption of our theorem.

\paragraph{\cite{eldowa2024information} unconditional gaps.}
For the correspondence with \citet{eldowa2024information}, take
$\theta_a=\bM_{\cdot,a}$ and identify their outcome $x$ with our
mediator $z$. Their policy loss $\ell_t(\theta_a)$ is our
$\bar\ell_t(a)$; both average over the mediator while keeping the
latent loss vector $\bell_t$ fixed.
Their Section~4 assumes, in our notation,
\begin{equation}
    \mathbb E[\bar\ell_t(a)-\bar\ell_t(a^\star)]
    \ge \Delta-\xi_t
    \quad(a\ne a^\star),
    \qquad
    \sum_{t=1}^T\xi_t\le C,
    \label{eq:comparison-eldowa-marginal}
\end{equation}
where $\Delta\in(0,1]$ is a common gap lower bound and
$\xi_t\ge0$ are deterministic.
Their proof of Theorem~3 uses the aggregate lower bound
\begin{equation}
    \Reg_T
    \ge
    \Delta\sum_{t=1}^T\mathbb E[1-p_t(a^\star)]-C\,.
    \label{eq:comparison-eldowa-aggregate}
\end{equation}
This is the common-gap version of
\eqref{eq:comparison-aggregate-sb}, obtained by setting
$\Delta_{\mathcal A}(a)=\Delta$ for $a\ne a^\star$ and
$\Delta_{\mathcal A}(a^\star)=0$.
More generally, our aggregate condition implies
\eqref{eq:comparison-eldowa-aggregate} with
$\Delta=\min_{a\ne a^\star}\Delta_{\mathcal A}(a)$.

However, \eqref{eq:comparison-eldowa-marginal} alone does not justify
\eqref{eq:comparison-eldowa-aggregate} when losses are dependent
across rounds. The learner can select an action more often on
histories where its conditional gap is small, so in general
\[
    \mathbb E\!\left[
        p_t(a)(\bar\ell_t(a)-\bar\ell_t(a^\star))\right]
    \ne
    \mathbb E[p_t(a)]\,
    \mathbb E[\bar\ell_t(a)-\bar\ell_t(a^\star)]\,.
\]
An unconditional gap describes the action's average cost across
possible histories, whereas regret weights each history by how
often the learner selects the action there.
Conditioning the gap assumption on $\HH_{t-1}$, or imposing
\eqref{eq:comparison-eldowa-aggregate} directly, supplies the
needed justification. In the usual i.i.d.\ model the current loss
vector is independent of the past, so the unconditional and
history-conditional expected gaps coincide.

\paragraph{A two-round illustration.}
Let $\bM=\bI_2$ and $T=2$. Before play, choose either
\[
    \bell_1=\bell_2=(0,1/2)
    \qquad\text{or}\qquad
    \bell_1=\bell_2=(0,1),
\]
each with probability $1/2$. Action $1$ is uniquely optimal in
both cases, and the unconditional gap of action $2$ is $3/4$ in
each round. Thus \eqref{eq:comparison-eldowa-marginal} holds with
$a^\star=1$, $\Delta=3/4$, and $C=0$.

Consider a learner that plays action $2$ in round~1 and repeats
it only if its observed loss is $1/2$; otherwise it switches to
action $1$. The two equally likely trajectories are
\[
\begin{array}{c|c|c|c}
    \text{Loss of action }2
    & (A_1,A_2)
    & \text{Total loss}
    & \text{Selections of action }2
    \\ \hline
    1/2 & (2,2) & 1 & 2 \\
    1   & (2,1) & 1 & 1
\end{array}
\]
Consequently,
\[
    \Reg_2=1
    <\frac98
    =\frac34\sum_{t=1}^2\mathbb E[1-p_t(1)]\,.
\]
The unconditional condition holds, but the aggregate condition
fails with $\bDelta_{\mathcal A}=(0,3/4)$ and $C=0$.
One learner violating it suffices to rule out the regime-level
self-bounding constraint at these parameters.

In round~2 the learner selects action $2$ with probability $1/2$,
and whenever it does so the loss is $1/2$. The actual expected
regret contribution is therefore $1/4$, whereas charging the
unconditional gap would give $(1/2)(3/4)=3/8$.
The first observation reveals which sequence was chosen; the
environment never changes that sequence in response to play.
The example identifies a missing implication in the argument,
not a violation of the regret upper bound for their algorithm.
Indeed, this environment satisfies a conditional gap bound, and
therefore the aggregate constraint for every learner, with the
smaller vector $\bDelta_{\mathcal A}=(0,1/2)$ and $C=0$.

\paragraph{Regret guarantees.}
The bounds in
\citet[Theorem~1]{ZS21}, applied directly to the actions while
ignoring the mediator identity and retaining the observed loss, imply
\[
    \Reg_T
    =O\!\left(
        S_{\mathcal A}(1+\log T)
        +\sqrt{C S_{\mathcal A}(1+\log T)}
    \right).
\]
Under the aggregate condition used in their proof,
\citet[Theorem~3]{eldowa2024information} gives
\[
    \Reg_T
    =O\!\left(
        \frac{\mathcal C(\bM)}{\Delta}\log T\log(|\mathcal A|T)
        +\sqrt{\frac{C\mathcal C(\bM)}{\Delta}
                   \log T\log(|\mathcal A|T)}
        +\log|\mathcal A|
    \right)\,.
\]
Our Theorem~\ref{thm:main} gives
\[
    \Reg_T\le B_T+\sqrt{CB_T},
    \qquad
    B_T=K+\kappa
        \min\left\{S_{\mathcal A},S_{\mathcal Z}^{\mathrm a}\right\}
        \left(1+\log T\right)\,.
\]
Here $K$ is independent of $T$ and $C$ for fixed $\bM$, $\bDelta_{\mathcal A}$, $c$, $\tau$, and baseline. All three bounds scale as $\sqrt{C}$: relative to action-based Tsallis-INF, our bound also adapts to $S_{\mathcal Z}^{\mathrm a}$; relative to EXP4, it improves $(\log T)^2$ to $\log T$ at $C=0$, though the complexity coefficients are not uniformly ordered. Finally, when $\bM_{\cdot,a^\star}$ has full support, $S_{\mathcal Z}^{\mathrm a}=0$ and our bound reduces to $K+\sqrt{CK}$, independent of $T$.

\section{Proofs}
\label{app:main-proof}

This appendix proves Theorem~\ref{thm:main}, together with a refined $\tau$-independent constant-regret corollary for stationary stochastic environments with strictly positive mechanisms. Specifically, the adversarial regret bound in \eqref{eq:adv-rate} is established in Section~\ref{app:stability-adv} (Lemma~\ref{lem:app-adv}), while the self-bounding bound in \eqref{eq:csb-rate}, its stochastic and full-support consequences, and the stationary full-positive refinement are proved in Section~\ref{app:self-bounding} (Theorem~\ref{thm:app-csb} and Corollary~\ref{cor:app-stationary-const}).

The proof follows the standard follow-the-regularized-leader (FTRL) and self-bounding framework of \citet[Section~7.1]{ZS21}. What is specific to Causal Tsallis-INF is that the smooth minimum $F_\tau$ defining the convex regularizer $\psi_t$ in \eqref{eq:smooth} directly supplies the geometric properties required by the analysis: concavity and strict monotonicity of $F_\tau$, a uniform lower bound $(1+\sqrt{\tau})^{-2}$ on the sum of partial derivatives, a sharp Euler imbalance factor $1+\chi\sqrt{\tau}$, strict interiority of every iterate, a Bregman divergence dominating a convex combination of action-space and mediator-space Tsallis divergences, and a sharp lower bound on $\partial_a F_\tau$ (Section~\ref{app:smooth-ftrl}). Using these properties, Section~\ref{app:smooth-ftrl} derives an FTRL regret decomposition in which the decreasing $1/t$ shift moves in the favorable direction and incurs no extra shift penalty. Section~\ref{app:stability-adv} then bounds the one-round stability terms simultaneously for both the threshold RV and fractional RV baselines, and combines this with a rank-based mediator stability bound to prove \eqref{eq:adv-rate}. Finally, Section~\ref{app:self-bounding} caps the local ray-curvature stability on $\supp(\bq^\star)$ before summation and closes the self-bounding constraint \eqref{eq:csb} via a single derivative-integration step for both full and partial support (Theorem~\ref{thm:app-csb}), and proves Corollary~\ref{cor:app-stationary-const} via direct FTRL optimality and Freedman's martingale inequality. Table~\ref{tab:app-roadmap} summarizes where each term of the regret decomposition is controlled.

\begin{table}[t]
\centering
\small
\caption{Roadmap of Appendix~\ref{app:main-proof}: where each component of the FTRL decomposition (Lemma~\ref{lem:app-ftrl}) is bounded.}
\label{tab:app-roadmap}
\begin{tabular}{@{}>{\raggedright\arraybackslash}p{0.25\linewidth}>{\raggedright\arraybackslash}p{0.30\linewidth}>{\raggedright\arraybackslash}p{0.35\linewidth}@{}}
\toprule
Component & Adversarial bound (Section~\ref{app:stability-adv}) & Self-bounding / stochastic (Section~\ref{app:self-bounding})\\
\midrule
Smooth-min \& FTRL & \multicolumn{2}{c}{Lemmas~\ref{lem:app-smooth-min} and~\ref{lem:app-ftrl} (calculus of $F_\tau$, interiority, Bregman split, telescoping)}\\
Penalty \& $\mathcal{U}$ stability & Lemmas~\ref{lem:app-ftrl}, \ref{lem:app-conjugates}, and~\ref{lem:app-adv} & Theorem~\ref{thm:app-csb} (with Lemma~\ref{lem:app-conjugates})\\
Stability on $\supp(\bq^\star)$ & Lemmas~\ref{lem:app-conjugates} and~\ref{lem:app-adv} & Theorem~\ref{thm:app-csb} (capped ray curvature)\\
\midrule
Final combination & Lemma~\ref{lem:app-adv}; \eqref{eq:adv-rate} & Theorem~\ref{thm:app-csb} and Corollary~\ref{cor:app-stationary-const}\\
\bottomrule
\end{tabular}
\end{table}

\subsection{Smooth-min calculus and FTRL decomposition}
\label{app:smooth-ftrl}

As assumed in the problem setup, the mechanism $\bM\in[0,1]^{|\Z|\times|\A|}$ has no zero rows (every mediator is reachable) and pairwise distinct columns. We retain the main-text parameters $c>0$, $\tau\in(0,1)$, and $\sigma_0:=c/(1+\sqrt{\tau})^2$.

We begin by establishing the elementary scalar properties of the smooth minimum $F_\tau\colon[0,\infty)^2\to[0,\infty)$ used in \eqref{eq:smooth}; in particular, part~(b) identifies $(1+\sqrt{\tau})^{-2}$ as the uniform lower bound on $\partial_a F_\tau+\partial_b F_\tau$, which explains the scaling of $\sigma_0$.

\begin{lemma}
\label{lem:app-smooth-min}
Fix $\tau\in(0,1)$, and set $v_0:=\sqrt{5}-2$, $\chi:=2\sqrt{v_0}(1-v_0)/(1+v_0)<0.6006$, and $\gamma_\tau:=\min\{\tau,\,1/(2(1+\sqrt{\tau})^2)\}$. The function $F_\tau\colon[0,\infty)^2\to[0,\infty)$ is continuous, concave, and positively homogeneous of degree~$1$ on $[0,\infty)^2$, and smooth on $(0,\infty)^2$. Moreover, it satisfies the following properties:
\begin{enumerate}
 \item[(a)] For all $a,b\ge 0$,
 \begin{equation}
  \frac{\min\left\{a,b\right\}}{\left(1+\sqrt{\tau}\right)^2}
  \;\le\; F_\tau\left(a,b\right)
  \;\le\; \min\left\{a,b\right\}\,.
  \label{eq:app-f-sandwich}
 \end{equation}
 Furthermore, $\partial_a F_\tau(a,b)>0$ and $\partial_b F_\tau(a,b)>0$ for all $a,b>0$; hence $F_\tau(a,b)$ is strictly increasing in $a$ on $[0,\infty)$ for each fixed $b>0$, and symmetrically strictly increasing in $b$ on $[0,\infty)$ for each fixed $a>0$.
 \item[(b)] For all $a,b>0$,
 \begin{equation}
  \begin{aligned}
   a\,\partial_a F_\tau\left(a,b\right) + b\,\partial_b F_\tau\left(a,b\right)
   &= F_\tau\left(a,b\right), \\
   \partial_a F_\tau\left(a,b\right) + \partial_b F_\tau\left(a,b\right)
   &\ge \frac{1}{\left(1+\sqrt{\tau}\right)^2}\,.
  \end{aligned}
  \label{eq:app-f-euler}
 \end{equation}
 Moreover, for all $a,b>0$,
 \begin{equation}
  \frac{a\,\partial_a F_\tau\left(a,b\right) + b\,\partial_b F_\tau\left(a,b\right)}{\partial_a F_\tau\left(a,b\right) + \partial_b F_\tau\left(a,b\right)}
  \;\le\; \left(1+\chi\sqrt{\tau}\right)\min\left\{a,b\right\}\,.
  \label{eq:app-f-imbalance}
 \end{equation}
 \item[(c)] For all $a,b>0$,
 \begin{equation}
  \partial_a F_\tau\left(a,b\right)
  \;\ge\; \gamma_\tau\min\left\{1,\;\frac{b}{a}\right\}^{3/2}
  \quad\text{and}\quad
  \partial_b F_\tau\left(a,b\right)
  \;\ge\; \gamma_\tau\min\left\{1,\;\frac{a}{b}\right\}^{3/2}\,.
  \label{eq:app-f-tail}
 \end{equation}
\end{enumerate}
\end{lemma}

\begin{proof}
\noindent\textbf{Homogeneity, sandwich bound, and continuity.}
Positive homogeneity of degree~$1$ on $[0,\infty)^2$ and smoothness on $(0,\infty)^2$ follow directly from the definition of $F_\tau$ preceding \eqref{eq:smooth}. Fix $a,b>0$, and write $F:=F_\tau(a,b)$. Because $0<\sqrt{ab}\le\max\{a,b\}$ and $\tau\in(0,1)$, comparing squares gives
\[
 \left|\sqrt{a}-\sqrt{b}\right|
 < \sqrt{\left(\sqrt{a}-\sqrt{b}\right)^2+4\tau\sqrt{ab}}
 \le \left|\sqrt{a}-\sqrt{b}\right| + 2\sqrt{\tau}\max\left\{\sqrt{a},\sqrt{b}\right\}.
\]
Adding $\sqrt{a}+\sqrt{b}$ and using $\sqrt{a}+\sqrt{b}+|\sqrt{a}-\sqrt{b}|=2\max\{\sqrt{a},\sqrt{b}\}$ bounds the denominator of $\sqrt{F}$ strictly above $2\max\{\sqrt{a},\sqrt{b}\}$ and at most $2(1+\sqrt{\tau})\max\{\sqrt{a},\sqrt{b}\}$. Dividing $2\sqrt{ab}$ by this denominator and squaring establishes \eqref{eq:app-f-sandwich} for all $a,b\ge 0$ (the boundary $ab=0$ is immediate), and implies $F_\tau(a,b)\to 0$ whenever $ab\to 0$, proving continuity on $[0,\infty)^2$.

\noindent\textbf{Partial derivatives, concavity, and part~(c).}
For $a,b>0$, set $x:=\sqrt{F/a}$ and $y:=\sqrt{F/b}$, both lying in $(0,1)$ by the strict upper bound $\sqrt{F}<\min\{\sqrt{a},\sqrt{b}\}$ above. Rationalizing the denominator of $\sqrt{F}$ via $(\sqrt{a}+\sqrt{b})^2-((\sqrt{a}-\sqrt{b})^2+4\tau\sqrt{ab})=4(1-\tau)\sqrt{ab}>0$ yields $(1-\tau)F-(\sqrt{a}+\sqrt{b})\sqrt{F}+\sqrt{ab}=0$, or equivalently,
\begin{equation}
 \left(1-x\right)\left(1-y\right) = \tau x y\,.
 \label{eq:app-f-quad}
\end{equation}
Differentiating \eqref{eq:app-f-quad} with respect to $a$ at fixed $b$, using $x_a=\frac{x}{2}(\frac{\partial_a F}{F}-\frac{1}{a})$, $y_a=\frac{y}{2}\frac{\partial_a F}{F}$, and the consequences $1-y+\tau y=(1-y)/x$ and $1-x+\tau x=(1-x)/y$ of \eqref{eq:app-f-quad}, gives $-(1-y)(\frac{\partial_a F}{F}-\frac{1}{a})=(1-x)\frac{\partial_a F}{F}$. Solving for $\partial_a F$ and substituting $1-y=\tau x/(1-x+\tau x)$ from \eqref{eq:app-f-quad} yields
\begin{equation}
 \partial_a F_\tau\left(a,b\right)
 = \frac{x^2\left(1-y\right)}{2-x-y}
 = \frac{\tau x^3}{\tau+\left(1-\tau\right)\left(1-x\right)^2}\,.
 \label{eq:app-f-da}
\end{equation}
Since $x,y\in(0,1)$ and $\tau\in(0,1)$, we obtain $\partial_a F_\tau(a,b)>0$ and symmetrically $\partial_b F_\tau(a,b)>0$, proving strict monotonicity and completing part~(a). Moreover, for fixed $b=1$, positive $1$-homogeneity and part~(a) imply that $x=\sqrt{F_\tau(a,1)/a}=\sqrt{F_\tau(1,1/a)}$ is strictly decreasing in $a>0$, whereas \eqref{eq:app-f-da} is strictly increasing in $x\in(0,1)$. Thus $\partial_a F_\tau(a,1)$ is strictly decreasing in $a>0$, so $a\mapsto F_\tau(a,1)$ is concave on $(0,\infty)$; hence its perspective function $F_\tau(a,b)=b\,F_\tau(a/b,1)$ is concave on $(0,\infty)^2$, and by continuity on $[0,\infty)^2$.

For part~(c), if $a\le b$, then $x\ge y$ in \eqref{eq:app-f-quad} yields $(1-x)^2\le\tau x^2$, i.e., $x\ge 1/(1+\sqrt{\tau})$. Since \eqref{eq:app-f-da} increases with $x$, we obtain $\partial_a F_\tau(a,b)\ge\partial_a F_\tau(1,1)=1/(2(1+\sqrt{\tau})^2)\ge\gamma_\tau$. If instead $a\ge b$, then $s:=1-x$ lies in $[\sqrt{\tau}/(1+\sqrt{\tau}),1)$, and solving \eqref{eq:app-f-quad} for $y=s/(s+\tau(1-s))$ gives $\sqrt{b/a}=x/y=x(1-\tau+\tau/s)$. Dividing $(b/a)^{3/2}=x^3(1-\tau+\tau/s)^3$ by \eqref{eq:app-f-da} cancels $x^3$ identically and yields
\[
 \frac{\left(b/a\right)^{3/2}}{\partial_a F_\tau\left(a,b\right)}
 = \frac{\left(\tau+\left(1-\tau\right)s^2\right)\left(1-\tau+\tau/s\right)^3}{\tau}\,.
\]
Expanding the right-hand side produces a sum of positive multiples of $s^k$ for $k\in\{-3,-2,-1,0,1,2\}$, each convex on $(0,\infty)$. Hence the ratio is convex in $s$ and bounded above on $[\sqrt{\tau}/(1+\sqrt{\tau}),1)$ by its maximum at the endpoints, namely $\max\{2(1+\sqrt{\tau})^2,1/\tau\}=1/\gamma_\tau$. Symmetry establishes \eqref{eq:app-f-tail} and completes part~(c).

\noindent\textbf{Euler identity, total weight, and sharp imbalance bound.}
Differentiating $F_\tau(\lambda a,\lambda b)=\lambda F_\tau(a,b)$ at $\lambda=1$ yields Euler's identity $a\,\partial_a F_\tau(a,b)+b\,\partial_b F_\tau(a,b)=F_\tau(a,b)$. By concavity of $F_\tau$, the tangent bound at $(a,b)$ evaluated at $(1,1)$ gives $(1+\sqrt{\tau})^{-2}=F_\tau(1,1)\le F_\tau(a,b)+\partial_a F_\tau(1-a)+\partial_b F_\tau(1-b)=\partial_a F_\tau+\partial_b F_\tau$, proving \eqref{eq:app-f-euler}.

For \eqref{eq:app-f-imbalance}, by symmetry assume $a\ge b$, so $\min\{a,b\}=b$ and $0<x\le y<1$. Set $u:=x/y\in(0,1]$ and $v:=(1-y)/(1-x)\in(0,1]$. From \eqref{eq:app-f-da} and its symmetric counterpart $\partial_b F=y^2(1-x)/(2-x-y)$, together with $F/b=y^2$, we have
\[
 \frac{F}{b\left(\partial_a F+\partial_b F\right)} - 1
 = \frac{1+v}{1+vu^2} - 1
 = \frac{v\left(1-u^2\right)}{1+vu^2}\,.
\]
Rewriting \eqref{eq:app-f-quad} as $(1-x)^2 v=\tau xy$ gives $1-x=\sqrt{\tau xy/v}$, and hence $1-u=(y-x)/y=(1-x)(1-v)/y=(1-v)\sqrt{\tau u/v}$. Substituting $1-u^2=(1-u)(1+u)$ yields
\[
 \frac{F}{b\left(\partial_a F+\partial_b F\right)} - 1
 = \sqrt{\tau v}\left(1-v\right)\frac{\sqrt{u}\left(1+u\right)}{1+vu^2}
 \le \sqrt{\tau v}\left(1-v\right)\frac{2}{1+v}
 \le \chi\sqrt{\tau},
\]
where the first inequality uses $1+u^2-\sqrt{u}(1+u)=(1-\sqrt{u})(1-u^{3/2})\ge 0$ and $(1+u^2)/(1+vu^2)\le 2/(1+v)$ (since $u^2(1-v)\le 1-v$), and the second follows because $v\mapsto 2\sqrt{v}(1-v)/(1+v)$ has logarithmic derivative $(1-4v-v^2)/(2v(1-v^2))$, which vanishes uniquely on $(0,1)$ at $v_0=\sqrt{5}-2$ and attains its maximum $\chi$. Combining this with Euler's identity establishes \eqref{eq:app-f-imbalance}.
\end{proof}

We now turn to the FTRL iterates in \eqref{eq:ftrl}. Recall the history $\HH_{t-1}$ from the problem setup, and write $\E_{t-1}[\cdot]:=\E[\cdot\mid\HH_{t-1}]$. For any convex function $f$ differentiable near $\bp$, let $D_f(\bu,\bp):=f(\bu)-f(\bp)-\langle\nabla f(\bp),\bu-\bp\rangle$ be its Bregman divergence. Direct expansion gives, for $\bp\in\operatorname{relint}\Delta^{|\A|-1}$, $\bq=\bM\bp$, and $\bu\in\Delta^{|\A|-1}$,
\begin{equation}
 \begin{aligned}
  D_{\psi_\A}\left(\bu,\bp\right) &= \sum_{a\in\A}\frac{\left(\sqrt{u_a}-\sqrt{p_a}\right)^2}{2\sqrt{p_a}}, \\
  D_{\psi_{\mathcal J}}\left(\bu,\bp\right) &= D_{\psi_\Z}\left(\bM\bu,\bq\right) = \sum_{z\in\Z}\frac{\left(\sqrt{\left(\bM\bu\right)_z}-\sqrt{q_z}\right)^2}{2\sqrt{q_z}},
 \end{aligned}
 \label{eq:app-bregman-explicit}
\end{equation}
where the linear calibration term in $\psi_{\mathcal J}$ cancels identically from its Bregman divergence.

The next lemma establishes that every iterate lies strictly inside the simplex, splits the regularizer's Bregman divergence and one-round stability into action-space and mediator-space branches, and decomposes the pseudo-regret via FTRL telescoping.

\begin{lemma}
\label{lem:app-ftrl}
For every round $t\ge 1$:
\begin{enumerate}
 \item[(a)] The FTRL update in \eqref{eq:ftrl} has a unique minimizer $\bp_t\in\operatorname{relint}\Delta^{|\A|-1}$, which is $\HH_{t-1}$-measurable and satisfies $q_t(z)=(\bM\bp_t)_z>0$ for every $z\in\Z$. Consequently, for either the threshold RV or fractional RV baseline, the estimator in \eqref{eq:estimator-g} is well-defined and satisfies $\E_{t-1}[\widehat\bell_t]=\E_{t-1}[\bell_t]$ and $\E_{t-1}[\widehat{\bar\bell}_t]=\E_{t-1}[\bar\bell_t]$.
 \item[(b)] For every $\bp\in\operatorname{relint}\Delta^{|\A|-1}$ and $\bu\in\Delta^{|\A|-1}$, evaluating $\partial_a F_\tau$ and $\partial_b F_\tau$ at $(-\psi_\A(\bp),-\psi_{\mathcal J}(\bp)+1/t)$ yields
 \begin{equation}
  D_{\psi_t}\left(\bu,\bp\right)
  \ge \partial_a F_\tau\,D_{\psi_\A}\left(\bu,\bp\right)
      + \partial_b F_\tau\,D_{\psi_\Z}\left(\bM\bu,\bM\bp\right)\,.
  \label{eq:app-bregman-raw}
 \end{equation}
 In particular, setting $\theta_t:=\partial_a F_\tau/(\partial_a F_\tau+\partial_b F_\tau)\in(0,1)$ evaluated at $(-\psi_\A(\bp_t),-\psi_{\mathcal J}(\bp_t)+1/t)$, every $\bu\in\Delta^{|\A|-1}$ satisfies
 \begin{equation}
  D_{c\sqrt{t}\,\psi_t}\left(\bu,\bp_t\right)
  \ge \sigma_0\sqrt{t}\left(\theta_t\,D_{\psi_\A}\left(\bu,\bp_t\right)
      + \left(1-\theta_t\right)D_{\psi_\Z}\left(\bM\bu,\bq_t\right)\right).
  \label{eq:app-bregman-split}
 \end{equation}
 Defining the one-round stability term and its two branch bounds
 \begin{align*}
  s_t &:= \sup_{\bu\in\Delta^{|\A|-1}}\left\{\left\langle\widehat{\bar\bell}_t,\bp_t-\bu\right\rangle - D_{c\sqrt{t}\,\psi_t}\left(\bu,\bp_t\right)\right\}, \\
  s_t^{(\A)} &:= \sup_{\bu\in\Delta^{|\A|-1}}\left\{\left\langle\widehat{\bar\bell}_t,\bp_t-\bu\right\rangle - \sigma_0\sqrt{t}\,D_{\psi_\A}\left(\bu,\bp_t\right)\right\}, \\
  s_t^{(\mathcal J)} &:= \sup_{\bu\in\Delta^{|\A|-1}}\left\{\left\langle\widehat\bell_t,\bq_t-\bM\bu\right\rangle - \sigma_0\sqrt{t}\,D_{\psi_\Z}\left(\bM\bu,\bq_t\right)\right\},
 \end{align*}
 all three quantities are nonnegative and satisfy
 \begin{equation}
  s_t \le \theta_t\,s_t^{(\A)} + \left(1-\theta_t\right)s_t^{(\mathcal J)}\,.
  \label{eq:app-stab-split}
 \end{equation}
 \item[(c)] For every $t\ge 1$ and $\bp\in\Delta^{|\A|-1}$, we have $0\le -\psi_t(\bp)\le\sqrt{\min\{|\A|,|\Z|\}}$. Moreover, for every horizon $T\ge 1$, the pseudo-regret satisfies
 \begin{equation}
  \Reg_T \le \E\left[\sum_{t=1}^T\left(s_t + c\left(\sqrt{t}-\sqrt{t-1}\right)\left(-\psi_t\left(\bp_t\right)\right)\right)\right],
  \label{eq:app-ftrl-exact}
 \end{equation}
 and in particular,
 \begin{equation}
  \Reg_T \le c\sqrt{\min\left\{|\A|,|\Z|\right\}}
  + \E\left[\sum_{t=1}^T\left(s_t + \frac{c}{2\sqrt{t}}\,\left(-\psi_t\left(\bp_t\right)\right)\right)\right].
  \label{eq:app-ftrl-approx}
 \end{equation}
\end{enumerate}
\end{lemma}

\begin{proof}
\noindent\textbf{Existence, uniqueness, and interiority.}
On $\Delta^{|\A|-1}$, the function $-\psi_\A(\bp)=\sum_{a\in\A}\sqrt{p_a}-1$ is continuous, nonnegative, and strictly concave, while $-\psi_{\mathcal J}(\bp)=\sum_{z\in\Z}\sqrt{(\bM\bp)_z}-\sum_{a\in\A}p_a\sum_{z\in\Z}\sqrt{M_{z,a}}$ is continuous, nonnegative (by concavity of $\sqrt{\cdot}$), and concave; hence $-\psi_{\mathcal J}(\bp)+1/t\ge 1/t>0$. For any distinct $\bp_1,\bp_2\in\Delta^{|\A|-1}$ and $\lambda\in(0,1)$, setting $\bp_\lambda:=\lambda\bp_1+(1-\lambda)\bp_2$, strict concavity of $-\psi_\A$, concavity of $-\psi_{\mathcal J}$, and the monotonicity and concavity of $F_\tau$ in Lemma~\ref{lem:app-smooth-min} yield
\begin{align*}
 -\psi_t\left(\bp_\lambda\right)
 &= F_\tau\left(-\psi_\A\left(\bp_\lambda\right),\, -\psi_{\mathcal J}\left(\bp_\lambda\right)+\frac{1}{t}\right) \\
 &> F_\tau\Bigl(\lambda\left(-\psi_\A\left(\bp_1\right)\right)+\left(1-\lambda\right)\left(-\psi_\A\left(\bp_2\right)\right), \\
 &\qquad\quad \lambda\left(-\psi_{\mathcal J}\left(\bp_1\right)+\frac{1}{t}\right)+\left(1-\lambda\right)\left(-\psi_{\mathcal J}\left(\bp_2\right)+\frac{1}{t}\right)\Bigr) \\
 &\ge \lambda\left(-\psi_t\left(\bp_1\right)\right) + \left(1-\lambda\right)\left(-\psi_t\left(\bp_2\right)\right),
\end{align*}
where the strict inequality uses Lemma~\ref{lem:app-smooth-min}(a) because the second argument is at least $1/t>0$. Thus $\psi_t$ is continuous and strictly convex on the compact simplex $\Delta^{|\A|-1}$, so \eqref{eq:ftrl} admits a unique minimizer $\bp_t$, which depends continuously on the $\HH_{t-1}$-measurable vector $\widehat{\bar\bL}_{t-1}$ and is therefore $\HH_{t-1}$-measurable.

To show interiority, suppose $\bp\in\Delta^{|\A|-1}$ has $p_a=0$ for at least one $a\in\A$, and set $\bp_\varepsilon:=(1-\varepsilon)\bp+(\varepsilon/|\A|)\bone$ for $\varepsilon\in(0,1)$. Because $\sqrt{(1-\varepsilon)p_a+\varepsilon/|\A|}\ge\sqrt{1-\varepsilon}\sqrt{p_a}\ge(1-\varepsilon)\sqrt{p_a}$ for $p_a>0$ and $\sum_{a\in\A}\sqrt{p_a}\le\sqrt{|\A|}$,
\[
 -\psi_\A\left(\bp_\varepsilon\right)-\left(-\psi_\A\left(\bp\right)\right)
 \ge \sqrt{\frac{\varepsilon}{|\A|}}-\varepsilon\sqrt{|\A|},
\]
whereas concavity and nonnegativity of $-\psi_{\mathcal J}$ give $-\psi_{\mathcal J}(\bp_\varepsilon)-(-\psi_{\mathcal J}(\bp))\ge -\varepsilon(-\psi_{\mathcal J}(\bp))$. If $\bp$ is a vertex, then $-\psi_\A(\bp)=-\psi_t(\bp)=0$, and for small $\varepsilon>0$ we have $-\psi_\A(\bp_\varepsilon)\le 1/t\le -\psi_{\mathcal J}(\bp_\varepsilon)+1/t$, so Lemma~\ref{lem:app-smooth-min}(a) yields $-\psi_t(\bp_\varepsilon)\ge(-\psi_\A(\bp_\varepsilon))/(1+\sqrt{\tau})^2$. If $\bp$ is a nonvertex boundary point, then $-\psi_\A(\bp)>0$, and concavity of $F_\tau$ applied at $(-\psi_\A(\bp_\varepsilon),-\psi_{\mathcal J}(\bp_\varepsilon)+1/t)$ gives
\[
 -\psi_t\left(\bp_\varepsilon\right)-\left(-\psi_t\left(\bp\right)\right)
 \ge \partial_a F_\tau\cdot\left(-\psi_\A\left(\bp_\varepsilon\right)+\psi_\A\left(\bp\right)\right)
 + \partial_b F_\tau\cdot\left(-\psi_{\mathcal J}\left(\bp_\varepsilon\right)+\psi_{\mathcal J}\left(\bp\right)\right),
\]
where $\partial_a F_\tau,\partial_b F_\tau$ converge to positive limits at $(-\psi_\A(\bp),-\psi_{\mathcal J}(\bp)+1/t)\in(0,\infty)^2$ as $\varepsilon\downarrow 0$. In either case, $c\sqrt{t}(\psi_t(\bp_\varepsilon)-\psi_t(\bp))$ decreases at rate $-\Omega(\sqrt{\varepsilon})$, dominating the $O(\varepsilon)$ linear loss change $\langle\widehat{\bar\bL}_{t-1},\bp_\varepsilon-\bp\rangle$; hence no boundary point minimizes \eqref{eq:ftrl}, so $\bp_t\in\operatorname{relint}\Delta^{|\A|-1}$. Since $\bM$ has no zero rows, $q_t(z)=(\bM\bp_t)_z>0$ for all $z\in\Z$. Because $B_t(z)$ is $\HH_{t-1}$-measurable and $\bell_t$ is conditionally independent of $(A_t,Z_t)$ given $\HH_{t-1}$ with $\P[Z_t=z\mid\HH_{t-1}]=q_t(z)$, taking $\E_{t-1}$ in \eqref{eq:estimator-g} yields $\E_{t-1}[\widehat\bell_t]=\E_{t-1}[\bell_t]$ and $\E_{t-1}[\widehat{\bar\bell}_t]=\bM^\top\E_{t-1}[\widehat\bell_t]=\E_{t-1}[\bar\bell_t]$, proving part~(a).

\noindent\textbf{Composite Bregman inequality and stability split.}
Fix $\bp\in\operatorname{relint}\Delta^{|\A|-1}$ and $\bu\in\Delta^{|\A|-1}$, and evaluate $\partial_a F_\tau,\partial_b F_\tau$ at $(-\psi_\A(\bp),-\psi_{\mathcal J}(\bp)+1/t)\in(0,\infty)^2$. By concavity of $F_\tau$ (Lemma~\ref{lem:app-smooth-min}), negating the first-order tangent upper bound gives
\[
 \psi_t\left(\bu\right)-\psi_t\left(\bp\right)
 \ge \partial_a F_\tau\left(\psi_\A\left(\bu\right)-\psi_\A\left(\bp\right)\right)
 + \partial_b F_\tau\left(\psi_{\mathcal J}\left(\bu\right)-\psi_{\mathcal J}\left(\bp\right)\right).
\]
Subtracting $\langle\nabla\psi_t(\bp),\bu-\bp\rangle=\partial_a F_\tau\langle\nabla\psi_\A(\bp),\bu-\bp\rangle+\partial_b F_\tau\langle\nabla\psi_{\mathcal J}(\bp),\bu-\bp\rangle$ (from the chain rule) and invoking \eqref{eq:app-bregman-explicit} yields \eqref{eq:app-bregman-raw}. Evaluating \eqref{eq:app-bregman-raw} at $\bp=\bp_t$, multiplying by $c\sqrt{t}$, and using $c(\partial_a F_\tau+\partial_b F_\tau)\ge c/(1+\sqrt{\tau})^2=\sigma_0$ (Lemma~\ref{lem:app-smooth-min}(b)) gives \eqref{eq:app-bregman-split}. Taking $\bu=\bp_t$ shows $s_t,s_t^{(\A)},s_t^{(\mathcal J)}\ge 0$; finally, using $\langle\widehat{\bar\bell}_t,\bp_t-\bu\rangle=\langle\widehat\bell_t,\bq_t-\bM\bu\rangle$, writing the linear term as a $(\theta_t,1-\theta_t)$ convex combination, substituting \eqref{eq:app-bregman-split}, and taking the supremum over each branch separately proves \eqref{eq:app-stab-split}.

\noindent\textbf{FTRL telescoping.}
Set $G_t(\bp):=\langle\widehat{\bar\bL}_{t-1},\bp\rangle+c\sqrt{t}\,\psi_t(\bp)$ for $1\le t\le T$ and $G_{T+1}(\bp):=\langle\widehat{\bar\bL}_T,\bp\rangle+c\sqrt{T}\,\psi_T(\bp)$, with minimizer $\bp_{T+1}\in\Delta^{|\A|-1}$. For any comparator $a\in\A$, applying the FTRL equality \citep[Lemma~7.1]{Orabona2026Online} together with $\psi_T(\be_a)=0$ and $G_{T+1}(\bp_{T+1})\le G_{T+1}(\be_a)$ gives
\[
 \sum_{t=1}^T\left\langle\widehat{\bar\bell}_t,\bp_t-\be_a\right\rangle
 \le -c\,\psi_1\left(\bp_1\right)
 + \sum_{t=1}^T\left(G_t\left(\bp_t\right)-G_{t+1}\left(\bp_{t+1}\right)+\left\langle\widehat{\bar\bell}_t,\bp_t\right\rangle\right).
\]
Because $\bp_t\in\operatorname{relint}\Delta^{|\A|-1}$ minimizes $G_t$, first-order optimality gives $G_t(\bp_{t+1})-G_t(\bp_t)=D_{c\sqrt{t}\,\psi_t}(\bp_{t+1},\bp_t)$, where the linear term cancels from the Bregman divergence. Separating the regularizer change at $t<T$ therefore yields
\begin{align*}
 G_t\left(\bp_t\right)-G_{t+1}\left(\bp_{t+1}\right)+\left\langle\widehat{\bar\bell}_t,\bp_t\right\rangle
 &= \left\langle\widehat{\bar\bell}_t,\bp_t-\bp_{t+1}\right\rangle - D_{c\sqrt{t}\,\psi_t}\left(\bp_{t+1},\bp_t\right) \\
 &\quad + \left(c\sqrt{t}\,\psi_t\left(\bp_{t+1}\right)-c\sqrt{t+1}\,\psi_{t+1}\left(\bp_{t+1}\right)\right)\ind\left\{t<T\right\} \\
 &\le s_t + c\left(\sqrt{t+1}-\sqrt{t}\right)\left(-\psi_{t+1}\left(\bp_{t+1}\right)\right)\ind\left\{t<T\right\},
\end{align*}
where the inequality uses the definition of $s_t$ and the favorable monotonicity $\psi_t(\bp_{t+1})\le\psi_{t+1}(\bp_{t+1})$ (since $1/t>1/(t+1)$ and $F_\tau$ is nondecreasing in its second argument by Lemma~\ref{lem:app-smooth-min}(a)). Summing over $t=1,\dots,T$, reindexing $t+1\mapsto t$ in the penalty sum, taking expectations via part~(a) and $\HH_{t-1}$-measurability of $\bp_t$, and maximizing over $a\in\A$ proves \eqref{eq:app-ftrl-exact}.

Finally, Cauchy--Schwarz gives $-\psi_\A(\bp)\le\sqrt{|\A|}-1$, and since $\sum_{z\in\Z}\sqrt{M_{z,a}}\ge\sum_{z\in\Z}M_{z,a}=1$, likewise $-\psi_{\mathcal J}(\bp)\le\sum_{z\in\Z}\sqrt{(\bM\bp)_z}-1\le\sqrt{|\Z|}-1$. By Lemma~\ref{lem:app-smooth-min}(a), for all $t\ge 1$,
\[
 0 \le -\psi_t\left(\bp\right)
 \le \min\left\{-\psi_\A\left(\bp\right),\, -\psi_{\mathcal J}\left(\bp\right)+\frac{1}{t}\right\}
 \le \sqrt{\min\left\{|\A|,|\Z|\right\}}\,.
\]
Moreover, for $t\ge 2$, concavity of $\sqrt{\cdot}$ yields $0\le\sqrt{t}-\sqrt{t-1}-1/(2\sqrt{t})\le 1/(2\sqrt{t-1})-1/(2\sqrt{t})$. Adding the $t=1$ value $1/2$ and telescoping over $t=2,\dots,T$ gives $\sum_{t=1}^T(\sqrt{t}-\sqrt{t-1}-1/(2\sqrt{t}))\le 1-1/(2\sqrt{T})<1$; applying the uniform bound on $-\psi_t(\bp_t)$ in \eqref{eq:app-ftrl-exact} yields \eqref{eq:app-ftrl-approx}.
\end{proof}

\subsection{Single-coordinate stability and adversarial regret}
\label{app:stability-adv}

We now bound the branch stability terms $s_t^{(\A)}$ and $s_t^{(\mathcal J)}$ from Lemma~\ref{lem:app-ftrl}(b). To treat the threshold RV and fractional RV baselines simultaneously, define
\[
 \beta :=
 \begin{cases}
  \dfrac{1}{4\sigma_0}, & \text{threshold RV } \left(\sigma_0 > 1/4\right), \\[2mm]
  \dfrac{1}{2}, & \text{fractional RV } \left(\sigma_0 > 0\right),
 \end{cases}
 \quad\text{and}\quad
 \nu := \max\left\{1,\; \frac{1}{4\left(1-\beta\right)}\right\}.
\]
In both cases $\beta\in(0,1)$ and $\nu\ge 1$; in particular, $\nu=1$ for the fractional RV baseline for all $c>0,\tau\in(0,1)$, and for the threshold RV baseline whenever $\sigma_0\ge 1/3$.

The next lemma computes the exact scalar conjugate of the Tsallis divergence, separates the predictable baseline from the signed residual without weakening the leading curvature, and bounds both stability branches over any predictable subset of mediators.

\begin{lemma}
\label{lem:app-conjugates}
The following bounds hold:
\begin{enumerate}
 \item[(a)] For all $x,d>0$ and $v\in\R$ with $d+2v\sqrt{x}>0$,
 \begin{equation}
  \sup_{y\ge 0}\left\{v\left(x-y\right) - d\,\frac{\left(\sqrt{y}-\sqrt{x}\right)^2}{2\sqrt{x}}\right\}
  = \frac{2v^2 x^{3/2}}{d+2v\sqrt{x}}\,.
  \label{eq:app-sqrt-exact}
 \end{equation}
 Moreover, for any $\bx\in\operatorname{relint}\Delta^{k-1}$, $\bu\in\Delta^{k-1}$, and $\mathcal{I}\subseteq\{1,\dots,k\}$,
 \begin{equation}
  \sum_{i\in\mathcal{I}}\frac{\left(\sqrt{u_i}-\sqrt{x_i}\right)^2}{2\sqrt{x_i}}
  \ge \frac{1}{8}\left(\sum_{i\in\mathcal{I}}\left|u_i-x_i\right|\right)^2.
  \label{eq:app-tsallis-l1}
 \end{equation}
 \item[(b)] Under either baseline, for every round $t\ge 1$ and $z\in\Z$,
 \begin{equation}
  0 \le B_t\left(z\right) \le \frac{1}{2}
  \qquad\text{and}\qquad
  2B_t\left(z\right) \le \beta\sigma_0\sqrt{t\,q_t\left(z\right)}\,.
  \label{eq:app-baseline-margin}
 \end{equation}
 Furthermore, for every $\bx\in\operatorname{relint}\Delta^{k-1}$, $\bb\in[0,1/2]^k$, $d>0$, and vector $\bv\in\R^k$ whose entries all have the same sign (either $\bv\ge\vzero$ or $\bv\le\vzero$) and satisfy $d+2v_i\sqrt{x_i}>0$ for all $i$,
 \begin{equation}
  \sup_{\bu\in\Delta^{k-1}}\left\{\left\langle\bb+\bv,\bx-\bu\right\rangle
  - d\sum_{i=1}^k\frac{\left(\sqrt{u_i}-\sqrt{x_i}\right)^2}{2\sqrt{x_i}}\right\}
  \le \frac{1}{2d} + \sum_{i=1}^k\frac{2v_i^2 x_i^{3/2}}{d+2v_i\sqrt{x_i}}\,.
  \label{eq:app-baseline-sep}
 \end{equation}
 \item[(c)] For every round $t\ge 1$ and every $\HH_{t-1}$-measurable subset $\mathcal{E}\subseteq\Z$,
 \begin{equation}
  \begin{aligned}
   \E_{t-1}\left[\ind\left\{Z_t\in\mathcal{E}\right\} s_t^{(\A)}\right]
   &\le \frac{1}{2\sigma_0\sqrt{t}}\sum_{z\in\mathcal{E}} q_t\left(z\right) \\
   &\quad + \frac{2\nu}{\sigma_0\sqrt{t}}\min\left\{\sum_{a\in\A}\sqrt{p_t\left(a\right)}\sum_{z\in\mathcal{E}} M_{z,a},\;
     \sum_{z\in\mathcal{E}}\sqrt{q_t\left(z\right)}\right\},
  \end{aligned}
  \label{eq:app-stab-A}
 \end{equation}
 and
 \begin{equation}
  \E_{t-1}\left[\ind\left\{Z_t\in\mathcal{E}\right\} s_t^{(\mathcal J)}\right]
  \le \frac{1}{2\sigma_0\sqrt{t}}\sum_{z\in\mathcal{E}} q_t\left(z\right)
  + \frac{2\nu}{\sigma_0\sqrt{t}}\sum_{z\in\mathcal{E}}\sqrt{q_t\left(z\right)}\,.
  \label{eq:app-stab-J}
 \end{equation}
\end{enumerate}
\end{lemma}

\begin{proof}
\noindent\textbf{Scalar conjugate and subset $\ell_1$ lower bound.}
Expanding the objective in \eqref{eq:app-sqrt-exact} as a quadratic in $\sqrt{y}\ge 0$ gives
\[
 v\left(x-y\right) - d\,\frac{\left(\sqrt{y}-\sqrt{x}\right)^2}{2\sqrt{x}}
 = -\left(v+\frac{d}{2\sqrt{x}}\right)y + d\sqrt{y} + \left(vx - \frac{d\sqrt{x}}{2}\right).
\]
Because $d+2v\sqrt{x}>0$, the leading coefficient is strictly negative and the unique maximizer over $\sqrt{y}\ge 0$ is $\sqrt{y}=d\sqrt{x}/(d+2v\sqrt{x})>0$. Substituting this value gives $d^2\sqrt{x}/(2(d+2v\sqrt{x})) + vx - d\sqrt{x}/2 = 2v^2x^{3/2}/(d+2v\sqrt{x})$, proving \eqref{eq:app-sqrt-exact}. For \eqref{eq:app-tsallis-l1}, writing $|u_i-x_i|=|\sqrt{u_i}-\sqrt{x_i}|(\sqrt{u_i}+\sqrt{x_i})$ and applying Cauchy--Schwarz gives
\[
 \left(\sum_{i\in\mathcal{I}}\left|u_i-x_i\right|\right)^2
 \le \left(\sum_{i\in\mathcal{I}}\frac{\left(\sqrt{u_i}-\sqrt{x_i}\right)^2}{\sqrt{x_i}}\right)
     \left(\sum_{i\in\mathcal{I}}\sqrt{x_i}\left(\sqrt{u_i}+\sqrt{x_i}\right)^2\right).
\]
Since $\sqrt{x_i}\le 1$ and $(\sqrt{u_i}+\sqrt{x_i})^2\le 2(u_i+x_i)$, the second factor is at most $2\sum_{i=1}^k(u_i+x_i)=4$, which yields \eqref{eq:app-tsallis-l1} and completes part~(a).

\noindent\textbf{Baseline admissibility and opposite-sign separation.}
For the threshold RV baseline, $B_t(z)=\frac{1}{2}\ind\{q_t(z)\ge 16/t\}\in[0,1/2]$; whenever $B_t(z)>0$, $\sqrt{t\,q_t(z)}\ge 4$ implies $2B_t(z)=1\le\frac{1}{4}\sqrt{t\,q_t(z)}=\beta\sigma_0\sqrt{t\,q_t(z)}$. For the fractional RV baseline in \eqref{eq:baselines}, $\sqrt{1+s_{t,z}^2}>s_{t,z}$ gives $s_{t,z}/(1+s_{t,z}+\sqrt{1+s_{t,z}^2})<1/2$, while the cap $s_{t,z}/4$ gives $2B_t(z)\le s_{t,z}/2=\beta\sigma_0\sqrt{t\,q_t(z)}$, proving \eqref{eq:app-baseline-margin}. For \eqref{eq:app-baseline-sep}, fix $\bu\in\Delta^{k-1}$. Suppose first that $\bv\ge\vzero$. Since $\langle\bone,\bx-\bu\rangle=0$, shifting $\bb$ by $-\frac{1}{2}\bone$ gives $\langle\bb,\bx-\bu\rangle=\sum_{i=1}^k(\frac{1}{2}-b_i)(u_i-x_i)$ with $0\le\frac{1}{2}-b_i\le\frac{1}{2}$. Let $\mathcal{I}_+:=\{i:u_i>x_i\}$ and $\mathcal{I}_-:=\{i:u_i\le x_i\}$. On $\mathcal{I}_+$ we have $v_i(x_i-u_i)\le 0$ and $(\frac{1}{2}-b_i)(u_i-x_i)\le\frac{1}{2}(u_i-x_i)$, whereas on $\mathcal{I}_-$ we have $(\frac{1}{2}-b_i)(u_i-x_i)\le 0$. Splitting the divergence across $\mathcal{I}_+$ and $\mathcal{I}_-$ therefore yields
\begin{align*}
 \left\langle\bb+\bv,\bx-\bu\right\rangle - d\sum_{i=1}^k\frac{\left(\sqrt{u_i}-\sqrt{x_i}\right)^2}{2\sqrt{x_i}}
 &\le \left(\frac{1}{2}\sum_{i\in\mathcal{I}_+}\left(u_i-x_i\right) - d\sum_{i\in\mathcal{I}_+}\frac{\left(\sqrt{u_i}-\sqrt{x_i}\right)^2}{2\sqrt{x_i}}\right) \\
 &\quad + \sum_{i\in\mathcal{I}_-}\left(v_i\left(x_i-u_i\right) - d\,\frac{\left(\sqrt{u_i}-\sqrt{x_i}\right)^2}{2\sqrt{x_i}}\right).
\end{align*}
Setting $m:=\sum_{i\in\mathcal{I}_+}(u_i-x_i)\ge 0$, \eqref{eq:app-tsallis-l1} bounds the first parenthesis by $\frac{1}{2}m - \frac{d}{8}m^2 \le \frac{1}{2d}$. Bounding each summand on $\mathcal{I}_-$ by its nonnegative supremum in \eqref{eq:app-sqrt-exact} and extending the sum to all $i\in\{1,\dots,k\}$ proves \eqref{eq:app-baseline-sep}. When $\bv\le\vzero$, keeping $\bb\in[0,1/2]^k$ unshifted and swapping the roles of $\{i:u_i<x_i\}$ and $\{i:u_i\ge x_i\}$ yields the exact same bound, completing part~(b).

\noindent\textbf{Subset stability for both branches.}
Fix $t\ge 1$, set $d:=\sigma_0\sqrt{t}$, and condition temporarily on $\bell_t$ in addition to $\HH_{t-1}$ (since $\bell_t$ is conditionally independent of $Z_t$ given $\HH_{t-1}$, we retain $\P[Z_t=z\mid\HH_{t-1},\bell_t]=q_t(z)>0$ by Lemma~\ref{lem:app-ftrl}(a)). On the event $\{Z_t=z\}$, the residual $\ell_t(z)-B_t(z)$ lies in $[-B_t(z),1]$; by \eqref{eq:app-baseline-margin}, whenever $\ell_t(z)-B_t(z)<0$, we have $(\ell_t(z)-B_t(z))^2\le 1/4$ and $2(B_t(z)-\ell_t(z))/\sqrt{q_t(z)}\le 2B_t(z)/\sqrt{q_t(z)}\le\beta d$. For the mediator branch, $\widehat\bell_t=\bB_t+v_z\be_z$ with $v_z:=(\ell_t(z)-B_t(z))/q_t(z)$ has at most one nonzero residual entry, and the denominator satisfies $d+2v_z\sqrt{q_t(z)}\ge d$ when $\ell_t(z)\ge B_t(z)$ and $d+2v_z\sqrt{q_t(z)}\ge(1-\beta)d$ otherwise. Relaxing $\bM\bu\in\bM\Delta^{|\A|-1}$ to $\bw\in\Delta^{|\Z|-1}$ in $s_t^{(\mathcal J)}$ and applying \eqref{eq:app-baseline-sep} therefore gives
\[
 s_t^{(\mathcal J)}
 \le \frac{1}{2d} + \frac{2\left(\ell_t\left(z\right)-B_t\left(z\right)\right)^2}{d\sqrt{q_t\left(z\right)}+2\left(\ell_t\left(z\right)-B_t\left(z\right)\right)}
 \le \frac{1}{2d} + \frac{2\nu}{d\sqrt{q_t\left(z\right)}},
\]
where the second inequality bounds the residual term by $2/(d\sqrt{q_t(z)})$ for $\ell_t(z)\ge B_t(z)$ and by $\frac{1}{2(1-\beta)d\sqrt{q_t(z)}}$ for $\ell_t(z)<B_t(z)$, both at most $2\nu/(d\sqrt{q_t(z)})$ by the definition of $\nu$. Multiplying by $q_t(z)$, summing over $z\in\mathcal{E}$, and averaging over $\bell_t$ given $\HH_{t-1}$ proves \eqref{eq:app-stab-J}.

For the action branch, on $\{Z_t=z\}$ we have $\widehat{\bar\bell}_t=\bM^\top\bB_t+\bv$ with $v_a:=(\ell_t(z)-B_t(z))M_{z,a}/q_t(z)$. Since each column of $\bM$ lies in $\Delta^{|\Z|-1}$, $\bM^\top\bB_t\in[0,1/2]^{|\A|}$, and since $M_{z,a}\ge 0$, all coordinates of $\bv$ share the sign of $\ell_t(z)-B_t(z)$. Moreover, $M_{z,a}\le 1$ and $p_t(a)M_{z,a}\le q_t(z)$ imply $M_{z,a}\sqrt{p_t(a)}=\sqrt{M_{z,a}}\sqrt{p_t(a)M_{z,a}}\le\sqrt{q_t(z)}$, so whenever $\ell_t(z)<B_t(z)$, $2(-v_a)\sqrt{p_t(a)}\le 2B_t(z)/\sqrt{q_t(z)}\le\beta d$. Applying \eqref{eq:app-baseline-sep} with $\bx=\bp_t$ and the same two-sign bound gives
\[
 s_t^{(\A)}
 \le \frac{1}{2d} + \sum_{a\in\A}\frac{2v_a^2\,p_t\left(a\right)^{3/2}}{d+2v_a\sqrt{p_t\left(a\right)}}
 \le \frac{1}{2d} + \frac{2\nu}{d}\sum_{a\in\A}\frac{p_t\left(a\right)^{3/2}M_{z,a}^2}{q_t\left(z\right)^2}\,.
\]
Multiplying by $q_t(z)$ and summing over $z\in\mathcal{E}$ yields the residual term $\frac{2\nu}{d}\sum_{z\in\mathcal{E}}\sum_{a\in\A} p_t(a)^{3/2}M_{z,a}^2/q_t(z)$. On one hand, $p_t(a)M_{z,a}\le q_t(z)$ bounds each summand by $\sqrt{p_t(a)}\,M_{z,a}$, giving $\sum_{a\in\A}\sqrt{p_t(a)}\sum_{z\in\mathcal{E}} M_{z,a}$. On the other hand, writing
\[
 \frac{p_t\left(a\right)^{3/2}M_{z,a}^2}{q_t\left(z\right)}
 = \sqrt{M_{z,a}}\,\sqrt{\frac{p_t\left(a\right)M_{z,a}}{q_t\left(z\right)}}\,\frac{p_t\left(a\right)M_{z,a}}{\sqrt{q_t\left(z\right)}}
 \le \frac{p_t\left(a\right)M_{z,a}}{\sqrt{q_t\left(z\right)}}
\]
and summing over $a\in\A$ yields $\sum_{z\in\mathcal{E}}q_t(z)/\sqrt{q_t(z)}=\sum_{z\in\mathcal{E}}\sqrt{q_t(z)}$. Averaging over $\bell_t$ given $\HH_{t-1}$ proves \eqref{eq:app-stab-A}.
\end{proof}

Applying Lemma~\ref{lem:app-conjugates}(c) with $\mathcal{E}=\Z$ already bounds $\E_{t-1}[s_t^{(\A)}]$ by $O(\sqrt{\min\{|\A|,|\Z|\}/t})$ and $\E_{t-1}[s_t^{(\mathcal J)}]$ by $O(\sqrt{|\Z|/t})$. The next lemma supplies the remaining rank-based bound on $\E_{t-1}[s_t^{(\mathcal J)}]$ and completes the proof of the adversarial guarantee \eqref{eq:adv-rate} in Theorem~\ref{thm:main}.

\begin{lemma}
\label{lem:app-adv}
Set $\lambda:=8((1+\beta)/(1-\beta))^2$ and $C_{\mathrm{rank}}:=\frac{1}{4(1-\beta)}+\frac{2\sqrt{16\lambda+\lambda^2/2}}{1+\beta}$.
\begin{enumerate}
 \item[(a)] For every round $t\ge 1$,
 \begin{equation}
  \E_{t-1}\left[s_t^{(\mathcal J)}\right]
  \le \frac{C_{\mathrm{rank}}\sqrt{\operatorname{rank}\left(\bM\right)}}{\sigma_0\sqrt{t}}\,.
  \label{eq:app-rank-stab}
 \end{equation}
 \item[(b)] Consequently, for every horizon $T\ge 1$,
 \begin{equation}
  \Reg_T
  \le \left(c + \frac{2C_{\mathrm{rank}}}{\sigma_0}\right)\sqrt{\min\left\{|\A|,|\Z|\right\}\,T},
  \label{eq:app-adv-explicit}
 \end{equation}
 which establishes the adversarial guarantee \eqref{eq:adv-rate} in Theorem~\ref{thm:main}.
\end{enumerate}
\end{lemma}

\begin{proof}
\noindent\textbf{Baseline separation and nonlocal gain bounds.}
Fix $t\ge 1$, set $d:=\sigma_0\sqrt{t}$ and $h:=\frac{1+\beta}{2}d$, and condition temporarily on $\bell_t$ in addition to $\HH_{t-1}$. Split the curvature as $d=\frac{1-\beta}{2}d+h$. Since $\bB_t\in[0,1/2]^{|\Z|}$ by Lemma~\ref{lem:app-conjugates}(b), shifting by $-\frac{1}{4}\bone$ gives $\langle\bB_t,\bq_t-\bM\bu\rangle=\langle\bB_t-\frac{1}{4}\bone,\bq_t-\bM\bu\rangle\le\frac{1}{4}\|\bM\bu-\bq_t\|_1$, so Lemma~\ref{lem:app-conjugates}(a) (using \eqref{eq:app-tsallis-l1} with $\mathcal{I}=\Z$) bounds the baseline contribution uniformly over $\bu\in\Delta^{|\A|-1}$ by
\[
 \frac{1}{4}\left\|\bM\bu-\bq_t\right\|_1 - \frac{1-\beta}{16}d\left\|\bM\bu-\bq_t\right\|_1^2
 \le \frac{1}{4\left(1-\beta\right)d}\,.
\]
For the remaining residual objective, set $\xi_z:=\ell_t(z)-B_t(z)\in[-B_t(z),1]$ for each $z\in\Z$, choose a maximizer $\bu^{(z)}\in\Delta^{|\A|-1}$ of $\bu\mapsto\frac{\xi_z}{q_t(z)}(q_t(z)-(\bM\bu)_z)-h\,D_{\psi_\Z}(\bM\bu,\bq_t)$ (which exists by compactness), and write $\bw^{(z)}:=\bM\bu^{(z)}$, $g_z:=\frac{\xi_z}{q_t(z)}(q_t(z)-w_z^{(z)})$, $D_z:=D_{\psi_\Z}(\bw^{(z)},\bq_t)$, and $\delta_{j,z}:=\sqrt{w_j^{(z)}}-\sqrt{q_t(j)}$. Evaluating at $\bu=\bp_t$ gives $g_z\ge h\,D_z\ge 0$, so the residual stability on $\{Z_t=z\}$ is $g_z-h\,D_z\le g_z$.

Observe the exact identity $w_j^{(z)}-q_t(j)=2\sqrt{q_t(j)}\,\delta_{j,z}+\delta_{j,z}^2$ for all $j,z\in\Z$. We claim that every $z\in\Z$ satisfies
\[
 h\sqrt{q_t\left(z\right)}\,g_z \le \lambda\,\xi_z^2 \le \lambda
 \qquad\text{and}\qquad
 g_z \le \frac{\lambda}{4}\,.
\]
Indeed, when $\xi_z\ge 0$, nonnegativity of $g_z$ implies $w_z^{(z)}\le q_t(z)$ (whenever $\xi_z>0$), so $g_z\le\xi_z\le 1$ and $q_t(z)-w_z^{(z)}=(\sqrt{q_t(z)}-\sqrt{w_z^{(z)}})(\sqrt{q_t(z)}+\sqrt{w_z^{(z)}})\le 2\sqrt{q_t(z)}\,|\delta_{z,z}|$, giving $g_z\le 2|\xi_z||\delta_{z,z}|/\sqrt{q_t(z)}$. When $\xi_z<0$, nonnegativity of $g_z$ implies $w_z^{(z)}\ge q_t(z)$, so $\delta_{z,z}\ge 0$ and
\[
 g_z = \frac{2|\xi_z|\,\delta_{z,z}}{\sqrt{q_t\left(z\right)}} + \frac{|\xi_z|\,\delta_{z,z}^2}{q_t\left(z\right)}
 \le \frac{2|\xi_z|\,\delta_{z,z}}{\sqrt{q_t\left(z\right)}} + \frac{2B_t\left(z\right)}{\sqrt{q_t\left(z\right)}}\,D_z
 \le \frac{2|\xi_z|\,\delta_{z,z}}{\sqrt{q_t\left(z\right)}} + \frac{2\beta}{1+\beta}\,g_z,
\]
where the first inequality uses $|\xi_z|\le B_t(z)$ and $\delta_{z,z}^2\le 2\sqrt{q_t(z)}\,D_z$, and the second uses \eqref{eq:app-baseline-margin} together with $\beta d=\frac{2\beta}{1+\beta}h$ and $h\,D_z\le g_z$. Hence $\frac{1-\beta}{1+\beta}g_z\le 2|\xi_z||\delta_{z,z}|/\sqrt{q_t(z)}$ holds for both signs. Squaring and using $\delta_{z,z}^2\le 2\sqrt{q_t(z)}\,D_z\le\frac{2\sqrt{q_t(z)}}{h}g_z$ gives $h\sqrt{q_t(z)}\,g_z\le 8((1+\beta)/(1-\beta))^2\xi_z^2=\lambda\xi_z^2\le\lambda$. For the second claim, if $\xi_z\ge 0$ then $g_z\le 1<2\le\lambda/4$; if $\xi_z<0$ then $|\xi_z|\le B_t(z)\le 1/2$ and $2|\xi_z|/(h\sqrt{q_t(z)})\le 2\beta/(1+\beta)<1$ give $g_z\le\lambda\xi_z^2/(h\sqrt{q_t(z)})<\lambda/4$.

\noindent\textbf{Trace--rank bound.}
Applying $(x+y)^2\le 2x^2+2y^2$ to $w_j^{(z)}-q_t(j)=2\sqrt{q_t(j)}\,\delta_{j,z}+\delta_{j,z}^2$ and dividing by $q_t(j)$ gives
\[
 \frac{\left(q_t\left(j\right)-w_j^{(z)}\right)^2}{q_t\left(j\right)}
 \le 16\sqrt{q_t\left(j\right)}\,\frac{\delta_{j,z}^2}{2\sqrt{q_t\left(j\right)}}
 + 8\left(\frac{\delta_{j,z}^2}{2\sqrt{q_t\left(j\right)}}\right)^2.
\]
Multiplying by $g_j$, summing over $j\in\Z$, and using $g_j\sqrt{q_t(j)}\le\lambda/h$, $g_j\le\lambda/4$, $\sum_j a_j^2\le(\sum_j a_j)^2$ (for $a_j\ge 0$), $D_z\le g_z/h$, and $g_z\le\lambda/4$ yields
\[
 \sum_{j\in\Z} g_j\,\frac{\left(q_t\left(j\right)-w_j^{(z)}\right)^2}{q_t\left(j\right)}
 \le \frac{16\lambda}{h}\,D_z + 2\lambda\,D_z^2
 \le \frac{16\lambda\,g_z + 2\lambda\,g_z^2}{h^2}
 \le \frac{16\lambda + \lambda^2/2}{h^2}\,g_z\,.
\]
Now define the $|\Z|\times|\Z|$ matrix $\mathbf{H}$ with entries
\[
 H_{j,z} := \xi_z\sqrt{\frac{g_j\,g_z\,q_t\left(z\right)}{q_t\left(j\right)}}\left(q_t\left(j\right)-w_j^{(z)}\right),
 \qquad j,z\in\Z\,.
\]
Factoring $\mathbf{H}=\operatorname{diag}(\sqrt{g_j/q_t(j)})\,\bM\,\mathbf{U}$, where column $z$ of $\mathbf{U}\in\R^{|\A|\times|\Z|}$ is $\xi_z\sqrt{g_z\,q_t(z)}(\bp_t-\bu^{(z)})$, shows $\operatorname{rank}(\mathbf{H})\le\operatorname{rank}(\bM)$. Its diagonal entries satisfy $H_{z,z}=q_t(z)g_z^2$, so $\operatorname{tr}(\mathbf{H})=\sum_{z\in\Z}q_t(z)g_z^2\ge 0$, while $\xi_z^2\le 1$ and the display above give
\[
 \left\|\mathbf{H}\right\|_F^2
 = \sum_{z\in\Z}\xi_z^2\,q_t\left(z\right)g_z\sum_{j\in\Z}g_j\,\frac{\left(q_t\left(j\right)-w_j^{(z)}\right)^2}{q_t\left(j\right)}
 \le \frac{16\lambda + \lambda^2/2}{h^2}\,\operatorname{tr}\left(\mathbf{H}\right).
\]
Letting $\mathbf{P}$ be the orthogonal projection onto the column space of $\mathbf{H}$, we have $\mathbf{P}\mathbf{H}=\mathbf{H}$ and $\|\mathbf{P}\|_F^2=\operatorname{tr}(\mathbf{P})=\operatorname{rank}(\mathbf{H})$, so Cauchy--Schwarz gives $\operatorname{tr}(\mathbf{H})=\operatorname{tr}(\mathbf{P}\mathbf{H})\le\|\mathbf{P}\|_F\|\mathbf{H}\|_F\le\sqrt{\operatorname{rank}(\bM)}\,\|\mathbf{H}\|_F$. Combining the two bounds yields $\sum_{z\in\Z}q_t(z)g_z^2\le\frac{16\lambda+\lambda^2/2}{h^2}\operatorname{rank}(\bM)$. By Cauchy--Schwarz, the expected residual stability is at most $\sum_{z\in\Z}q_t(z)g_z\le\sqrt{\sum_{z\in\Z}q_t(z)g_z^2}\le\frac{\sqrt{16\lambda+\lambda^2/2}}{h}\sqrt{\operatorname{rank}(\bM)}$. Adding the baseline bound $\frac{1}{4(1-\beta)d}$, substituting $h=\frac{1+\beta}{2}d$, and averaging over $\bell_t$ given $\HH_{t-1}$ proves \eqref{eq:app-rank-stab}.

\noindent\textbf{Proof of the adversarial regret bound.}
Applying Lemma~\ref{lem:app-conjugates}(c) (using \eqref{eq:app-stab-A} with $\mathcal{E}=\Z$) together with Cauchy--Schwarz ($\sum_{a\in\A}\sqrt{p_t(a)}\le\sqrt{|\A|}$ and $\sum_{z\in\Z}\sqrt{q_t(z)}\le\sqrt{|\Z|}$) gives $\E_{t-1}[s_t^{(\A)}]\le(\frac{1}{2}+2\nu)\sqrt{\min\{|\A|,|\Z|\}}/(\sigma_0\sqrt{t})$. Because $\lambda>8$, we have $C_{\mathrm{rank}}>\frac{2\lambda/\sqrt{2}}{1+\beta}=\frac{8\sqrt{2}(1+\beta)}{(1-\beta)^2}>\frac{8}{1-\beta}>\frac{1}{2}+2\nu$. Combining this with \eqref{eq:app-rank-stab}, $\operatorname{rank}(\bM)\le\min\{|\A|,|\Z|\}$, and Lemma~\ref{lem:app-ftrl}(b) (via \eqref{eq:app-stab-split} and $\HH_{t-1}$-measurability of $\theta_t\in(0,1)$) yields
\[
 \E_{t-1}\left[s_t\right]
 \le \theta_t\,\E_{t-1}\left[s_t^{(\A)}\right] + \left(1-\theta_t\right)\E_{t-1}\left[s_t^{(\mathcal J)}\right]
 \le \frac{C_{\mathrm{rank}}\sqrt{\min\left\{|\A|,|\Z|\right\}}}{\sigma_0\sqrt{t}}\,.
\]
Substituting this bound and $-\psi_t(\bp_t)\le\sqrt{\min\{|\A|,|\Z|\}}$ into Lemma~\ref{lem:app-ftrl}(c), \eqref{eq:app-ftrl-exact}, telescoping $\sum_{t=1}^T(\sqrt{t}-\sqrt{t-1})=\sqrt{T}$, and using $\sum_{t=1}^T t^{-1/2}\le\int_0^T x^{-1/2}\,dx=2\sqrt{T}$ proves \eqref{eq:app-adv-explicit}. Since $c+2C_{\mathrm{rank}}/\sigma_0$ depends only on $c$, $\tau$, and the choice of baseline, this establishes \eqref{eq:adv-rate} in Theorem~\ref{thm:main}.
\end{proof}

\subsection{Localization, self-bounding regret, and stationary full-positive refinement}
\label{app:self-bounding}

We now prove the self-bounding guarantee \eqref{eq:csb-rate} in Theorem~\ref{thm:main}, its stochastic and full-support consequences, and a sharp $\tau$-independent constant-regret corollary for stationary stochastic environments with strictly positive mechanisms. Throughout this subsection, suppose the environment satisfies the $(\bDelta_\A,C,T)$ self-bounding constraint \eqref{eq:csb} with a unique zero $a^\star\in\A$ of $\bDelta_\A$, so $\Delta_{\min}:=\min_{a\ne a^\star}\Delta_\A(a)>0$ and $\Delta_{\max}:=\max_{a\ne a^\star}\Delta_\A(a)\in(0,1]$. Recall $\bq^\star=\bM_{\cdot,a^\star}$, write $\mathcal{S}:=\supp(\bq^\star)$ and $\mathcal{U}:=\Z\setminus\mathcal{S}$, and abbreviate $J(\bp):=-\psi_{\mathcal J}(\bp)$, $\Gamma(\bp):=\langle\bp,\bDelta_\A\rangle$, $r(\bp):=1-p_{a^\star}$, and $r_t:=r(\bp_t)$.

For any localization radius $\rho\in(0,1/2)$, define the baseline stability coefficients $g:=1/(2\sigma_0)$, $V:=2\nu/\sigma_0$, and global per-round cap $G:=g+V\sqrt{|\Z|}+\frac{c}{2}\sqrt{\min\{|\A|,|\Z|\}}$. Using $\chi$ and $\gamma_\tau$ from Lemma~\ref{lem:app-smooth-min}, define the column divergences and local curvature constant
\begin{align*}
 D_a &:= \sum_{z\in\mathcal{S}}\frac{\left(\sqrt{M_{z,a}}-\sqrt{q^\star\left(z\right)}\right)^2}{2\sqrt{q^\star\left(z\right)}}, \\
 h_\rho &:= \frac{c\,\gamma_\tau}{4}\min\left\{\frac{1}{\sqrt{2\rho}},\;
   \min_{a\ne a^\star}\frac{J\left(\left(1-2\rho\right)\be_{a^\star}+2\rho\be_a\right)}{2\rho\sqrt{|\A|-1}}\right\}^{\!3/2}.
\end{align*}
Because the columns of $\bM$ are pairwise distinct and $\sqrt{\cdot}$ is strictly concave, every mixture $(1-2\rho)\be_{a^\star}+2\rho\be_a$ ($a\ne a^\star$) has strictly positive $J$, so $h_\rho>0$. For $z\in\mathcal{S}$, set $m_z:=(1-\rho)q^\star(z)$ and $d_z:=\max_{a\in\A}|M_{z,a}-q^\star(z)|$. Take $(\epsilon,N):=(0,16)$ for threshold RV ($\sigma_0>1/4$) and $(\epsilon,N):=(1/64,\,256/\sigma_0^2)$ for FRV ($\sigma_0>0$). Set $b_0:=\frac{1}{2}+\epsilon$, let $b_1:=\epsilon$ if $\mathcal{U}=\varnothing$ and $b_1:=\frac{1}{2}$ otherwise, and define
\begin{align*}
 L &:= b_1 + b_0\max_{z\in\mathcal{S}}\frac{d_z}{m_z},
 \qquad
 V_2 := b_1^2 + \sum_{z\in\mathcal{S}}\left(2b_0 b_1 d_z + \frac{b_0^2 d_z^2}{m_z}\right), \\
 H &:= \max\left\{\frac{G}{\rho^{3/4}},\; g + V\sqrt{|\mathcal{U}|} + \frac{c}{2}\max_{a\ne a^\star} D_a + \left(\frac{4}{3}\right)^{\!3/4}\frac{V_2}{2h_\rho}\right\},
 \qquad
 P := \left(G H^2\right)^{1/3}.
\end{align*}

The next theorem bounds the supported and unsupported stability simultaneously, caps the local supported stability \emph{before} summation, and closes the self-bounding constraint \eqref{eq:csb} in a single step for both $S=0$ and $S>0$.

\begin{theorem}
\label{thm:app-csb}
Under the $(\bDelta_\A,C,T)$ self-bounding constraint \eqref{eq:csb} with unique zero $a^\star$ of $\bDelta_\A$, for FRV with any $\sigma_0>0$ or threshold RV with $\sigma_0>1/4$, and any $\rho\in(0,1/2)$, set $S:=\min\{S_\A,S_\Z^{\mathrm a}\}$,
\[
 \kappa := \left(\frac{c}{2} + V\left(1 + \chi\sqrt{\tau}\,\ind\left\{S_\Z^{\mathrm a}>S_\A\right\}\right)\right)^{\!2},
\]
and
\begin{align*}
 K &:= \frac{9P^2}{2\Delta_{\min}}
  + 12P\sqrt{\frac{\kappa S}{\Delta_{\min}}}
  + 2c\left(\sqrt{\min\left\{|\A|,|\Z|\right\}}+\frac{3}{2}\right) \\
 &\quad + 4G\sqrt{\frac{N}{\min_{z\in\mathcal{S}}m_z}}
  + 6\left(\frac{3}{2}\right)^{\!3/4}\frac{\sqrt{GP}\,L}{h_\rho}\,.
\end{align*}
Then, with $B_T:=K+\kappa S(1+\log T)$, Causal Tsallis-INF satisfies
\begin{equation}
 \Reg_T \le B_T + \sqrt{C\,B_T}\,.
 \label{eq:app-csb-explicit}
\end{equation}
Consequently, \eqref{eq:csb-rate} in Theorem~\ref{thm:main} holds with a leading constant $\kappa$ depending only on $c$, $\tau$, the choice of baseline, and whether $S_\Z^{\mathrm a}>S_\A$ (and bounded above uniformly by $(c/2+2\nu(1+\sqrt{\tau})^2(1+\chi\sqrt{\tau})/c)^2$), and a finite additive constant $K\ge 0$ independent of $T$ and $C$.
\end{theorem}

\begin{proof}
Condition on $\HH_{t-1}$ and abbreviate $\bp:=\bp_t$, $\bq:=\bM\bp$, $r:=r(\bp)$, $\Gamma:=\Gamma(\bp)$, $a:=-\psi_\A(\bp)$, $b:=J(\bp)+1/t$, and $Y_t:=\sqrt{t}\,\E_{t-1}[s_t]+\frac{c}{2}F_\tau(a,b)$. Applying Lemma~\ref{lem:app-ftrl}(b)--(c) and Lemma~\ref{lem:app-conjugates}(c) with $\mathcal{E}=\Z$ gives $Y_t\le G$ for every $t\ge 1$ (using $\sum_{z\in\Z}\sqrt{q_z}\le\sqrt{|\Z|}$).

\noindent\textbf{Mediators outside the support.}
Set $U:=\sum_{z\in\mathcal{U}}\sqrt{q_z}$. Because $1-r\le\sqrt{1-r}\le 1$, we have $a\le\sum_{i\ne a^\star}\sqrt{p_i}\le a+r$, and Cauchy--Schwarz yields $\sum_{i\ne a^\star}\sqrt{p_i}\le\sqrt{S_\A\Gamma}$. On $\mathcal{S}$, concavity of $\sqrt{\cdot}$ ensures each summand of $J(\bp)$ is nonnegative, while the tangent inequality $\sqrt{q_z}\le\sqrt{q^\star(z)}+(q_z-q^\star(z))/(2\sqrt{q^\star(z)})$ combined with the identity $(M_{z,i}-q^\star(z))/(2\sqrt{q^\star(z)})-(\sqrt{M_{z,i}}-\sqrt{q^\star(z)})=(\sqrt{M_{z,i}}-\sqrt{q^\star(z)})^2/(2\sqrt{q^\star(z)})$ yields
\begin{equation}
 0 \le \sum_{z\in\mathcal{S}}\left(\sqrt{q_z}-\sum_{i\in\A}p_i\sqrt{M_{z,i}}\right) \le \sum_{i\ne a^\star}p_i D_i\,.
 \label{eq:app-cal-S-exact}
\end{equation}
On $\mathcal{U}$, since $M_{z,a^\star}=0$ and $\sum_{z\in\mathcal{U}}\sqrt{M_{z,i}}\le\sqrt{|\mathcal{U}|}$, combining both parts gives $U-r\sqrt{|\mathcal{U}|}\le J(\bp)\le U+\sum_{i\ne a^\star}p_i D_i$, and hence $b\le U+\sum_{i\ne a^\star}p_i D_i+1/t$ and $U\le b+r\sqrt{|\mathcal{U}|}$.

By Lemma~\ref{lem:app-ftrl}(b) via \eqref{eq:app-stab-split} and Lemma~\ref{lem:app-conjugates}(c) with $\mathcal{E}=\mathcal{U}$ (using $\sum_{z\in\mathcal{U}}q_z\le r$ and $\sum_{i\in\A}\sqrt{p_i}\sum_{z\in\mathcal{U}}M_{z,i}\le\sum_{i\ne a^\star}\sqrt{p_i}\le a+r$),
\[
 \sqrt{t}\,\E_{t-1}\left[\ind\left\{Z_t\in\mathcal{U}\right\} s_t\right]
 \le g\,r + V\left(\theta_t\min\left\{a+r,\,U\right\} + \left(1-\theta_t\right)U\right).
\]
If $S_\Z^{\mathrm a}\le S_\A$, then $S=S_\Z^{\mathrm a}$, the parenthesis is at most $U\le\sqrt{S\Gamma}$, and $\frac{c}{2}F_\tau(a,b)\le\frac{c}{2}b\le\frac{c}{2}(\sqrt{S\Gamma}+r\max_i D_i+1/t)$. Otherwise $S_\Z^{\mathrm a}>S_\A=S>0$, which forces $\mathcal{U}\ne\varnothing$ (so $\sqrt{|\mathcal{U}|}\ge 1$); using $\theta_t(a+r)+(1-\theta_t)(b+r\sqrt{|\mathcal{U}|})\le(\theta_t a+(1-\theta_t)b)+r\sqrt{|\mathcal{U}|}$, Lemma~\ref{lem:app-smooth-min}(b) via \eqref{eq:app-f-imbalance} bounds the parenthesis by $(1+\chi\sqrt{\tau})\min\{a,b\}+r\sqrt{|\mathcal{U}|}\le(1+\chi\sqrt{\tau})\sqrt{S\Gamma}+r\sqrt{|\mathcal{U}|}$, while $\frac{c}{2}F_\tau(a,b)\le\frac{c}{2}a\le\frac{c}{2}\sqrt{S\Gamma}$. In both cases,
\begin{equation}
 Y_t
 \le \sqrt{\kappa S\Gamma}
   + \left(g + V\sqrt{|\mathcal{U}|} + \frac{c}{2}\max_{i\ne a^\star} D_i\right)r
   + \frac{c}{2t}
   + \sqrt{t}\,\E_{t-1}\left[\ind\left\{Z_t\in\mathcal{S}\right\} s_t\right].
 \label{eq:app-yt-decomp}
\end{equation}

\noindent\textbf{Mediators in the support.}
Fix any $\bu\in\operatorname{relint}\Delta^{|\A|-1}$ with $0<x:=r(\bu)\le 2\rho$. Writing $\bu=(1-\frac{x}{2\rho})\be_{a^\star}+\sum_{i\ne a^\star}\frac{u_i}{2\rho}((1-2\rho)\be_{a^\star}+2\rho\be_i)$, concavity of $J$ and $J(\be_{a^\star})=0$ give $J(\bu)\ge x\min_{i\ne a^\star}J((1-2\rho)\be_{a^\star}+2\rho\be_i)/(2\rho)$, while $-\psi_\A(\bu)\le\sqrt{(|\A|-1)x}$. Because $x\le 2\rho$ also implies $1\ge\sqrt{x/(2\rho)}$, we obtain $\min\{1,(J(\bu)+1/t)/(-\psi_\A(\bu))\}\ge\sqrt{x}\,(4h_\rho/(c\gamma_\tau))^{2/3}$. For any tangent vector $\bv$ with $\sum_{i\in\A}v_i=0$ and $\sum_{i\ne a^\star}|v_i|=1$, concavity of $F_\tau$ and $J$ together with $\partial_b F_\tau>0$, Cauchy--Schwarz, $\sum_{i\ne a^\star}u_i^{3/2}\le x^{3/2}$, and Lemma~\ref{lem:app-smooth-min}(c) via \eqref{eq:app-f-tail} yield
\begin{equation}
 \bv^\top\nabla^2\left(c\,\psi_t\right)\left(\bu\right)\bv
 \ge \frac{c\,\partial_a F_\tau}{4}\sum_{i\ne a^\star}\frac{v_i^2}{u_i^{3/2}}
 \ge \frac{c\,\partial_a F_\tau}{4x^{3/2}}
 \ge h_\rho\,x^{-3/4}\,.
 \label{eq:app-hess-loc}
\end{equation}

Set $w:=\max\{r,\,(3/2)^3(L/h_\rho)^4/t^2\}$, and suppose $w\le\rho$ and $t\min_{z\in\mathcal{S}}m_z\ge N$. For every $z\in\mathcal{S}$, $q_z\ge(1-r)q^\star(z)\ge m_z$, so $B_t(z)\in[\frac{1}{2}-\epsilon,\frac{1}{2}]$: under threshold RV, $t q_z\ge 16$ gives $B_t(z)=\frac{1}{2}$; under FRV, $s:=s_{t,z}=\sigma_0\sqrt{t q_z}\ge 16$ gives $s/4\ge 4>1/2$, so \eqref{eq:baselines} selects $B_t(z)=s/(1+s+\sqrt{1+s^2})=(1+s-\sqrt{1+s^2})/2=\frac{1}{2}-1/(2(\sqrt{1+s^2}+s))\ge\frac{1}{2}-1/(4s)\ge\frac{1}{2}-\frac{1}{64}$. On $\{Z_t=z\}$ with $z\in\mathcal{S}$, we therefore have $|\ell_t(z)-B_t(z)|\le\frac{1}{2}+\epsilon=b_0$. Moreover, for every $i\ne a^\star$, since $\sum_{z'\in\Z}(M_{z',i}-q^\star(z'))=0$ and $\sum_{z'\in\Z}[M_{z',i}-q^\star(z')]_+\le 1$, subtracting $\frac{1}{2}$ when $\mathcal{U}=\varnothing$ (or using $B_t\in[0,1/2]^{|\Z|}$ when $\mathcal{U}\ne\varnothing$) gives $|\sum_{z'\in\Z}B_t(z')(M_{z',i}-q^\star(z'))|\le b_1$. Hence $|\widehat{\bar\ell}_t(i)-\widehat{\bar\ell}_t(a^\star)|\le L_z:=b_1+b_0 d_z/q_z\le L$ for all $i\ne a^\star$, and averaging over $Z_t\sim\bq$ given $\HH_{t-1}$ cancels one factor of $q_z$:
\[
 \sum_{z\in\mathcal{S}} q_z L_z^2
 = b_1^2\sum_{z\in\mathcal{S}} q_z + 2b_0 b_1\sum_{z\in\mathcal{S}} d_z + b_0^2\sum_{z\in\mathcal{S}}\frac{d_z^2}{q_z}
 \le V_2\,.
\]

Now fix a realization $\{Z_t=z\}$ ($z\in\mathcal{S}$) and any feasible ray $\bu(u)=\bp+u\bv\in\Delta^{|\A|-1}$ with $\sum_{i\ne a^\star}|v_i|=1$, and put $D(u):=D_{c\psi_t}(\bu(u),\bp)$. For interior points $0<s\le w$, we have $r(\bu(s))\le r+s\le 2w\le 2\rho$, so \eqref{eq:app-hess-loc} gives $D''(s)\ge h_\rho(r+s)^{-3/4}$. Integrating from $D(0)=D'(0)=0$ and applying Jensen's inequality to the convex map $y\mapsto y^{-3/4}$ with densities $1/u$ and $2(u-s)/u^2$ on $[0,u]$ (means $u/2$ and $u/3$) yields, for every interior $u\in(0,w]$,
\[
 D'\left(u\right) \ge \frac{h_\rho\,u}{\left(r+u/2\right)^{3/4}}
 \qquad\text{and}\qquad
 D\left(u\right) \ge \frac{h_\rho\,u^2}{2\left(r+u/3\right)^{3/4}}\,.
\]
Since $\sum_{i\in\A}v_i=0$, the linear gain satisfies $\langle\widehat{\bar\bell}_t,-u\bv\rangle\le L_z u$. If the feasible ray extends beyond $w$, then $r\le w$ gives $\sqrt{t}\,D'(w)\ge h_\rho\sqrt{t}\,w/(3w/2)^{3/4}\ge L\ge L_z$, so concavity of $u\mapsto\langle\widehat{\bar\bell}_t,-u\bv\rangle-\sqrt{t}\,D(u)$ excludes any strictly larger gain at $u>w$. On $0\le u\le w$ (extending to boundary endpoints by continuity of $\psi_t$ from Lemma~\ref{lem:app-smooth-min}), $r+u/3\le 4w/3$ yields $\sqrt{t}\,D(u)\ge h_\rho\sqrt{t}\,u^2/(2(4w/3)^{3/4})$, whose quadratic conjugate over $u\ge 0$ gives $\sqrt{t}\,s_t\le(4w/3)^{3/4}L_z^2/(2h_\rho)$. Averaging over $Z_t\in\mathcal{S}$ gives $\sqrt{t}\,\E_{t-1}[\ind\{Z_t\in\mathcal{S}\}s_t]\le(4/3)^{3/4}V_2 w^{3/4}/(2h_\rho)$.

\noindent\textbf{Unified summation via derivative integration.}
Set $x_t:=\Gamma(\bp_t)/\Delta_{\min}\ge r_t$, $A:=\sqrt{\kappa S\Delta_{\min}}$, and $f(x):=\min\{G,\,H x^{3/4}\}$. For every round $t$ outside the early window $t\min_{z\in\mathcal{S}}m_z<N$, we claim that
\[
 Y_t
 \le A\sqrt{x_t} + \frac{c}{2t} + f\left(w\right)
 \le A\sqrt{x_t} + \frac{c}{2t} + f\left(x_t\right) + f\left(\frac{\left(3/2\right)^3\left(L/h_\rho\right)^4}{t^2}\right).
\]
Indeed, if $w\le\rho<1$, then $r_t\le w\le w^{3/4}$, so \eqref{eq:app-yt-decomp} and the supported bound above give $Y_t\le A\sqrt{x_t}+\frac{c}{2t}+H w^{3/4}$, while $Y_t\le G$ always; if $w>\rho$, then $H\ge G/\rho^{3/4}$ forces $f(w)=G\ge Y_t$. The second inequality uses $w\le\max\{x_t,(3/2)^3(L/h_\rho)^4/t^2\}$ and monotonicity of $f\ge 0$.

On the early rounds $1\le t<N/\min_{z\in\mathcal{S}}m_z$, $Y_t/\sqrt{t}\le G/\sqrt{t}$ sums to at most $\int_0^{N/\min m_z}G\,u^{-1/2}\,du=2G\sqrt{N/\min_{z\in\mathcal{S}}m_z}$. Extending the remaining nonnegative upper-bound terms to all $t=1,\dots,T$, setting $Q:=H(3/2)^{9/4}(L/h_\rho)^3$, the nonincreasing bound $\min\{G/\sqrt{t},\,Q/t^2\}$ integrates on $(0,\infty)$ (splitting at $t=(Q/G)^{2/3}$) to $3G^{2/3}Q^{1/3}=3(3/2)^{3/4}\sqrt{GP}\,L/h_\rho$. Together with $\sum_{t=1}^T\frac{c}{2t^{3/2}}\le\frac{3}{2}c$ and the initial term $c\sqrt{\min\{|\A|,|\Z|\}}$ in Lemma~\ref{lem:app-ftrl}(c), \eqref{eq:app-ftrl-approx}, these deterministic costs sum to at most $D_0:=c(\sqrt{\min\{|\A|,|\Z|\}}+\frac{3}{2})+2G\sqrt{N/\min_{z\in\mathcal{S}}m_z}+3(3/2)^{3/4}\sqrt{GP}\,L/h_\rho$.

For any $\lambda>0$, write $a(x):=A/(2\sqrt{x})$ and $f'(x):=\frac{3}{4}H x^{-1/4}\ind\{x<(G/H)^{4/3}\}$. By the fundamental theorem of calculus,
\[
 \frac{A\sqrt{x_t}+f\left(x_t\right)}{\sqrt{t}} - \lambda x_t
 = \int_0^{x_t}\left(\frac{a\left(x\right)+f'\left(x\right)}{\sqrt{t}}-\lambda\right)dx
 \le \int_0^\infty\left[\frac{a\left(x\right)+f'\left(x\right)}{\sqrt{t}}-\lambda\right]_+ dx,
\]
where $[v]_+:=\max\{v,0\}$. Notice $\int_0^\infty[a(x)/\sqrt{t}-\lambda]_+\,dx=A^2/(4\lambda t)=\kappa S\Delta_{\min}/(4\lambda t)$ (splitting at $x=A^2/(4\lambda^2 t)$). The difference $e_t(x):=[(a(x)+f'(x))/\sqrt{t}-\lambda]_+-[a(x)/\sqrt{t}-\lambda]_+$ equals $\min\{f'(x)/\sqrt{t},\,[(a(x)+f'(x))/\sqrt{t}-\lambda]_+\}$, which is nonnegative and nonincreasing in $t>0$. Summing over $t=1,\dots,T$, bounding $\sum_{t=1}^T e_t(x)\le\int_0^\infty e_t(x)\,dt$, and applying Tonelli's theorem together with $\int_0^\infty[y/\sqrt{t}-\lambda]_+\,dt=y^2/\lambda$ yields
\begin{align*}
 \sum_{t=1}^T\int_0^\infty e_t\left(x\right)dx
 &\le \frac{1}{\lambda}\int_0^{\left(G/H\right)^{4/3}}\left(2a\left(x\right)f'\left(x\right)+f'\left(x\right)^2\right)dx \\
 &= \frac{1}{\lambda}\left(3A P + \frac{9}{8}P^2\right)
  = \frac{\Delta_{\min}}{4\lambda}\left(12P\sqrt{\frac{\kappa S}{\Delta_{\min}}}+\frac{9P^2}{2\Delta_{\min}}\right).
\end{align*}
Using $\sum_{t=1}^T t^{-1}\le 1+\log T$, $\E[\sum_{t=1}^T x_t]\le(\Reg_T+C)/\Delta_{\min}$ from \eqref{eq:csb}, and $B_T-2D_0=\kappa S(1+\log T)+\frac{9P^2}{2\Delta_{\min}}+12P\sqrt{\kappa S/\Delta_{\min}}$, Lemma~\ref{lem:app-ftrl}(c) via \eqref{eq:app-ftrl-approx} gives
\[
 \Reg_T
 \le D_0 + \inf_{\lambda>0}\left\{\frac{\lambda\left(\Reg_T+C\right)}{\Delta_{\min}}
   + \frac{\Delta_{\min}\left(B_T-2D_0\right)}{4\lambda}\right\}
 = D_0 + \sqrt{\left(B_T-2D_0\right)\left(\Reg_T+C\right)}\,.
\]
If $\Reg_T\le D_0$, then \eqref{eq:app-csb-explicit} holds immediately since $2D_0\le B_T$. Otherwise $\Reg_T-D_0>0$; squaring cancels $-2D_0\Reg_T$ from both sides and gives $\Reg_T^2\le B_T(\Reg_T+C)-2D_0 C-D_0^2\le B_T(\Reg_T+C)$, whence the quadratic formula yields $\Reg_T\le\frac{1}{2}(B_T+\sqrt{B_T^2+4CB_T})\le B_T+\sqrt{CB_T}$.
\end{proof}

To conclude the proof of Theorem~\ref{thm:main}, consider a stochastic causal bandit—in which $\E[\bell_t\mid\HH_{t-1}]=\bmu$ almost surely for every $t\ge 1$—with a unique optimal action $a^\star$ and action gaps $\Delta_\A(a)=\bar\ell(a)-\bar\ell(a^\star)\in[0,1]$ from \eqref{eq:def-action-gap}. By \eqref{eq:RegA-gap-form}, the pseudo-regret satisfies \eqref{eq:csb} with $C=0$, so Theorem~\ref{thm:app-csb} yields $\Reg_T\le B_T=K+\kappa\min\{S_\A,S_\Z^{\mathrm a}\}(1+\log T)$. If in addition $M_{z,a^\star}>0$ for every $z\in\Z$, then $\mathcal{U}=\Z\setminus\supp(\bq^\star)=\varnothing$, which gives $S_\Z^{\mathrm a}=0$ in \eqref{eq:Sach}, hence $S=0$ and $B_T=K$. Theorem~\ref{thm:app-csb} then reduces to $\Reg_T\le K$ for all $T\ge 1$, completing the proof of Theorem~\ref{thm:main}.

\noindent\textbf{Sharp $\tau$-independent constant regret under stationary stochastic losses.}
Theorem~\ref{thm:app-csb} holds across arbitrary adversarial self-bounding regimes (where local curvature proportional to $\gamma_\tau$ enters $K$). When losses are stationary stochastic and every entry of $\bM$ is strictly positive, direct FTRL comparison against $\be_{a^\star}$ bypasses the stability analysis entirely and yields a $\tau$-independent constant bound valid for all $c>0$, all $\tau\in(0,1)$, and both baselines.

\begin{corollary}
\label{cor:app-stationary-const}
Consider a stationary stochastic causal bandit with mean mediator loss vector $\bmu\in[0,1]^{|\Z|}$, where the optimal action $a^\star$ is unique with action gaps $\Delta_\A(a)=(\bM^\top\bmu)_a-(\bM^\top\bmu)_{a^\star}>0$ ($a\ne a^\star$), and $\bM$ is strictly positive entrywise, with $q_{\min}(z):=\min_{a\in\A}M_{z,a}>0$. For any $\eta\in(0,1)$ and each $a\ne a^\star$, put $\delta_{z,a}:=M_{z,a}-q^\star(z)$, $x_a:=c D_a+\Delta_\A(a)$,
\[
 b_a := \Delta_\A\left(a\right) + \frac{1}{2} + \max_{z\in\Z}\frac{\left|\delta_{z,a}\right|}{q_{\min}\left(z\right)},
 \qquad
 W_a := \max_{i\in\A}\sum_{z\in\Z}\frac{\delta_{z,a}^2\max\left\{\mu\left(z\right),\,1/4\right\}}{M_{z,i}}
      + \frac{b_a\Delta_\A\left(a\right)}{3}\,.
\]
Then, for every $c>0$, every $\tau\in(0,1)$, and either the threshold RV or fractional RV baseline (including threshold RV when $\sigma_0\le 1/4$), Causal Tsallis-INF satisfies
\begin{equation}
 \Reg_T
 \le 3\left(\frac{\Delta_{\max}\,c^2}{\eta^2}\right)^{\!1/3}
   + \frac{\Delta_{\max}}{\left(1-\eta\right)^2}\sum_{a\ne a^\star}
     \frac{x_a^2 + x_a\sqrt{2\pi W_a} + 2W_a}{\Delta_\A\left(a\right)^2}
 \qquad\text{for all }T\ge 1\,.
 \label{eq:app-stationary-const}
\end{equation}
\end{corollary}

\begin{proof}
For each $t\ge 1$ and $a\ne a^\star$, write $\widehat\Delta_{t,a}:=\widehat{\bar\ell}_t(a)-\widehat{\bar\ell}_t(a^\star)=\sum_{z\in\Z}\delta_{z,a}\widehat\ell_t(z)$, and define the good event $\mathcal{G}_t:=\{\forall a\ne a^\star:\,\sum_{s=1}^{t-1}\widehat\Delta_{s,a}>c\sqrt{t}\,D_a+\eta t\Delta_\A(a)\}$. On $\mathcal{G}_t$, comparing the FTRL minimizer $\bp_t$ in \eqref{eq:ftrl} against $\be_{a^\star}$ (where $\psi_t(\be_{a^\star})=0$) and applying Lemma~\ref{lem:app-smooth-min}(a) and \eqref{eq:app-cal-S-exact} (with $\mathcal{S}=\Z$) yields
\begin{align*}
 c\sqrt{t}\sum_{a\ne a^\star}p_t\left(a\right)D_a + \eta t\,\Gamma\left(\bp_t\right)
 &\le \sum_{a\ne a^\star}p_t\left(a\right)\sum_{s=1}^{t-1}\widehat\Delta_{s,a} \\
 &\le c\sqrt{t}\left(-\psi_t\left(\bp_t\right)\right)
  \le c\sqrt{t}\left(\sum_{a\ne a^\star}p_t\left(a\right)D_a + \frac{1}{t}\right).
\end{align*}
Canceling $c\sqrt{t}\sum_{a\ne a^\star}p_t(a)D_a$ gives $\Gamma(\bp_t)\le c/(\eta t^{3/2})$ on $\mathcal{G}_t$, and always $\Gamma(\bp_t)\le\Delta_{\max}$.

For each $a\ne a^\star$, set $Y_s(a):=\Delta_\A(a)-\widehat\Delta_{s,a}$. By Lemma~\ref{lem:app-ftrl}(a) and $\E[\bell_s\mid\HH_{s-1}]=\bmu$, $\E_{s-1}[Y_s(a)]=0$ almost surely. Because $B_s\in[0,1/2]^{|\Z|}$ and $\sum_{z\in\Z}\delta_{z,a}=0$ imply $|\sum_{z\in\Z}\delta_{z,a}B_s(z)|\le\frac{1}{2}$, while $|\ell_s(Z_s)-B_s(Z_s)|\le 1$ and $q_s(Z_s)\ge q_{\min}(Z_s)$, we have $Y_s(a)\le b_a$ almost surely. For the conditional variance, the $\HH_{s-1}$-measurable baseline contrast drops out, $\ell_s(z)^2\le\ell_s(z)$ and convexity of $B\mapsto(1-2B)\mu(z)+B^2$ on $[0,1/2]$ give $\E_{s-1}[(\ell_s(z)-B_s(z))^2]\le\max\{\mu(z),1/4\}$, and convexity of $q\mapsto 1/q$ yields $1/q_s(z)\le\sum_{i\in\A}p_s(i)/M_{z,i}$. Averaging over $Z_s\sim\bq_s$ (using conditional independence of $\bell_s$ and $Z_s$ given $\HH_{s-1}$) therefore yields
\begin{align*}
 \operatorname{Var}_{s-1}\left(Y_s\left(a\right)\right)
 &\le \sum_{z\in\Z}\frac{\delta_{z,a}^2\max\left\{\mu\left(z\right),\,1/4\right\}}{q_s\left(z\right)} \\
 &\le \max_{i\in\A}\sum_{z\in\Z}\frac{\delta_{z,a}^2\max\left\{\mu\left(z\right),\,1/4\right\}}{M_{z,i}}
  = W_a - \frac{b_a\Delta_\A\left(a\right)}{3}\,.
\end{align*}
Fix $t\ge 1$ and $a\ne a^\star$, and define $u_t:=\sqrt{t}\,[(1-\eta)\Delta_\A(a)\sqrt{t}-x_a]_+$. We claim that
\begin{equation}
 \P\left(\sum_{s=1}^{t-1}\widehat\Delta_{s,a}\le c\sqrt{t}\,D_a+\eta t\Delta_\A\left(a\right)\right)
 \le \exp\left(-\frac{\left[\left(1-\eta\right)\Delta_\A\left(a\right)\sqrt{t}-x_a\right]_+^2}{2W_a}\right).
 \label{eq:app-cor-freedman}
\end{equation}
If $u_t=0$, \eqref{eq:app-cor-freedman} is trivial; otherwise $u_t>0$ (so $t\ge 2$), and on the failure event for action~$a$, using $\sqrt{t}\ge 1$ gives $\sum_{s=1}^{t-1}Y_s(a)\ge(t-1)\Delta_\A(a)-c\sqrt{t}\,D_a-\eta t\Delta_\A(a)\ge\sqrt{t}((1-\eta)\Delta_\A(a)\sqrt{t}-x_a)=u_t$. Because $u_t\le t\Delta_\A(a)$ and $\sum_{s=1}^{t-1}\operatorname{Var}_{s-1}(Y_s(a))\le t(W_a-b_a\Delta_\A(a)/3)$, scalar Freedman's inequality \citep[Theorem~1.1]{tropp2011freedman} yields
\[
 \P\left(\sum_{s=1}^{t-1}Y_s\left(a\right)\ge u_t\right)
 \le \exp\left(-\frac{u_t^2/2}{t\left(W_a-b_a\Delta_\A\left(a\right)/3\right)+b_a u_t/3}\right)
 \le \exp\left(-\frac{u_t^2}{2tW_a}\right),
\]
proving \eqref{eq:app-cor-freedman}. Applying a union bound over $a\ne a^\star$ in $\Reg_T\le\sum_{t=1}^T(\min\{\Delta_{\max},c/(\eta t^{3/2})\}+\Delta_{\max}\P(\mathcal{G}_t^c))$ and substituting \eqref{eq:app-cor-freedman}, every resulting summand is nonnegative and nonincreasing in $t>0$. Bounding each sum by its integral over $t\in(0,\infty)$—splitting the first integral at $t=(c/(\eta\Delta_{\max}))^{2/3}$ and substituting $v=(1-\eta)\Delta_\A(a)\sqrt{t}-x_a$ on $t\ge(x_a/((1-\eta)\Delta_\A(a)))^2$ in the second—establishes \eqref{eq:app-stationary-const}.
\end{proof}

\section{Matching lower bounds}
\label{app:lower-bounds}

This appendix proves Theorem~\ref{thm:lower-bounds}: Section~\ref{app:lb-adv} establishes the adversarial lower bound in part~(a) (Proposition~\ref{prop:lb-adv}), while Section~\ref{app:lb-stoch} proves the stochastic and self-bounding lower bounds in parts~(b) and~(c) (Propositions~\ref{prop:lb-stoch} and~\ref{prop:lb-csb}).

\noindent\textbf{Fixed-horizon information inequalities.}
For $x,y\in[0,1]$, denote the binary relative entropy by $\operatorname{kl}(x,y):=x\log(x/y)+(1-x)\log((1-x)/(1-y))$, with the standard conventions $0\log 0=0\cdot\infty=0$ and $\log(1/0)=\infty$. Fix a mechanism $\bM$, a horizon $T\ge 1$, and any (possibly randomized) algorithm. Consider two stochastic environments with independent Bernoulli mediator losses that share the same loss mean on every $z\notin\mathcal{E}$ and have common means $u\in(0,1)$ and $v\in(0,1)$, respectively, on every $z\in\mathcal{E}$ for a mediator subset $\mathcal{E}\subseteq\Z$. Let $\P_u$ and $\P_v$ denote the induced joint laws of the algorithm's internal randomness and the $T$-round history $\HH_T$, with expectations $\E_u$ and $\E_v$. Because the algorithm's conditional action law and the mechanism's mediator transition $M_{z,A_t}$ are identical under $\P_u$ and $\P_v$, they cancel from the log-likelihood ratio; only the conditional Bernoulli loss given $Z_t\in\mathcal{E}$ differs. By the chain rule of relative entropy, for every $\HH_T$-measurable random variable $Y\in[0,1]$,
\begin{equation}
 \begin{aligned}
  \operatorname{kl}\left(\E_u\left[Y\right],\,\E_v\left[Y\right]\right)
  &\le \KL\left(\P_u\,\|\,\P_v\right) \\
  &= \E_u\left[\sum_{t=1}^T \ind\left\{Z_t\in\mathcal{E}\right\}\right]\operatorname{kl}\left(u,v\right)
   = \E_u\left[\sum_{t=1}^T q_t\left(\mathcal{E}\right)\right]\operatorname{kl}\left(u,v\right),
 \end{aligned}
 \label{eq:lb-dpi}
\end{equation}
where $q_t(\mathcal{E}):=\sum_{z\in\mathcal{E}}q_t(z)$, and the first inequality applies the data-processing inequality to an auxiliary Bernoulli draw with conditional success probability $Y$ given $\HH_T$. Throughout this appendix, we also use three elementary binary relative-entropy bounds: for all $x\in[0,1]$ and $y\in(0,1)$,
\begin{equation}
 2\left(x-y\right)^2
 \le \operatorname{kl}\left(x,y\right)
 \le \frac{\left(x-y\right)^2}{y\left(1-y\right)}
 \qquad\text{and}\qquad
 \operatorname{kl}\left(x,y\right)
 \ge \left(1-x\right)\log\frac{1}{1-y} - \log 2\,.
 \label{eq:lb-kl-bounds}
\end{equation}
Indeed, for $y\in(0,1)$, the lower bound $2(x-y)^2$ follows by integrating $\partial_x^2\operatorname{kl}(x,y)=1/(x(1-x))\ge 4$ twice from $y$ to $x$, the upper bound follows from $\log w\le w-1$ applied to $x/y$ and $(1-x)/(1-y)$, and the final bound follows by dropping $x\log(1/y)\ge 0$ and bounding the binary entropy $-x\log x-(1-x)\log(1-x)$ by $\log 2$.

\subsection{Adversarial lower bound}
\label{app:lb-adv}

\begin{proposition}
\label{prop:lb-adv}
For any integers $|\A|,|\Z|\ge 2$, there exists a mechanism $\bM\in[0,1]^{|\Z|\times|\A|}$ with no zero rows and pairwise distinct columns such that, for every horizon $T$ and every algorithm, there exists a deterministic oblivious loss sequence $(\bell_1,\dots,\bell_T)\in\{0,1\}^{|\Z|\times T}$ on which
\begin{equation}
 \Reg_T \ge \frac{1}{32}\min\left\{T,\,\sqrt{\min\left\{|\A|,|\Z|\right\}\,T}\right\}.
 \label{eq:lb-adv}
\end{equation}
In particular, this establishes part~(a) of Theorem~\ref{thm:lower-bounds}.
\end{proposition}

\begin{proof}
\noindent\textbf{Mechanism construction.}
Set $k:=\min\{|\A|,|\Z|\}\ge 2$, and partition $\Z$ into $k$ nonempty disjoint subsets $\Z_1,\dots,\Z_k$. For each $i\in\{1,\dots,k\}$, let column $\bM_{\cdot,i}$ be the uniform distribution on $\Z_i$, namely $M_{z,i}:=\ind\{z\in\Z_i\}/|\Z_i|$. If $|\A|>k$, assign to each remaining action $a\in\{k+1,\dots,|\A|\}$ a distinct weight $\lambda_a:=(a-k)/(|\A|-k+1)\in(0,1)$ and set $\bM_{\cdot,a}:=\lambda_a\bM_{\cdot,1}+(1-\lambda_a)\bM_{\cdot,2}$. Every row $z\in\Z$ lies in some $\Z_i$ with $M_{z,i}=1/|\Z_i|>0$, so $\bM$ has no zero rows. Moreover, the first $k$ columns have pairwise disjoint nonempty supports, while every additional column $a>k$ has support $\Z_1\cup\Z_2$ and assigns distinct mass $\lambda_a$ to $\Z_1$; hence all columns of $\bM$ are pairwise distinct.

\noindent\textbf{Hard environment and deterministic reduction.}
Fix $T\ge 1$ and any algorithm, and define the reference stochastic environment $\P_0$ in which every mediator $z\in\Z$ incurs an independent $\operatorname{Bern}(1/2)$ loss each round. For each group $i\in\{1,\dots,k\}$, define the $\HH_T$-measurable average exposure $Y_i:=\frac{1}{T}\sum_{t=1}^T\ind\{Z_t\in\Z_i\}\in[0,1]$. Since $\sum_{i=1}^k Y_i=1$, there exists an index $i^\star\in\{1,\dots,k\}$ satisfying $\E_0[Y_{i^\star}]\le 1/k$. Set
\[
 \varepsilon := \frac{1}{8}\min\left\{1,\,\sqrt{\frac{k}{T}}\right\} \in \left(0,\,\frac{1}{8}\right],
\]
and let $\P_{i^\star}$ be the stochastic environment obtained from $\P_0$ by lowering the Bernoulli loss mean on every $z\in\Z_{i^\star}$ to $1/2-\varepsilon$ while leaving all $z\notin\Z_{i^\star}$ at $1/2$. Because $\varepsilon\le 1/8$ implies $(1/2-\varepsilon)(1/2+\varepsilon)=1/4-\varepsilon^2\ge 15/64>1/8$, applying \eqref{eq:lb-dpi} (with $\mathcal{E}=\Z_{i^\star}$, $u=1/2$, $v=1/2-\varepsilon$, and $Y=Y_{i^\star}$) together with \eqref{eq:lb-kl-bounds} gives
\[
 2\left(\E_{i^\star}\left[Y_{i^\star}\right]-\E_0\left[Y_{i^\star}\right]\right)^2
 \le \KL\left(\P_0\,\|\,\P_{i^\star}\right)
 = T\,\E_0\left[Y_{i^\star}\right]\operatorname{kl}\left(\frac{1}{2},\,\frac{1}{2}-\varepsilon\right)
 \le \frac{T}{k}\cdot 8\varepsilon^2\,.
\]
Taking square roots and using $\varepsilon\le\frac{1}{8}\sqrt{k/T}$ and $k\ge 2$ yields
\[
 \E_{i^\star}\left[Y_{i^\star}\right]
 \le \frac{1}{k} + 2\varepsilon\sqrt{\frac{T}{k}}
 \le \frac{1}{2} + \frac{1}{4} = \frac{3}{4}\,.
\]
Under $\P_{i^\star}$, every round satisfies $\E_{i^\star}[\bar\ell_t(A_t)\mid A_t]=\frac{1}{2}-\varepsilon\,\P_{i^\star}[Z_t\in\Z_{i^\star}\mid A_t]$ whereas action $i^\star$ has $\sum_{z\in\Z_{i^\star}}M_{z,i^\star}=1$ and expected loss $1/2-\varepsilon$. Summing over $t=1,\dots,T$ gives
\[
 \E_{i^\star}\left[\sum_{t=1}^T\left(\bar\ell_t\left(A_t\right)-\bar\ell_t\left(i^\star\right)\right)\right]
 = \varepsilon T\left(1-\E_{i^\star}\left[Y_{i^\star}\right]\right)
 \ge \frac{\varepsilon T}{4}
 = \frac{1}{32}\min\left\{T,\,\sqrt{kT}\right\}.
\]
Finally, because the loss sequence $(\bell_1,\dots,\bell_T)\in\{0,1\}^{|\Z|\times T}$ under $\P_{i^\star}$ is drawn before play independently of the learner and the mediator transitions, the tower property implies
\[
 \E_{i^\star}\left[\max_{a\in\A}\,\E_{i^\star}\left[\sum_{t=1}^T\left(\bar\ell_t\left(A_t\right)-\bar\ell_t\left(a\right)\right)\,\middle|\,\bell_1,\dots,\bell_T\right]\right]
 \ge \E_{i^\star}\left[\sum_{t=1}^T\left(\bar\ell_t\left(A_t\right)-\bar\ell_t\left(i^\star\right)\right)\right]
 \ge \frac{\varepsilon T}{4}\,.
\]
Hence there exists a deterministic oblivious loss sequence $(\bell_1,\dots,\bell_T)\in\{0,1\}^{|\Z|\times T}$ on which the algorithm's pseudo-regret satisfies \eqref{eq:lb-adv}.
\end{proof}

\subsection{Stochastic and self-bounding lower bounds}
\label{app:lb-stoch}

Both separation regimes in parts~(b) and~(c) of Theorem~\ref{thm:lower-bounds} arise from a single two-parameter family of mechanisms. Fix $h\in(0,1]$ and an integer $m\ge 1$, and set $\A:=\{1,2\}$ and $\Z:=\{0,1,\dots,m\}$. Let $\be_0,\dots,\be_m$ denote the standard basis vectors of $\R^{m+1}$, and define the mechanism $\bM\in[0,1]^{(m+1)\times 2}$ by
\begin{equation}
 \bM_{\cdot,1} := \be_0,
 \qquad
 \bM_{\cdot,2} := \left(1-h\right)\be_0 + \frac{h}{m}\sum_{z=1}^m \be_z\,.
 \label{eq:lb-witness-M}
\end{equation}
Because $h>0$, every row of $\bM$ is nonzero and the two columns are distinct. Intuitively, $m$ scales the number of unsupported mediators sharing a common loss shift, whereas $h$ scales the probability of reaching those mediators when playing action~$2$.

\begin{proposition}
\label{prop:lb-stoch}
Fix $g\in(0,1/4]$, $h\in(0,1]$, and an integer $m\ge 1$, and consider the mechanism $\bM$ in \eqref{eq:lb-witness-M} with independent Bernoulli mediator losses of mean $1/2$ on mediator~$0$ and mean $1/2+g$ on every mediator $z\in\{1,\dots,m\}$. Then action~$1$ is uniquely optimal with $\Delta_\A(2)=hg$, and
\begin{equation}
 S_\A = \frac{1}{hg},
 \qquad
 S_\Z^{\mathrm a} = \frac{m}{g}\,.
 \label{eq:lb-witness-S}
\end{equation}
Moreover, every algorithm that is uniformly consistent on $\bM$ satisfies
\begin{equation}
 \liminf_{T\to\infty}\frac{\Reg_T}{\log T} \ge \frac{1}{4g}\,.
 \label{eq:lb-stoch}
\end{equation}
In particular, for every $\rho\ge 1$, the choices $(h,m)=(1,\lceil\rho\rceil)$ and $(h,m)=(1/\rho,1)$ yield $0<\rho S_\A\le S_\Z^{\mathrm a}<\infty$ and $0<\rho S_\Z^{\mathrm a}\le S_\A<\infty$, respectively, with $\min\{S_\A,S_\Z^{\mathrm a}\}=1/g$ in both cases, establishing part~(b) of Theorem~\ref{thm:lower-bounds}.
\end{proposition}

\begin{proof}
\noindent\textbf{Complexity parameters.}
Under the stated loss means, the expected action losses are $\bar\ell(1)=1/2$ and $\bar\ell(2)=(1-h)/2+h(1/2+g)=1/2+hg$. Thus action~$1$ is uniquely optimal with gap $\Delta_\A(2)=hg>0$, which gives $S_\A=1/(hg)$ in \eqref{eq:SA}. Moreover, $\bq^\star=\be_0$ has unsupported set $\mathcal{U}=\{1,\dots,m\}$. For any $\bp=(1-p,p)^\top\in\Delta^1$ with $\Gamma(\bp)=hgp>0$ (so $p\in(0,1]$), each mediator $z\in\mathcal{U}$ has probability $(\bM\bp)_z=hp/m$, and therefore
\[
 \frac{\left(\sum_{z\in\mathcal{U}}\sqrt{\left(\bM\bp\right)_z}\right)^2}{\Gamma\left(\bp\right)}
 = \frac{\left(m\sqrt{hp/m}\right)^2}{hgp}
 = \frac{m}{g}\,.
\]
Taking the supremum over $p\in(0,1]$ in \eqref{eq:Sach} yields $S_\Z^{\mathrm a}=m/g$, proving \eqref{eq:lb-witness-S}.

\noindent\textbf{Logarithmic lower bound and separation regimes.}
Fix any algorithm that is uniformly consistent on $\bM$, and write $\P_g$ (with expectation $\E_g$) for the stochastic instance above. Since $q_t(\mathcal{U})=h\,p_t(2)$, the expected exposure to $\mathcal{U}$ is $N_T(g):=\E_g[\sum_{t=1}^T q_t(\mathcal{U})]=\E_g[\sum_{t=1}^T h\,p_t(2)]$, and \eqref{eq:RegA-gap-form} gives $\Reg_T(\P_g)=\E_g[\sum_{t=1}^T hg\,p_t(2)]=g\,N_T(g)$. Fix any $\varepsilon\in(0,1/4]$, and let $\P_{-\varepsilon}$ be the alternative stochastic environment with Bernoulli mean $1/2$ on mediator~$0$ and mean $1/2-\varepsilon$ on every $z\in\mathcal{U}$. Under $\P_{-\varepsilon}$, action~$2$ is uniquely optimal with gap $h\varepsilon$. Define the $\HH_T$-measurable random variable $Y_T:=\frac{1}{T}\sum_{t=1}^T\ind\{A_t=2\}\in[0,1]$. For every $\alpha\in(0,1)$, uniform consistency on $\P_g$ and $\P_{-\varepsilon}$ implies
\[
 \E_g\left[Y_T\right] = \frac{\Reg_T\left(\P_g\right)}{hgT} = o\left(T^{\alpha-1}\right)
 \qquad\text{and}\qquad
 1-\E_{-\varepsilon}\left[Y_T\right] = \frac{\Reg_T\left(\P_{-\varepsilon}\right)}{h\varepsilon T} = o\left(T^{\alpha-1}\right).
\]
In particular, $1-\E_g[Y_T]\to 1$ and $1-\E_{-\varepsilon}[Y_T]\le T^{\alpha-1}$ for all sufficiently large~$T$, so $\log(1/(1-\E_{-\varepsilon}[Y_T]))\ge(1-\alpha)\log T$. Applying \eqref{eq:lb-dpi} (with $\mathcal{E}=\mathcal{U}$, $u=1/2+g$, $v=1/2-\varepsilon$, and $Y=Y_T$) and the final bound in \eqref{eq:lb-kl-bounds} therefore gives, for all sufficiently large~$T$,
\begin{align*}
 N_T\left(g\right)\operatorname{kl}\left(\frac{1}{2}+g,\,\frac{1}{2}-\varepsilon\right)
 &\ge \left(1-\E_g\left[Y_T\right]\right)\log\frac{1}{1-\E_{-\varepsilon}\left[Y_T\right]} - \log 2 \\
 &\ge \left(1-o\left(1\right)\right)\left(1-\alpha\right)\log T - \log 2\,.
\end{align*}
Dividing by $\log T$, taking $\liminf_{T\to\infty}$, and letting $\alpha\downarrow 0$ yields $\liminf_{T\to\infty}N_T(g)/\log T\ge 1/\operatorname{kl}(1/2+g,1/2-\varepsilon)$. Letting $\varepsilon\downarrow 0$ and applying the upper bound $\operatorname{kl}(1/2+g,1/2)\le 4g^2$ from \eqref{eq:lb-kl-bounds} then gives
\[
 \liminf_{T\to\infty}\frac{\Reg_T\left(\P_g\right)}{\log T}
 = g\liminf_{T\to\infty}\frac{N_T\left(g\right)}{\log T}
 \ge \frac{g}{\operatorname{kl}\left(1/2+g,\,1/2\right)}
 \ge \frac{1}{4g},
\]
which proves \eqref{eq:lb-stoch}. Finally, for any $\rho\ge 1$, setting $(h,m)=(1,\lceil\rho\rceil)$ in \eqref{eq:lb-witness-S} gives $S_\A=1/g$ and $S_\Z^{\mathrm a}=\lceil\rho\rceil/g\ge\rho S_\A$, whereas setting $(h,m)=(1/\rho,1)$ gives $S_\A=\rho/g$ and $S_\Z^{\mathrm a}=1/g$, so $\rho S_\Z^{\mathrm a}=S_\A$. In both regimes $\min\{S_\A,S_\Z^{\mathrm a}\}=1/g$, so \eqref{eq:lb-stoch} directly yields part~(b) of Theorem~\ref{thm:lower-bounds}.
\end{proof}

Keeping either mechanism from Proposition~\ref{prop:lb-stoch} and its nominal gap vector fixed while switching the unsupported loss mean after a budget-determined number of plays of action~$2$ yields the matching self-bounding lower bound.

\begin{proposition}
\label{prop:lb-csb}
Fix $g\in(0,1/4]$ and $\rho\ge 1$, and consider either separation regime $(h,m)=(1,\lceil\rho\rceil)$ or $(h,m)=(1/\rho,1)$ of the mechanism $\bM$ in \eqref{eq:lb-witness-M}, retaining the fixed nominal gap vector $\bDelta_\A=(0,hg)^\top$ so that $S:=\min\{S_\A,S_\Z^{\mathrm a}\}=1/g$. For any algorithm satisfying \eqref{eq:adv-rate}, all sufficiently large~$T$, and every $C$ with $S\log T\le C\le\sqrt{T}/S$, there exists a history-dependent causal bandit regime on $\bM$ satisfying the $(\bDelta_\A,C,T)$ self-bounding constraint in \eqref{eq:csb} on which the given algorithm incurs
\begin{equation}
 \Reg_T \ge \frac{1}{32}\sqrt{C\,S\log T}\,.
 \label{eq:lb-csb}
\end{equation}
In particular, this establishes part~(c) of Theorem~\ref{thm:lower-bounds} and completes its proof.
\end{proposition}

\begin{proof}
\noindent\textbf{History-dependent cutoff regimes and universal self-bounding.}
Set $\delta:=\frac{1}{32}\sqrt{(g\log T)/C}$ and $n:=\lfloor C/(hg)\rfloor$. Because $g=1/S$, the admissible budget range $S\log T\le C\le\sqrt{T}/S$ implies
\[
 \frac{\sqrt{\log T}}{32\,T^{1/4}} \le \delta \le \frac{g}{32} \le \frac{1}{128},
 \qquad
 \frac{C}{hg} = \frac{CS}{h} \ge S^2\log T,
 \qquad
 n \le \frac{C}{hg} \le \frac{\sqrt{T}}{h}\,.
\]
In particular, for all sufficiently large~$T$ (depending only on $g$ and $h$, independently of~$C$), we have $C/(hg)\ge 4$---so $n\ge C/(hg)-1\ge 3C/(4hg)$---and $n\le T/2$.

For $0\le t\le T$, define the $\HH_t$-measurable pull count $N_t:=\sum_{s=1}^t\ind\{A_s=2\}$ (with $N_0:=0$) and the truncated count $V:=\min\{N_T,n\}=\sum_{t=1}^T\ind\{A_t=2,\,N_{t-1}<n\}$. Define two history-dependent loss regimes $\mathbb{Q}_+$ and $\mathbb{Q}_-$ (with expectations $\E_+,\E_-$) on $\bM$: at round~$t$, conditional on $\HH_{t-1}$ and independently of $(A_t,Z_t)$, draw independent Bernoulli mediator losses with mean $1/2$ on mediator~$0$, and on every $z\in\mathcal{U}=\{1,\dots,m\}$ with mean $1/2+2\delta$ (under $\mathbb{Q}_+$) or $1/2-\delta$ (under $\mathbb{Q}_-$) if $N_{t-1}<n$, and with mean $1/2+g$ in both regimes if $N_{t-1}\ge n$. Since $\{N_{t-1}<n\}$ is $\HH_{t-1}$-measurable, both regimes are valid under the protocol of Section~2.

Fix \emph{any} algorithm interacting with $\mathbb{Q}_+$. At every round~$t$, $\E_+[\bar\ell_t(1)\mid\HH_{t-1}]=1/2$ whereas $\E_+[\bar\ell_t(2)\mid\HH_{t-1}]=1/2+2h\delta\,\ind\{N_{t-1}<n\}+hg\,\ind\{N_{t-1}\ge n\}>1/2$, so action~$1$ uniquely minimizes expected cumulative loss. The pseudo-regret of any algorithm under $\mathbb{Q}_+$ therefore equals
\begin{align*}
 \Reg_T\left(\mathbb{Q}_+\right)
 &= \E_+\left[\sum_{t=1}^T\ind\left\{A_t=2\right\}\left(2h\delta\,\ind\left\{N_{t-1}<n\right\}+hg\,\ind\left\{N_{t-1}\ge n\right\}\right)\right] \\
 &= 2h\delta\,\E_+\left[V\right] + hg\,\E_+\left[N_T-V\right]
  = hg\,\E_+\left[N_T\right] - h\left(g-2\delta\right)\E_+\left[V\right].
\end{align*}
Since $0<2\delta\le g/16<g$ and $V\le n\le C/(hg)$, this implies both
\begin{equation}
 \begin{aligned}
  \Reg_T\left(\mathbb{Q}_+\right)
  &\ge hg\,\E_+\left[N_T\right] - hgn
   \ge \E_+\left[\sum_{t=1}^T\Gamma\left(\bp_t\right)\right] - C, \\
  \Reg_T\left(\mathbb{Q}_+\right)
  &\ge 2h\delta\,\E_+\left[V\right].
 \end{aligned}
 \label{eq:lb-csb-qplus}
\end{equation}
The first inequality holds for every algorithm, so $\mathbb{Q}_+$ satisfies the $(\bDelta_\A,C,T)$ self-bounding constraint in \eqref{eq:csb}.

\noindent\textbf{Fixed-horizon KL comparison and regret lower bound.}
Now fix the given algorithm satisfying \eqref{eq:adv-rate}, and consider the joint laws of its internal randomness and $\HH_T$ under $\mathbb{Q}_+$ and $\mathbb{Q}_-$. At each round~$t$, the algorithm's conditional action law and the mechanism transition $M_{z,A_t}$ cancel from the log-likelihood ratio; moreover, conditional on $(\HH_{t-1},A_t,Z_t)$, the Bernoulli loss distributions under $\mathbb{Q}_+$ and $\mathbb{Q}_-$ coincide unless both $N_{t-1}<n$ and $Z_t\in\mathcal{U}$, in which case their means are $1/2+2\delta$ and $1/2-\delta$. By the chain rule of relative entropy,
\[
 \KL\left(\mathbb{Q}_+\,\|\,\mathbb{Q}_-\right)
 = \E_+\left[\sum_{t=1}^T\ind\left\{N_{t-1}<n,\,Z_t\in\mathcal{U}\right\}\right]
   \operatorname{kl}\left(\frac{1}{2}+2\delta,\,\frac{1}{2}-\delta\right).
\]
Since $\mathbb{Q}_+[Z_t\in\mathcal{U}\mid\HH_{t-1},A_t]=h\,\ind\{A_t=2\}$ and $N_{t-1}$ is $\HH_{t-1}$-measurable, the expected count equals $h\,\E_+[\sum_{t=1}^T\ind\{N_{t-1}<n,\,A_t=2\}]=h\,\E_+[V]\le hn\le C/g$. Meanwhile, $\delta\le 1/128$ implies $(1/2-\delta)(1/2+\delta)=1/4-\delta^2>1/8$, so \eqref{eq:lb-kl-bounds} gives $\operatorname{kl}(1/2+2\delta,1/2-\delta)\le(3\delta)^2/(1/4-\delta^2)\le 72\delta^2$. Substituting $\delta^2=(g\log T)/(1024\,C)$ therefore yields
\begin{equation}
 \KL\left(\mathbb{Q}_+\,\|\,\mathbb{Q}_-\right)
 \le 72\delta^2\,hn
 \le 72\cdot\frac{g\log T}{1024\,C}\cdot\frac{C}{g}
 = \frac{9}{128}\log T\,.
 \label{eq:lb-csb-kl}
\end{equation}
Define the $\HH_T$-measurable event $\mathcal{G}:=\{N_T\ge n\}$. On every history in $\mathcal{G}^c=\{N_T<n\}$, we have $N_{t-1}<n$ at every round $t\in\{1,\dots,T\}$, so $\mathbb{Q}_-$ never switches and assigns the exact same probability to every history in $\mathcal{G}^c$ as the purely stochastic environment $\P_{-\delta}$ (with Bernoulli mean $1/2$ on mediator~$0$ and $1/2-\delta$ on $\mathcal{U}$). Because the algorithm satisfies \eqref{eq:adv-rate} on the two-action mechanism $\bM$ and any stochastic environment is a mixture of oblivious loss sequences, there exists an algorithm-dependent constant $K_{\mathrm{adv}}>0$ (independent of $T$ and $C$) such that $h\delta\,\E_{-\delta}[T-N_T]=\Reg_T(\P_{-\delta})\le K_{\mathrm{adv}}\sqrt{T}$. Since $n\le T/2$, Markov's inequality and $\delta\ge\sqrt{\log T}/(32\,T^{1/4})$ give
\[
 \mathbb{Q}_-\left(\mathcal{G}^c\right)
 = \P_{-\delta}\left(T-N_T > T-n\right)
 \le \frac{\E_{-\delta}\left[T-N_T\right]}{T-n}
 \le \frac{2\,K_{\mathrm{adv}}}{h\delta\sqrt{T}}
 \le \frac{64\,K_{\mathrm{adv}}}{h\,T^{1/4}\sqrt{\log T}}\,.
\]
Applying the data-processing inequality to $\ind\{\mathcal{G}\}$ and the final bound in \eqref{eq:lb-kl-bounds} gives
\[
 \KL\left(\mathbb{Q}_+\,\|\,\mathbb{Q}_-\right)
 \ge \operatorname{kl}\left(\mathbb{Q}_+\left(\mathcal{G}\right),\,\mathbb{Q}_-\left(\mathcal{G}\right)\right)
 \ge \left(1-\mathbb{Q}_+\left(\mathcal{G}\right)\right)\log\frac{1}{\mathbb{Q}_-\left(\mathcal{G}^c\right)} - \log 2\,.
\]
If $\mathbb{Q}_+(\mathcal{G})\le 2/3$, then $1-\mathbb{Q}_+(\mathcal{G})\ge 1/3$, so the right-hand side is at least
\begin{align*}
 \frac{1}{3}\left(\frac{1}{4}\log T + \frac{1}{2}\log\log T - \log\frac{64\,K_{\mathrm{adv}}}{h}\right) - \log 2
 &= \frac{1}{12}\log T + \frac{1}{6}\log\log T \\
 &\quad - \frac{1}{3}\log\frac{64\,K_{\mathrm{adv}}}{h} - \log 2\,.
\end{align*}
Because $1/12>9/128$, this strictly exceeds \eqref{eq:lb-csb-kl} for all sufficiently large~$T$ (depending only on $K_{\mathrm{adv}}$, $g$, and $h$, uniformly over $C\in[S\log T,\sqrt{T}/S]$), a contradiction. Hence $\mathbb{Q}_+(\mathcal{G})>2/3$. Finally, using $V\ge n\,\ind\{\mathcal{G}\}$ and $n\ge 3C/(4hg)$ in \eqref{eq:lb-csb-qplus} yields
\[
 \Reg_T\left(\mathbb{Q}_+\right)
 \ge 2h\delta\,n\,\mathbb{Q}_+\left(\mathcal{G}\right)
 \ge 2h\delta\cdot\frac{3C}{4hg}\cdot\frac{2}{3}
 = \frac{\delta\,C}{g}
 = \frac{1}{32}\sqrt{C\,S\log T},
\]
which establishes \eqref{eq:lb-csb} and completes the proof of Theorem~\ref{thm:lower-bounds}.
\end{proof}

\end{document}